\documentclass{article}[12pt]

\usepackage[margin=1.1in]{geometry}
\usepackage[utf8]{inputenc}

\usepackage{amsmath,amsfonts,bm}

\def\eqref#1{equation~\ref{#1}}

\def\1{\bm{1}}

\DeclareMathAlphabet{\mathsfit}{\encodingdefault}{\sfdefault}{m}{sl}
\SetMathAlphabet{\mathsfit}{bold}{\encodingdefault}{\sfdefault}{bx}{n}

\usepackage{mathtools}
\usepackage{amsmath,amssymb,amsthm}
\usepackage{booktabs} 
\usepackage{tikz}
\usepackage{hyperref}
\usepackage{url}
\hypersetup{colorlinks,allcolors=[rgb]{0,0.13672,0.95703}}
\usepackage{cleveref}
\usepackage[affil-sl]{authblk}
\usepackage{caption}
\usepackage{subcaption}
\usepackage{graphicx}
\usepackage{balance}
\usepackage{xcolor}
\usepackage{cancel}
\usepackage[raggedleft]{sidecap}
\usepackage{enumitem}
\usepackage{bbm}
\usepackage{wrapfig}
\usepackage{makecell}

\usepackage[citestyle=numeric,natbib=true,bibstyle=numeric,maxbibnames=99,sorting=none]{biblatex}
\newtheorem{theorem}{Theorem}[section]
\newtheorem{lemma}{Lemma}[section]
\newtheorem{corollary}{Corollary}[section]

\theoremstyle{definition}

\title{A Theory of the Effect of Overparameterization on \\ the Loss of Plasticity in Continual Learning}

\author[a]{Hyeong Tae Kim}
\author[a]{Mahsa Ghasemi} 

\affil[a]{Elmore Family School of Electrical and Computer Engineering, Purdue University, West Lafayette, IN, USA}

\begin{document}

\maketitle

\begin{abstract}
The paradigm of continual learning has garnered significant attention due to its inherent characteristics that mirror real-world learning processes. Given the promising performance of deep neural networks in tackling complex tasks, several works have studied them when facing a sequence of tasks. These studies provided empirical evidence suggesting that neural networks lose their ability to learn new tasks as the sequence of tasks or the number of parameter updates increases. This phenomenon is called \textit{Loss of Plasticity}. Motivated by the surprising effects of overparameterization in training and generalization, we aim to identify the impact of overparameterized models on the loss of plasticity in continual learning settings. We start by establishing a theoretical understanding of loss of plasticity for both overparameterized linear and non-linear models in continual regression tasks, verifying that overparameterization benefits the model in sustaining its plasticity. Founded on this theoretical understanding, we empirically analyze the effect of overparameterization in a broader class of problems, from rich continual supervised learning to continual reinforcement learning. The extensive results corroborate our theoretical findings, demonstrating improved plasticity of models.
\end{abstract}

\section{Introduction}\label{sec:1}
\textit{Continual Learning} is a research field focused on enabling models to learn effectively across a series of tasks where data streams are typically non-stationary and change over time ~\citep{ring1997child,parisi2019continual,ghasemi2021no,ghasemi2021online,hadsell2020embracing}. The main objective of continual learning is for models to perform well on new tasks by quickly adapting to them, which often requires retaining previously learned information. Such a learning closely mirrors key aspects of human intelligence, where ideal intelligence is not limited to excelling at a single task or domain but also involves the ability to continuously learn new information without losing what has already been acquired. Unlike conventional single-task learning, where tasks are trained independently, continual learning must consider how to preserve previously learned information, hence avoiding the phenomenon of catastrophic forgetting~\citep{khetarpal2022towards}.
Beyond catastrophic forgetting, there is growing interest in \textit{maintaining the plasticity} of models, particularly neural networks, in continual learning~\citep{lyle2022understanding, klein2024plasticity}. Plasticity refers to a neural network’s ability to adapt to new tasks or data; if a model loses its plasticity, it can no longer effectively learn new tasks, which is critical in continual learning. Plasticity is commonly referred to as the trainability or adaptability of neural networks to new training tasks. Empirical studies~\citep{sokar2023dormant, abbas2023loss} have shown that neural network models often lose their capacity to learn new tasks over time in continual learning scenarios. However, a theoretical understanding of the loss of plasticity, its causes, and its remedies is still missing. Addressing the loss of plasticity is as crucial as tackling catastrophic forgetting. If a model loses its ability to learn, it fundamentally undermines the goal of continual learning. Therefore, these two factors are often considered together in what is known as the \textit{plasticity-stability dilemma}~\citep{mermillod2013stability, chaudhry2018riemannian}.
The strong performance of deep neural network architectures (e.g., ResNet, \cite{he2016deep}) and large language models (LLMs, \cite{radford2018improving}) have in part been attributed to their overparameterization. It has been shown that increasing a network’s width or depth, thereby increasing the number of model parameters, often improves model performance, especially on complex tasks. This trend has led to growing interest in overparameterization in neural networks. While definitions vary, overparameterization generally describes models with significantly more parameters than training data samples. In continual learning, some studies~\citep{lin2023theory,ding2024understanding} have examined whether overparameterization can help address challenges such as catastrophic forgetting. Results indicate that overparameterized models often suffer less from catastrophic forgetting and generalization errors when operating in this regime. However, while the effects of overparameterization on forgetting and generalization have been studied, its impact on the loss of plasticity in continual learning has not yet been actively investigated. Therefore, our goal in this research is to address the following question:
    \begin{center} {\it  
    How does overparameterization impact the loss of plasticity? }
    \end{center}
\paragraph{Contributions.} Our study primarily focuses on providing a theoretical interpretation and analysis of how overparameterization affects the loss of plasticity in continual learning. To the best of our knowledge, this is the first paper to theoretically analyze the relationship between overparameterization and loss of plasticity. We provide a theoretical analysis of the impact of overparameterization on the loss of plasticity in a continual regression setting, considering both linear and non-linear models. Based on these findings, we further demonstrate that our theoretical results are also supported by deep neural network models, as shown through empirical studies on continual supervised learning and continual reinforcement learning tasks. Our theoretical and empirical results for various continual learning scenarios strongly support the effectiveness of overparameterization in preserving model plasticity. Furthermore, we provide theoretical and empirical insights about the impact of the length of the sequence of tasks and the level of task similarity on the loss of plasticity in the overparameterized regime.

\section{Related Work}\label{sec:2}
\paragraph{Loss of Plasticity in Neural Network.} The loss of plasticity of neural networks intensifies when dealing with long sequences of tasks in complex domains with high non-stationarity in the training data. Many empirical studies have demonstrated the phenomenon of loss of plasticity in both supervised and reinforcement learning. This means that throughout the consecutive learning and updating of the model, its ability to learn new tasks diminishes over time. Several methods have been proposed to address this problem, such as reinitializing~\citep{dohare2024loss} or recycling~\citep{sokar2023dormant} inactive neurons, regulating drastic weight updates to preserve previous knowledge~\citep{lewandowski2024learning}, and employing auxiliary networks to restore weights and inject plasticity~\citep{nikishin2023deep}. These techniques have proven effective in slowing the loss of plasticity; however, they may not fully resolve it, identify the effects of interactions among its potential causes~\citep{pmlr-v274-lyle25a}, or be readily extended to address knowledge forgetting, which is known to involve trade-offs with the loss of plasticity. Currently, there is a gap in understanding the effects of overparameterization on model plasticity, as well as its implications for the plasticity-stability dilemma in continual learning.
\paragraph{Overparameterization in Models.} To understand the effects of overparameterization in neural networks, researchers often use linearization techniques to reduce the complexity of the problem (e.g., Neural Tangent Kernel)~\citep{jacot2018neural, kumar2021implicit,bennani2020generalisation}, analyze two-layer neural networks with linearly separable data~\citep{brutzkus2018sgd}, and extend their analysis to deeper neural networks~\citep{allen2019learning, liu2022loss}. Empirically, overparameterization has been shown to improve the convergence speed of optimization~\citep{livni2014computational}. Theoretical analyses further demonstrate that overparameterization can guarantee faster and provable convergence during optimization. For example, \cite{liu2022loss} proved that if an overparameterized model satisfies certain conditions, convergence is guaranteed, and the model achieves faster convergence under stochastic gradient descent for multi-layer neural networks. Leveraging the benefits of overparameterization in continual learning appears promising, as it can help ensure stable optimization with provable convergence and may offer some level of robustness to non-stationary data streams in changing environments.
\paragraph{Theoretical Analysis of Continual Learning.} In continual learning, several studies have derived theoretical results for linear models~\citep{ding2024understanding} and neural network models~\citep{lin2023theory, goldfarb2023analysis,doan2021theoretical}. For example, \cite{lin2023theory} and \cite{goldfarb2023analysis} analyzed the impact of overparameterized models on the forgetting problem in continual learning. Furthermore, \cite{banayeeanzade2025theoretical} provided theoretical explanations verifying the correlation between overparameterization and model performance by analyzing generalization error. Although there are some theoretical results on continual learning in the overparameterized regime, most analyses are limited to catastrophic forgetting or generalization error. Regarding the loss of plasticity phenomenon in continual learning, several studies have provided empirical evidence~\citep{abbas2023loss} and theoretical analyses~\citep{lyle2022understanding, lyle2023understanding, lewandowski2024plastic} to investigate its causes and effects. However, an in-depth analysis of the effect of overparameterization on the loss of plasticity is still lacking. 

\section{Preliminaries}\label{sec:3}
This section presents the general formulation of the continual learning problem and defines its components. Next, it discusses the notion of plasticity for learning models and provides a mathematical definition of the loss of plasticity.
\subsection{Continual Learning Problem}
In continual learning, a model faces different tasks consecutively and tries to optimize its performance on each task. Let $\mathbb{S}=\left(S_1,S_2,\cdots,S_T\right)$ denote a sequence of tasks in this setting, where each task $S_t$ ($t\in [T]$) belongs to the set of all possible tasks $\mathbb{T}$, i.e., $S_t \in \mathbb{T}$. To simplify the notation, we will use $t$ in place of $S_t$. Considering a general model parameterized by $\theta \in \mathbb{R}^p$, the continual learning objective is to adaptively learn $\theta$ throughout the sequence of tasks. To discuss plasticity, we consider three stages for the trainable parameter vector $\theta$. When the parameters are at the initial stage of facing task $t$ and are to be trained for this task, we refer to this status as $\theta_{t,0}$. The parameters after being trained on task $t$, using its data, are denoted as $\theta_{t}$. The optimal parameter values for task $t$ are represented as $\theta_{t}^{*}$, which in general may not be unique since there can be multiple optimal points.
The notion of overparameterization may be characterized in different ways depending on the context. A widely used notion, particularly for the supervised learning, is that of the overparameterization ratio, which is defined by the ratio between the number of data samples and the number of parameters~\citep{banayeeanzade2025theoretical,lin2023theory}. Let $N_{t}$ denote the number of training samples used for task $t$ and let $p$ denote the number of parameters used for training. The overparameterization ratio is then defined as $c:=1-\frac{N_t}{|\theta|}=1-\frac{N_t}{p}$, which will be in $(0,1)$ for the overparameterized regime and approaches $1$ as the number of parameters goes to infinity.
\subsection{Plasticity and Loss of Plasticity} 
Plasticity is a pivotal concept in continual learning that refers to a learning model's, e.g., a neural network's, ability to adapt to new data or tasks. Motivated by the studies showing that models lose their plasticity over time, we aim to measure the extent of the loss of plasticity that occurs for overparameterized models. There is not yet a widely accepted mathematical definition of plasticity itself; however, measuring the difference in loss when trained from initialized weight versus from most recently updated weights~\citep{lyle2022understanding,abbas2023loss,chaudhry2018riemannian}, or measuring forward knowledge transfer-which evaluates the average lift in performance~\citep{zheng2025towards}, can serve as representative alternatives for defining the loss of plasticity of the model.
Building upon existing metrics, we mathematically define the \textit{Loss of Plasticity} of a learning model as the extent of performance degradation resulting from continual training over a sequence of tasks. The loss of plasticity aims to capture the difference between a network's performance with initialized weights and its current performance after continual learning across a series of tasks. Therefore, we quantify the loss of plasticity by comparing the training performance on a new task between (1) a model that has undergone continual learning over a sequence of tasks and (2) a model initialized with its original randomly initialized weights, which has not been influenced by prior tasks. Consequently, the loss of plasticity is measured after training on a sequence of $t\!-\!1$ tasks, evaluated using task $l$ at the $t$-th step. Specifically, $t$ denotes the index of the task in the continual learning sequence, while $l$ is used to highlight the task used for evaluation. We consider task $l$ as an arbitrary task in $\mathbb{T}$ to introduce a more general setting for continual learning and the loss of plasticity. To understand how well the model can perform on task $l$ (the $t$-th task realized) after completing the $t\!-\!1$-th task, we need to compare its performance with that of a model that has not been affected by the sequence of tasks. Following the notation introduced in the continual learning setting, let $\theta_{t,0}$ and $\theta_{t}$ denote the starting parameters for task $l$ at step $t$ and the corresponding updated parameters after optimization on task $l$, respectively, where $\theta_{t,0}=\theta_{t-1}$ denotes the parameters obtained after training on the previous task. Likewise, let $\theta_{r,0}$ denote the randomly initialized parameters used for training, which follow the same initialization distribution as the parameters at the very beginning of the continual learning sequence, and let $\theta_{r}$ denote the corresponding updated parameters after training on task $l$. To formally define the loss of plasticity, we introduce an additional optimization operator, $\mathcal{O}$. Here, $\mathcal{O}(\theta,l)$ represents the optimization process on task $l$ starting from parameters $\theta$. Accordingly, $\mathcal{O}(\theta_{t,0},l)$ yields $\theta_{t}$, and $\mathcal{O}(\theta_{r,0},l)$ yields $\theta_{r}$. We then evaluate the resulting parameters using the loss function $\mathcal{L}_{l}(\theta)$ for task $l$. To emphasize the optimization process, we explicitly write the losses using the notation $\mathcal{O}(\theta_{t,0},l) \rightarrow \theta_{t}$ and $\mathcal{O}(\theta_{r,0},l) \rightarrow \theta_{r}$, rather than referring only to the final parameters. Comparing these two losses measures the deviation of the model’s current plasticity from its original plasticity. Therefore, the loss of plasticity after encountering $t$ tasks, denoted by $P_{t}$, is formally defined as
\begin{align}\label{eq:a4} 
        &P_{t}=\mathcal{L}_{l}(\mathcal{O}(\theta_{t,0},l)\rightarrow \theta_{t}) - \mathcal{L}_{l}(\mathcal{O}(\theta_{r,0},l)\rightarrow \theta_r)
\end{align}
where $l \in \mathbb{T}$. A higher $P_{t}$ indicates a greater loss of plasticity, meaning that the model at the $t$-th task has a lower plasticity than it had at initialization. In the following analysis, based on this definition of the loss of plasticity, we derive the expected loss of plasticity over a sequence of continual learning tasks, thereby quantifying the expected degradation in plasticity.

\section{Loss of Plasticity: Continual Linear Regression Tasks}\label{sec:4}
To understand the relationship between loss of plasticity and overparameterization from a theoretical perspective, we consider the well-defined problem of linear regression in a continual learning setting. We follow the exposition of this continual learning setting from \cite{lin2023theory}, where it was studied from the lens of catastrophic forgetting and generalization. More specifically, at each time, there is a linear regression task $t$ with input data $X_t$, optimal feature weights $\theta_{t}^{*} \in \mathbb{R}^{p}$, output data $Y_t$, and additive noise $Z_t$, where 
\begin{align}\label{eq:a1} 
        Y_t=X_{t}^{\top} \theta_{t}^{*}+Z_t.
\end{align}
The matrix $X_{t}^{\top} \in \mathbb{R}^{N_t \times p}$ denotes the entire $N_t$ training samples for task $t$, where each row corresponds to the $p$-dimensional input of a single data point. Also, each sample has a corresponding 1-dimensional label data, concatenated into $Y_{t}\in \mathbb{R}^{N_t\times 1}$ for all data points. We assume that the training samples in $X_{t}$, i.e., the rows of $X_{t}^{\top}$, are independently drawn from the multivariate Gaussian distribution $\mathcal{N}(0,I_{p})$. The results established next are generalized in the appendix, using similar reasoning, to the setting where the tasks have different noise variances and different numbers of samples. For the formal statements and details of the results, see Corollary~\ref{cor:lop_pf_general_num} and~\ref{cor:lop_ntk_pf_general_num} in the appendix. For ease of exposition, we assume that the noise $Z_t$ on each task follows the same distribution $\mathcal{N}(0, \sigma^2 I)$ and every task $t$ ($t \in [T]$) has an identical number of samples, i.e., $N_t=N$ for all $t \in [T]$.
At time $t$, the model with parameter $\theta$ needs to accurately predict $Y_t$ based on $X_t$.
To analyze continual linear regression in a high-dimensional parameter space and to accommodate tasks with varying complexity, such as different numbers of relevant features and different degrees of feature overlap across tasks, we adopt the linear ground-truth setting introduced in~\cite{lin2023theory} and~\cite{belkin2018understand}. This formulation allows each task to retain its own characteristics while representing all tasks within a common parameter space of dimension $p$. Specifically, each task is associated with its own \textit{index vector} $\hat{\phi}_{t}^{*}$ consisting of $w_t$ distinct indices, and corresponding \textit{ground-truth weight vector} ($\hat{\theta}_{t}^{*} \in \mathbb{R}^{w_t}$), where $w_t$ denotes the number of relevant features for task $t$. The index vector specifies which dimensions of the overall weight space ($\mathbb{R}^{p}$) are utilized by a given task. In other words, it indicates the positions at which the task-specific weight values are placed within the entire possible weight space. The task-specific index vectors may overlap, thereby enabling tasks to share relevant features when such shared features exist, while retaining task-specific characteristics. Accordingly, in this linear ground-truth setting, the cardinality of the union of the indices specified by the index vectors for all tasks does not exceed the dimensionality of the overall weight space, i.e., $|\cup_{i=1}^{T} \hat{\phi}_{i}^{*}|\leq p$. In the analysis of continual linear regression, the \textit{extended ground-truth weight vector} ($\theta_{t}^{*}\in\mathbb{R}^p$) encodes both the index vector and its corresponding ground-truth weight vector, and later serves as the optimal weight for task $t$. The linear ground-truth setting employs zero-padding within $\mathbb{R}^{p}$, such that the entries of $\hat{\theta}_{t}^{*}$ are placed at the coordinates specified by $\hat{\phi}_{t}^{*}$, while all remaining coordinates are assigned zero. Consequently, each task is represented by an extended ground-truth weight vector in the common $p$-dimensional space.
As a simple example, consider a sequence of three tasks, $(S_1, S_2, S_3)$, with $T=3$ and $w_t=3$ for all $t \in [T]$. Suppose that $p=10$, and that the index vectors and ground-truth weight vectors are given by $\hat{\phi}_{1}^{*}=[1,5,9]$, $\hat{\phi}_{2}^{*}=[2,6,8]$, $\hat{\phi}_{3}^{*}=[0,5,6]$, and $\hat{\theta}_{1}^{*}=[0.1,0.5,0.7]$, $\hat{\theta}_{2}^{*}=[0.4,0.2,0.3]$, $\hat{\theta}_{3}^{*}=[0.1,0.2,0.8]$, respectively. The union of the task-specific indices contains 7 distinct coordinates, which satisfies $ |\cup_{i=1}^{T} \hat{\phi}_{i}^{*}| = 7 \leq p = 10 $. Using zero-padding, the extended ground-truth weight vectors are $\theta_1^*=[0, 0.1, 0, 0, 0, 0.5, 0, 0, 0, 0.7]$, $\theta_2^*=[0, 0, 0.4, 0, 0, 0, 0.2, 0, 0.3, 0]$, and $\theta_3^*=[0.1, 0, 0, 0, 0, 0.2, 0.8, 0, 0, 0]$. Here, each non-zero entry is placed at a coordinate specified by the corresponding index vector, whereas all other coordinates are set to zero. Following this linear ground-truth setting, our analysis and experiments consider an overparameterized regime, where the shared parameter dimension $p$ is selected relative to the number of training samples.
Let the continual training process start with the initial weights $\theta_0$ (i.e., $\theta_0=\theta_{1,0}=\theta_{r,0}$). The training in each linear regression task can be written as a minimization of the mean squared error (MSE) loss. 
In the overparameterized setting, such an optimization has infinite solutions. However, based on the findings~\citep{jacot2018neural,allen2019learning,zou2019improved,liu2022loss,lin2023theory}, the corresponding weight parameters under the gradient descent dynamics undergo only minor changes during optimization, resulting in a small $\ell_2$-norm of parameter update. This behavior in the overparameterized regime is mimicked by forming an optimization problem~\citep{lin2023theory} to minimize the shift in the weight parameter while enforcing a zero MSE loss in the constraint for each task, as formalized in Eq.~\ref{eq:a2}. 
\begin{align}\label{eq:a2} 
        \min_{\theta} {||\theta-\theta_{t-1} ||}_{2}, \quad s.t. \quad X_{t}^{\top}\theta=Y_t.
\end{align}
Notice that the optimization problem in Eq.~\ref{eq:a2} attains a unique optimal solution. Starting from the initialization point, i.e., the weights trained on the previous task ($\theta_{t-1}$), the optimization finds weights that remain as close as possible to $\theta_{t-1}$ while satisfying the constraint $X_{t}^{\top}\theta=Y_t$. To evaluate a candidate weight $\theta$ according to the loss function in task $t$, we use $\mathcal{L}_{t}(\theta) = {||\theta-\theta_{t}^{*}||}^2$ to measure its distance to the optimal weight $\theta_{t}^{*}$ for that task.
\begin{align}\label{eq:a3} 
        \mathcal{L}_{t}(\theta) = {||\theta-\theta_{t}^{*}||}^2.
\end{align}
Under the continual linear regression setting, we want to evaluate the loss of plasticity by following the definition in Eq.~\ref{eq:a4}. We use Eq.~\ref{eq:a3} to represent each loss, allowing us to calculate the loss of plasticity after each task $t$. Following these definitions, we introduce the expected weight differences during optimization in the continual linear regression tasks. By examining the expected differences between the weights obtained during sequential task training, we derive a closed-form expression for the expected loss of plasticity in the continual regression task sequence. To derive the expected values, we take the expectation with respect to the randomness in the task input datasets and associated noise variables for all tasks.
\begin{lemma}\label{lem:a} If the model is in the overparameterized regime (where $p \geq N+2$), 

\begin{enumerate}[label=(\alph*)]
    \item The expected difference between the weight ($\theta_1^{'}$, where $\mathcal{O}(\theta_{0},l\!=\!S_T)\rightarrow \theta_{1}^{'}$) optimized for a single task and the weight ($\theta_T^{*}$) trained across a sequence with length $|T|$ will be
\vspace{-2mm}
\begin{align}\label{lem:11} 
    &\mathbb{E}[{||\theta_{1}^{'}-\theta_{T}^{*}||}^2] = c{||\theta_{0} - \theta_{T}^{*}||}^2 + \frac{N{\sigma}^{2}}{p-N-1}.
\end{align}

\vspace{-3mm}
\item \text{(Lemma B.2 in \cite{lin2023theory})} The expected difference between the task weight ($\theta_{t}$) at time $t$ and a previous task weight ($\theta_i^{*}$, $i \in \{1,\cdots,t\}$) will be
\vspace{-2mm}
\begin{align}\label{lem:22} 
    &\mathbb{E}[{||\theta_{t}-\theta_{i}^{*}||}^2] = c^{t}{||\theta_{0}-\theta_{i}^{*}||}^2 + \sum_{k=1}^{t} c^{t-k} (1-c) {||\theta_{k}^{*}-\theta_{i}^{*}||}^2 + \frac{N{\sigma}^{2}}{p-N-1} \sum_{k=1}^{t} c^{t-k}.
\end{align}

\end{enumerate}
\end{lemma}
\vspace{-3mm}

By analyzing the expected parameter dynamics in linear models, we can derive the closed-form expression for the loss of plasticity as stated in Theorem~\ref{thm:lop}. We obtain the final form of the loss of plasticity by applying Lemma~\ref{lem:a} to represent the expected value of each weight difference. Detailed proof for the derivation of loss of plasticity is given in Appendix~\ref{ap:1}.
\begin{theorem}[]\label{thm:lop}
If the model is in the overparameterized regime (where $p \geq N+2$), the expected loss of plasticity after $T$ tasks will be as follows:
\vspace{-2mm}
\begin{align}
    &\mathbb{E}[P_T] = (c^{T}-c){||\theta_0-\theta_{T}^{*}||}^2 + \sum_{k=1}^{T}c^{T-k}(1-c){||\theta_{k}^{*}-\theta_{T}^{*}||}^{2} + (c - c^{T})\frac{p{\sigma}^{2}}{p-N-1}.
\end{align}
\end{theorem}
\vspace{-3mm}

The final closed-form expression for the loss of plasticity demonstrates that, in continual learning sequences, the primary factors determining the value of the loss of plasticity include how much the final task's optimal weight needs to be shifted from the initial weights, the weight differences (task similarity) between different learning tasks, and the noise level in the dataset. According to Theorem~\ref{thm:lop}, under mild assumptions, the expected value of the loss of plasticity diminishes toward zero as the parameter $p$ increases, since each term containing the ratio $c$ in the equation approaches zero. This result is formally captured by Corollary~\ref{cor:lop_pf_main}, which shows that there is no loss of plasticity as $p$ asymptotically approaches infinity. This implies that overparameterization of the model helps reduce the overall loss of plasticity in continual learning. A detailed proof is deferred to Appendix~\ref{ap:1}. Another observation reflected in the closed-form solution is that as the training sequence becomes longer and includes more learning tasks, the loss of plasticity also increases. Furthermore, the solution captures the influence of task similarity, indicating that similar tasks in the sequence help reduce the loss of plasticity. 
\begin{corollary}[]\label{cor:lop_pf_main}
\textbf{[No Loss of Plasticity with Infinite-Parameter Linear Model]} 
Consider a linear model $X^{\top}\theta$ with initial weights $\theta_0$ such that $\left\Vert \theta_0 \right\Vert^2 =o(p)$. If the squared norm of the optimal weights for each task satisfies $\left\Vert \theta_t^* \right\Vert^2 =o(p)$ for all $t \in [T]$ as $p \rightarrow \infty$, then the expected loss of plasticity after task $T$ satisfies
\begin{align}
    & \lim_{p \rightarrow \infty} \mathbb{E}[P_T] = 0 .
\end{align}
\end{corollary}

We set up empirical evaluations to show how our closed-form solution of the loss of plasticity changes with the number of parameters, especially in the overparameterized setting.

\paragraph{Empirical Evaluation: Continual Linear Regression} We construct an experimental setup based on linear regression tasks to verify the closed-form expression for the expected loss of plasticity. We assume a continual learning sequence consisting of $T=8$ tasks, where each task $t \in [T]$ has an optimal weight vector satisfying $||\hat{\theta}_{t}^{*}||^2=1$. As described in the previous section, we adopt a linear ground-truth model in which the optimal weights for each task ($\hat{\theta}_t^{*}$) are defined in $\mathbb{R}^{10}$ and are extended to $\mathbb{R}^{p}$ by zero-padding (where $p$ was set from $80$ to $10080$ in increments of $100$), in order to fit the continual learning framework. To encompass various learning scenarios, we categorize the characteristics of the learning sequence as either \textit{identical} or \textit{independent}. These categories are defined according to the relationships between tasks in the learning sequence. In the \textit{identical} ground-truth setting, all tasks share the same optimal weight values ($\forall i,j \in T,\hat{\theta}_{i}^{*}=\hat{\theta}_{j}^{*} $). In contrast, in the \textit{independent} ground-truth setting, each task has independent weights with no shared dimensions ($\forall i,j \in T, i \neq j, \langle \hat{\theta}_{i}^{*},\hat{\theta}_{j}^{*} \rangle=0 $). Additionally, we conducted further experiments on the \textit{random} case, where the ground-truth weights for each task are neither \textit{identical} nor \textit{independent} ($\forall i,j \in T, i \neq j,  \hat{\theta}_{i}^{*} \neq \hat{\theta}_{j}^{*} \: \textnormal{and} \: \langle \hat{\theta}_{i}^{*},\hat{\theta}_{j}^{*} \rangle \neq 0 $). This introduces partial similarities between tasks, making the experimental setup more practical and realistic. We fixed the number of samples for each task at $N=50$ and randomly generated the optimal weight vector for each task based on the characteristics of the learning sequence. The final results were averaged over 5 random seeds to obtain generalizable outcomes. For comparison, we additionally plotted the expected value of forgetting ($\mathbb{E}[F]$) and the generalization error ($\mathbb{E}[G]$) in the continual linear model. Detailed experimental results and the exact expressions for $\mathbb{E}[F]$ and $\mathbb{E}[G]$ are provided in Appendix~\ref{ap:2}.
\begin{figure}[!t]\label{fig:exp_1}
     \centering
     \begin{subfigure}[h]{0.49\textwidth}
         \centering
         \includegraphics[height=4.5cm]{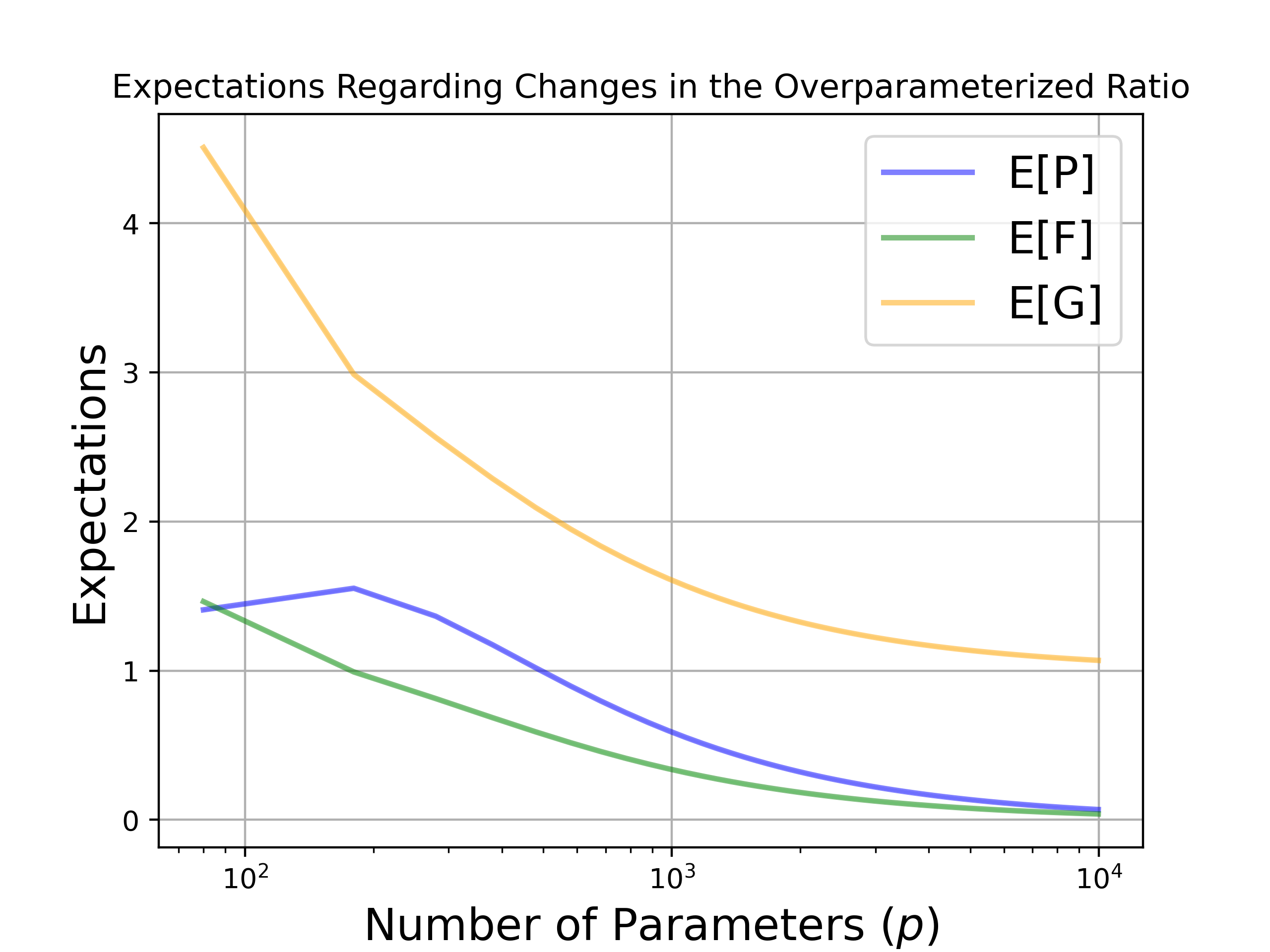}
         \caption{Independent Tasks}
         \label{fig:exp_1_ortho}
     \end{subfigure}
     \hfill
     \begin{subfigure}[h]{0.49\textwidth}
         \centering
         \includegraphics[height=4.5cm]{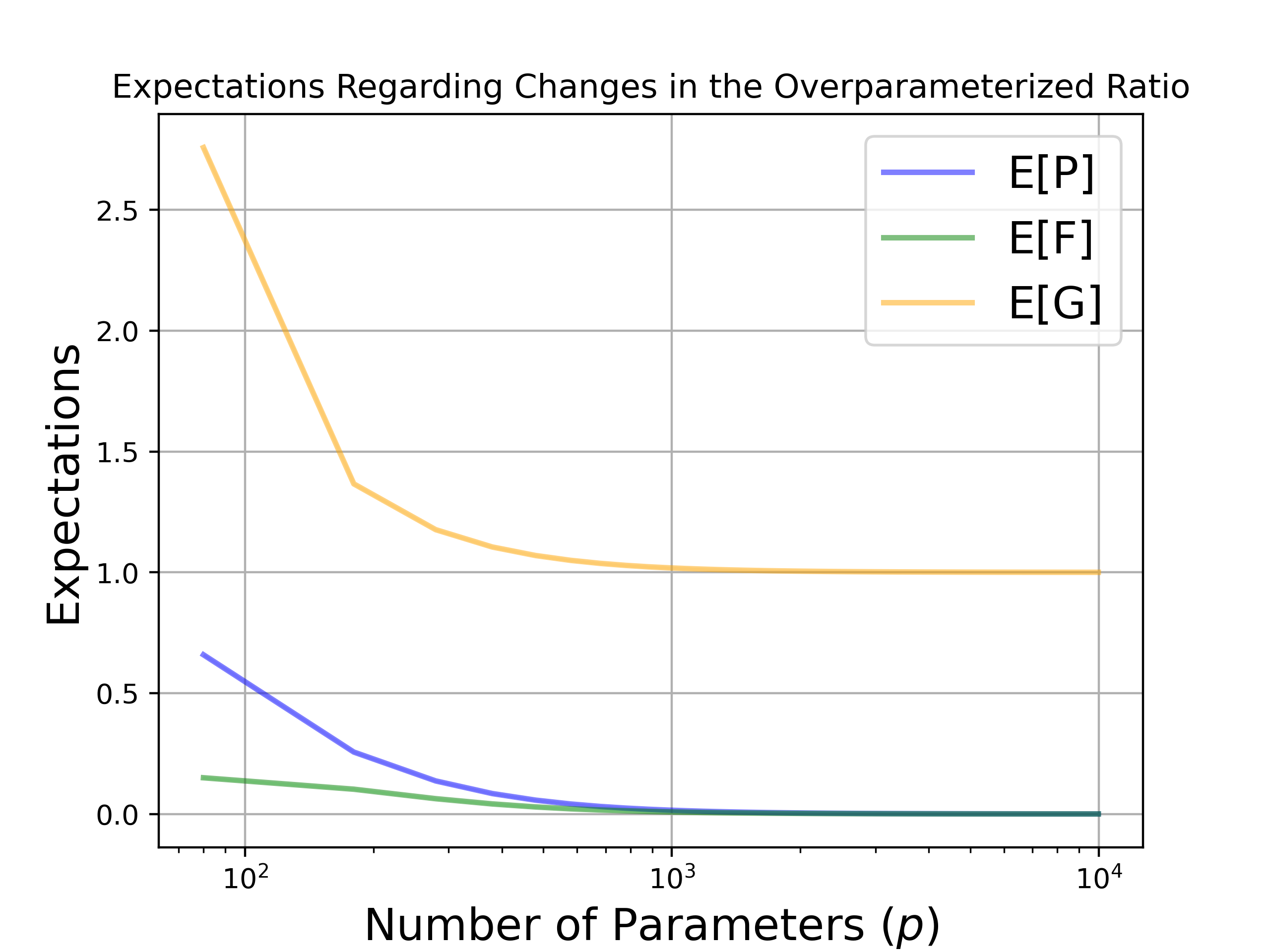}
         \caption{Identical Tasks}
         \label{fig:exp_1_same}
     \end{subfigure}
     \caption{Expected Loss of Plasticity ($\mathbb{E}[P]$, \textit{blue}), Forgetting ($\mathbb{E}[F]$, \textit{green}), Generalization Error ($\mathbb{E}[G]$, \textit{yellow}) with respect to the Overparameterization Ratio}
\end{figure}
\begin{figure}[!t]\label{fig:exp_1_2}
     \centering
     \begin{subfigure}[h]{0.49\textwidth}
         \centering
         \includegraphics[height=4.5cm]{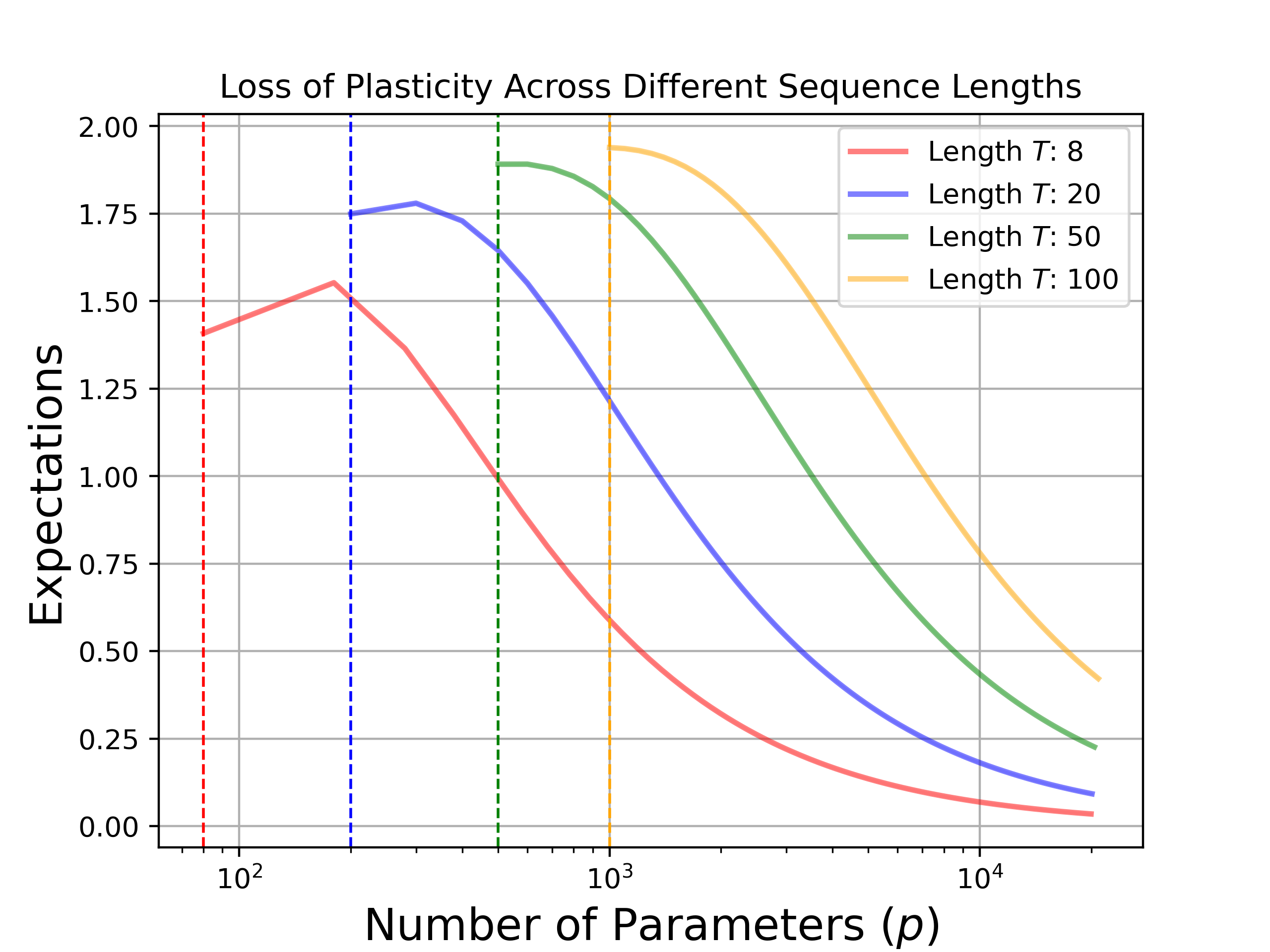}
         \caption{Independent Tasks}
         \label{fig:exp_T_1_ortho}
     \end{subfigure}
     \hfill
     \begin{subfigure}[h]{0.49\textwidth}
         \centering
         \includegraphics[height=4.5cm]{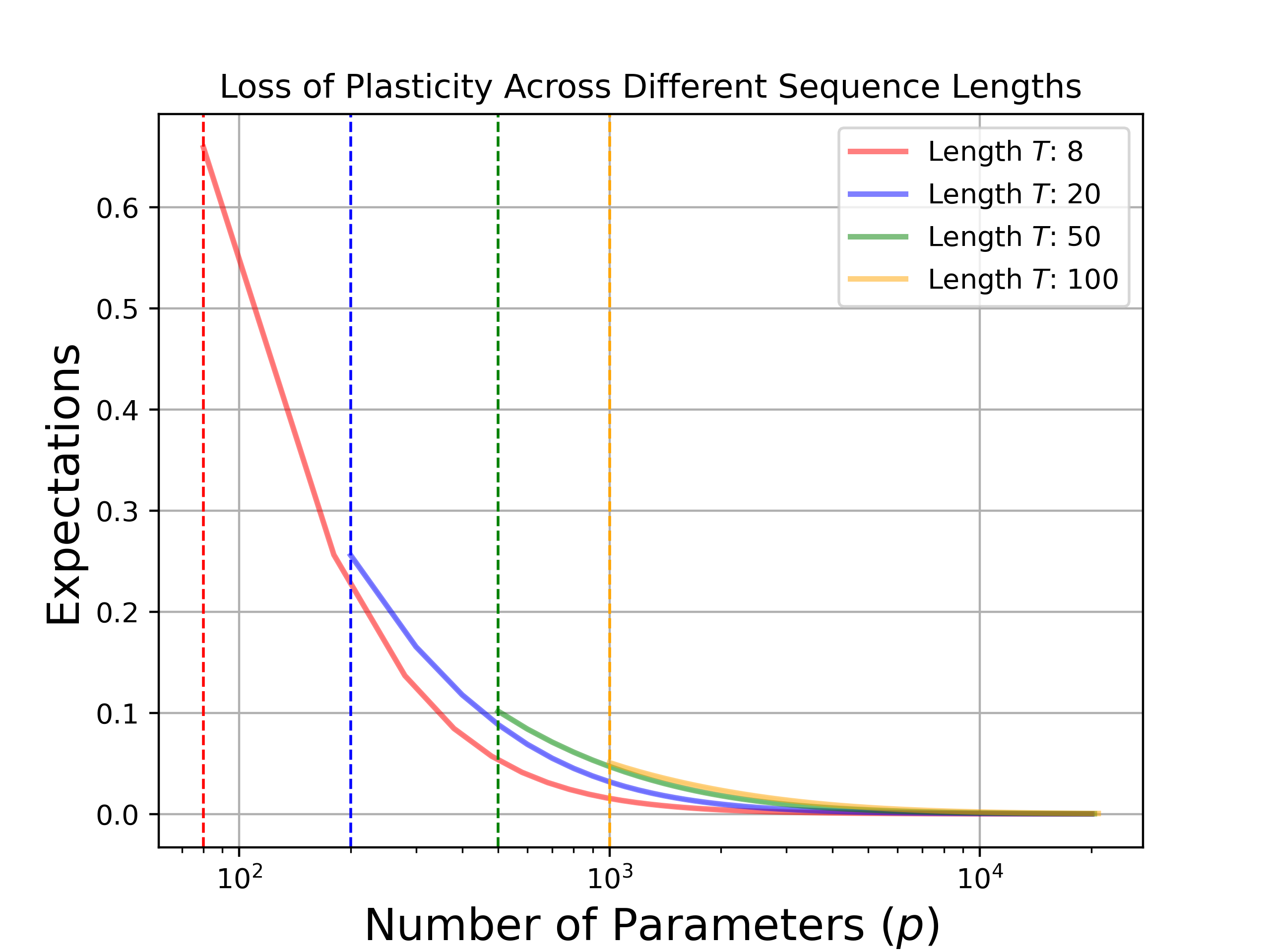}
         \caption{Identical Tasks}
         \label{fig:exp_T_1_same}
     \end{subfigure}
     \caption{Loss of Plasticity across Different Sequence Lengths: each vertical dotted line indicates the threshold for overparameterization.}
\end{figure}
In Figures~\ref{fig:exp_1_ortho} and~\ref{fig:exp_1_same}, each plot shows the expected values for the loss of plasticity(\textit{blue}), forgetting(\textit{green}), and generalization error(\textit{yellow}) in the continual linear regression setting. Both the learning sequences of \textit{independent} tasks (Figure~\ref{fig:exp_1_ortho}) and \textit{identical} tasks (Figure~\ref{fig:exp_1_same}) are evaluated under a noise level of $\sigma = 1$. Results for \textit{random} tasks are presented in the Appendix~\ref{ap:2}. They show trends similar to those observed for \textit{independent} tasks, but with slightly higher variance. Regardless of the characteristics of the learning sequence, the loss of plasticity gradually approaches zero as the number of parameters increases. This result is consistent with our closed-form solution for the loss of plasticity and aligns with the observations for forgetting and generalization error, where both values also decrease as the number of parameters increases.
Furthermore, we verified that the length of the learning sequence significantly affects the loss of plasticity. Specifically, as shown in Figures~\ref{fig:exp_T_1_ortho} and~\ref{fig:exp_T_1_same}, when the learning sequence is longer, achieving a similar level of loss of plasticity typically requires a larger number of parameters (i.e., even greater overparameterization). Conversely, for the same (overparameterized) number of parameters, a longer training sequence exhibits a higher loss of plasticity than shorter ones. Although longer sequences experience greater loss of plasticity during training, all eventually reach zero loss of plasticity as the number of parameters increases sufficiently. We have added a vertical dotted line to indicate the start of the overparameterized regime for each sequence length. Each sequence length has a different threshold for entering the overparameterized regime. This is because, as the number of training tasks in the sequence increases, the required number of parameters must also increase, in order to capture all the ground-truth parameters present in the training tasks (even in the independent tasks case).

\section{Loss of Plasticity: Neural Networks}\label{sec:5}
To better understand the impact of overparameterization on the loss of plasticity in general continual learning, we further extend our theoretical results from linear model settings to non-linear models, with neural networks as a representative example. To make the analysis tractable while retaining the non-linear dependence on the trainable layer parameters, we consider a two-layer neural network with a linear output layer~\citep{arora2019fine,du2018gradient,heckel2022provable}.
\vspace{-2mm}
\begin{align}\label{eq:neural_model} 
    & \forall x \in X, \:\:\: f(x,\theta)=\frac{1}{\sqrt{D}} \sum_{d=1}^{D} (W_{1,d} \cdot (\sigma [W_{0,d}^{\top} \cdot x])). 
\end{align}
Following Eq.~\ref{eq:neural_model}, we describe the dynamics of the non-linear function $f$ for input data $x \in X$. As in the previous setting, we consider a continual learning scenario in which each task $t \in [T]$ is associated with an input dataset $X_{t} \in \mathbb{R}^{p \times N_t}$, additive noise $Z_{t}$, and corresponding labels $Y_{t} \in \mathbb{R}^{N_t \times 1}$. For each task $t \in [T]$, let $\theta_{t} = \{ W_{1,d}^{t}, W_{0,d}^{t} : d \in [D] \}$, where $W_{1,d}^{t} \in \mathbb{R}^{1 \times 1}$ and $W_{0,d}^{t} \in \mathbb{R}^{p \times 1}$. Here, $W_{i,d}^{t}$ denotes the weight associated with the $d$-th hidden unit in the $i$-th layer for task $t$. We initialize the trainable weights $W_0^t \in \mathbb{R}^{p \times D}$ with entries sampled from $\mathcal{N}(0,1)$. In this multilayer perceptron (MLP) setting, each of the $p$ input dimensions is associated with $D$ hidden units. The output layer weights $W_1^t \in \mathbb{R}^{1 \times D}$ are fixed and sampled uniformly from $\{-1, 1\}$. We consider a non-linear activation function $\sigma(\cdot)$, such as the sigmoid or hyperbolic tangent function. The total number of parameters in this neural network is $|\theta| = p D + D$, where $D$ denotes the width of the hidden layer. However, since only $W_0^t$ is trainable in our setting, we define the number of trainable parameters $|\theta|$ as $|\theta|_{trainable} = p D$.
A key highlight of our analysis of non-linear models is the study of model dynamics within the NTK regime~\citep{jacot2018neural}, where parameter updates can be examined under lazy training dynamics. Since our derivation of the non-linear model is conducted under the NTK regime, we analyze the non-linear model using a first-order Taylor expansion approximation at the initialization point~\citep{bai2019beyond,liu2020linearity}. Furthermore, we derive a closed-form expression for the expected weight difference between consecutive tasks by leveraging the fact that each gradient update during training seeks an optimal point that matches the regression task while remaining close to the initialization point. Finally, from the expression of weight changes, we derive a closed-form expression for the expected loss of plasticity after $T$ tasks, as given in Theorem~\ref{thm:lop_ntk}, based on its definition. Here, $\Sigma$ denotes the scale matrix of the inverse-Wishart distribution of $(J_{t}\cdot J_{t}^{\top})^{-1}$. We assume that the columns of $J_{t}=\frac{\partial f(X_t, \theta_t)}{\partial \theta}$ are independently distributed as $\mathcal{N} (0,\Sigma)$.
\begin{theorem}[]\label{thm:lop_ntk}
If the non-linear model is in the Neural Tangent Kernel (NTK) regime, the expected loss of plasticity after $T$ tasks will be as follows (where $|\theta| \geq N+2$):
\vspace{-1mm}
\begin{align}
    &\mathbb{E}[P_T] = \left(c^{T} - c \right)\mathbb{E}\left[|| \theta_{0}-\theta_T^* ||^2\right] + (1-c) \sum_{k=1}^{T} c^{T-k}|| \theta_{k}^*-\theta_T^* ||^2 + \frac{|\theta|\sigma^2\text{tr}(\Sigma)}{N(|\theta|-N-1)} \left(c-c^T\right).
\end{align}
\end{theorem}
Theorem~\ref{thm:lop_ntk}, under mild assumptions, implies that the expected loss of plasticity decreases as the model becomes increasingly overparameterized. This result is formally captured by Corollary~\ref{cor:lop_ntk_pf_main}, which shows that there is no loss of plasticity in the limit of infinite width $D$. Therefore, in the context of neural networks, this suggests that a model can sustain its plasticity by increasing its layer width. Further details regarding this analysis are provided in Appendix~\ref{ap:1_2}. 
\begin{corollary}[]\label{cor:lop_ntk_pf_main}
\textbf{[No Loss of Plasticity with Infinite-Width Neural Networks]} 
Consider a two-layer neural network $f(X,\theta)$ with a linear output layer and initial weights $\theta_0$ such that $\left\Vert \theta_0 \right\Vert^2 =o(|\theta|)$. If the squared norm of the optimal weights $\theta_t^*$ for each task satisfies $\left\Vert \theta_t^* \right\Vert^2 =o(|\theta|)$ for all $t \in [T]$ as $D \rightarrow \infty$, then the expected loss of plasticity after task $T$ satisfies (where $|\theta|=pD$ and $D$ is the layer width of the network):
\begin{align}
    & \lim_{D \rightarrow \infty} \mathbb{E}[P_T] = 0 .
\end{align}
\end{corollary}
Our results on overparameterization and loss of plasticity are derived in the NTK regime, under lazy-training dynamics and the approximate isometry assumption on the Jacobian. Extending the analysis to settings with substantial feature learning, including finite-width with non-negligible representation changes or mean-field regimes, requires different analytical tools and remains an important direction for future work.
\paragraph{Empirical Evaluation: Neural Networks} We demonstrate promising consistency in our experiments with non-linear models, which aligns with our theoretical claims in both linear and non-linear settings. We investigate the effect of overparameterization in neural networks within both continual supervised learning and continual reinforcement learning, which are representative types of continual learning scenarios. We identify the loss of plasticity during continual training and examine whether the number of parameters (e.g., exact weights that are determined by the number of hidden nodes) affects the model's plasticity. For continual supervised learning, we use MNIST~\citep{lecun1998gradient} and CIFAR-100~\citep{krizhevsky2009learning}, to construct continual binary classification tasks. These datasets are widely used in other continual learning and loss of plasticity studies to evaluate performance with respect to plasticity degradation~\citep{dohare2024loss,lewandowski2024plastic,farias2025selfnormalized,xu2018reinforced}. Furthermore, for continual reinforcement learning, we use the GridWorld environment~\citep{MinigridMiniworld23} with varying map conditions across tasks. The average results among different random seeds are depicted as solid lines, while standard deviations are shown as shaded regions in the figures. The parameter-space metric in our analysis is a theoretical characterization of sequential trainability rather than a direct measure of function-space distance or task performance. In our experiments, we evaluate its practical manifestation through observable task-level measures, including prediction loss, accuracy, and value-function performance where applicable. The NTK regime provides a local link between parameter updates and changes in network outputs. Detailed settings are deferred to Appendix~\ref{ap:2}.
\subsection{Continual Supervised Learning}
In our continual supervised learning with a neural network model, we first utilized MNIST to create binary classification tasks. We constructed a total of 5 different binary classification tasks based on the following MNIST digit groups: $\{0,1\}, \{2,3\}, \{4,5\},\{6,7\}, \{8,9\}$. For instance, in the first task, the model needs to determine whether an input image ($28\times28$ pixels) belongs to the $\{0,1\}$ digit group or not. We use a single MLP network and consecutively train it on a series of binary classification tasks. We also examined the underparameterized regime of neural networks to clearly compare the impact of overparameterization, particularly regarding the loss of plasticity. For each task, we used a total of $N=3200$ samples for training and $M=1000$ samples for testing, using the MSE loss.
\begin{figure}[!t]
     \centering
     \begin{subfigure}[t]{0.49\textwidth}
         \centering
         \includegraphics[height=4.5cm]{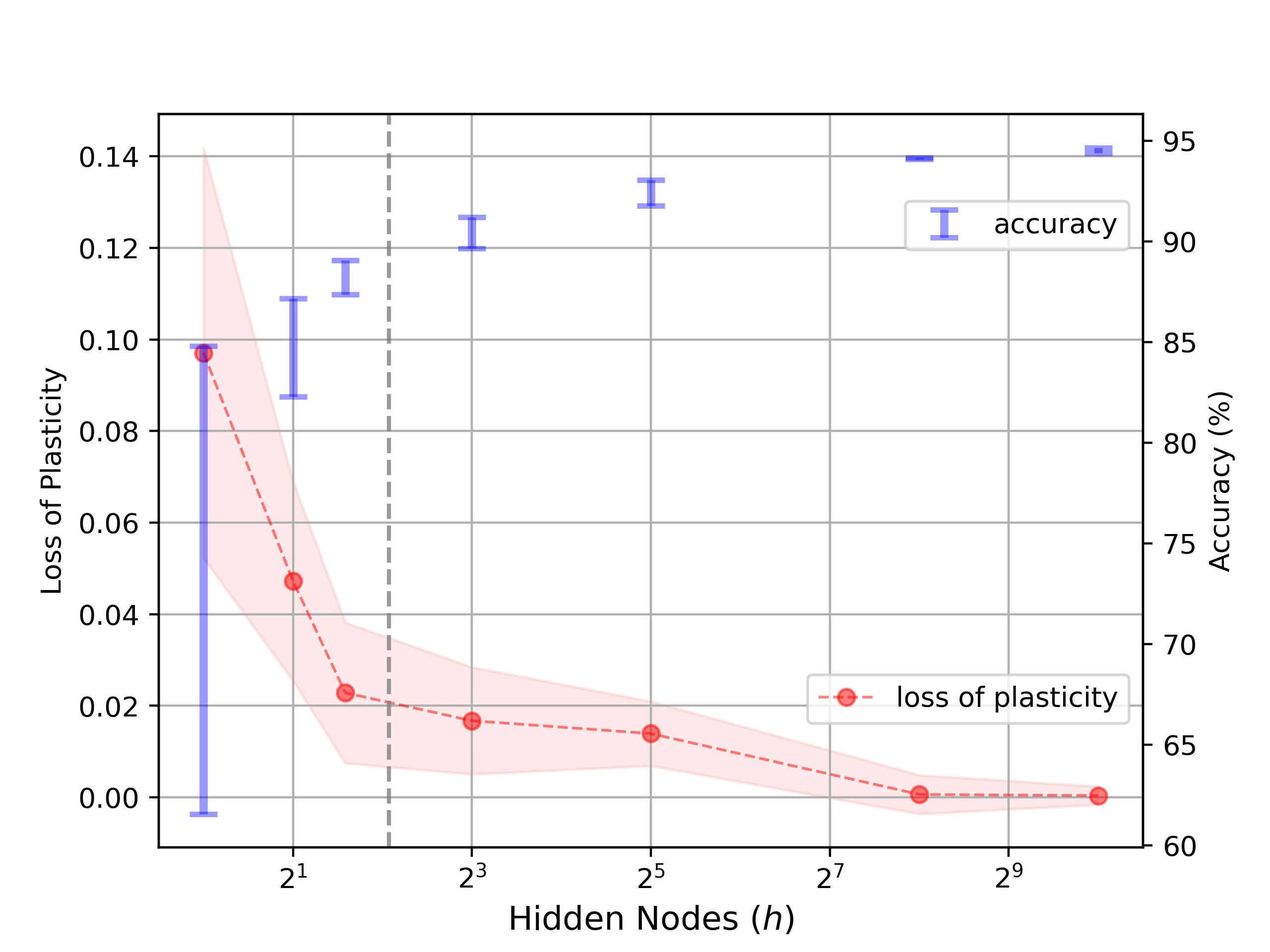}
         \caption{MNIST}
         \label{fig:csl_mnist}
     \end{subfigure}
     \hfill
     \begin{subfigure}[t]{0.49\textwidth}
         \centering
         \includegraphics[height=4.5cm]{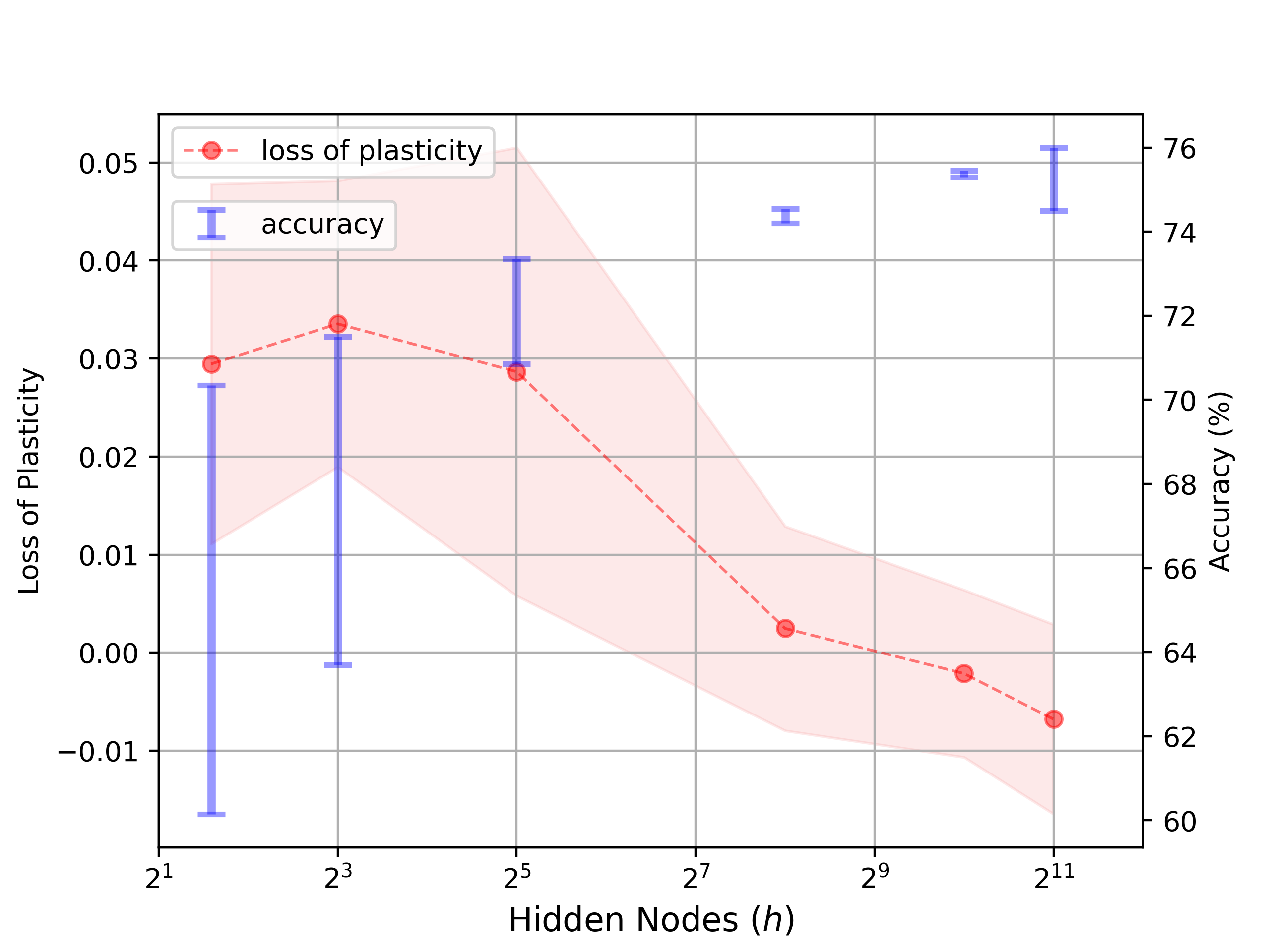}
         \caption{CIFAR-100}
         \label{fig:csl_cifar}
     \end{subfigure}
     \caption{Loss of Plasticity in Continual Supervised Learning: the \textit{red} curves show the empirically evaluated loss of plasticity while the \textit{blue} lines show the accuracy drop comparing the continually trained model with a single-task learning. The \textit{gray} dotted vertical line indicates the boundary of the overparameterized regime.} 
\end{figure}
Furthermore, we extend the continual supervised learning experiment to a more complex and challenging dataset. Specifically, we use the CIFAR-100 image dataset to evaluate the impact of overparameterization on the loss of plasticity in deep neural networks. Each data sample in this dataset is an RGB image with dimensions of $3\times32\times32$ pixels. We construct a similar setting to the experiment with the MNIST dataset by sampling $10$ classes from the CIFAR-100 dataset and creating a continual supervised learning sequence with binary classification tasks. Each training task contains $N=1080$ training samples and $M=400$ testing samples. We use a two-layered MLP network with a varying number of hidden nodes. We use this network to maintain consistency with the previous continual supervised learning experiment setting and to observe clear differences in the parameters as the network becomes overparameterized.
The result of the loss of plasticity is depicted in Figure~\ref{fig:csl_mnist} and Figure~\ref{fig:csl_cifar}. The figure first shows the amount of the loss of plasticity (\textit{red dots}) in the neural network during continual supervised learning at various parameter levels. In the Figure~\ref{fig:csl_mnist}, the gray dotted vertical line indicates the boundary between the underparameterized and the overparameterized regimes. It clearly shows that overparameterization in the neural network has a positive effect on alleviating the loss of plasticity: as the number of hidden nodes increases, the loss of plasticity approaches to zero. Additionally, we plotted the difference in the classification performance of the neural network at each level of overparameterization. Each vertical line segment (\textit{blue bar}) indicates the difference in accuracy between the final trained weights (trained with the whole sequence) and the weights initialized and trained only on the last single task. The vertical line segment graph shows that the accuracy difference is relatively high in the underparameterized regime and at the early stages of overparameterization, which means that the weights after continual training are not capable of learning the last task properly. However, as the neural network becomes highly overparameterized, the difference is greatly reduced, indicating that there is no performance degradation, which implies that there is no drop in the plasticity of the model. 
Furthermore, according to our closed-form solution for the loss of plasticity in Theorems~\ref{thm:lop} and~\ref{thm:lop_ntk}, the relevance between the (ground-truth) weights of each task appears to be an important factor affecting the level of the loss of plasticity. To further analyze this term ($\sum_{k=1}^{T}{||\theta_{k}^{*}-\theta_{T}^{*}||}^{2}$) among $k\in [T-1]$ tasks and investigate whether this theoretical finding also holds in neural network settings, we designed three levels of continual learning sequences to compare different task similarities. We define \textit{task sequence 1} as an \textit{identical} sequence, where each task in training has the same optimal weights. To measure an intermediate level, we also designed \textit{task sequence 2}, which is conceptually similar to a \textit{random} sequence and in which the tasks have some intersection with the final task weights. Finally, we set \textit{task sequence 3} as an \textit{independent} sequence, where tasks in the sequence have no overlap with the last task weights. We use a two-layered MLP network with $128$ hidden nodes (which is already meaningfully overparameterized) and a task sequence length of $T=3$ as a reference. The detailed training sequences are further explained in Appendix~\ref{ap:2}.
As shown in Figure~\ref{fig:csl_diff}, the degree of loss of plasticity (\textit{red dots}) gradually increases as the number of non-intersecting optimal weights in the training sequence grows. This indicates that if the tasks in the training sequence have low or no similarity to the final task, it will ultimately result in a greater loss of plasticity. This phenomenon is also reflected in the performance evaluation (\textit{blue bar}), where the drop in classification performance increases as task similarity decreases in the continual learning task sequence. Additionally, we verified this result using longer training sequences. As presented in Table~\ref{table:1}, we observed that the overall trends remain consistent even with extended sequences. The table shows the loss of plasticity(\textit{left}) and the performance difference(\textit{right}) resulting from continual learning across different task sequences (\textit{Seq.$\:\#$}) and sequence lengths ($T$). The magnitude of the loss of plasticity increases as the length of the task sequence becomes longer. This finding further demonstrates that the length of the training task sequence is a crucial factor in determining the level of the loss of plasticity in neural network. These results in continual supervised learning suggest that the insights gained from both continual linear and non-linear model settings, as well as the derived closed-form expression for the loss of plasticity, seem to hold for deep neural networks as well.
\begin{figure}[!t]
     \centering
     \begin{subfigure}[t]{0.49\textwidth}
         \centering
         \includegraphics[height=4.5cm]{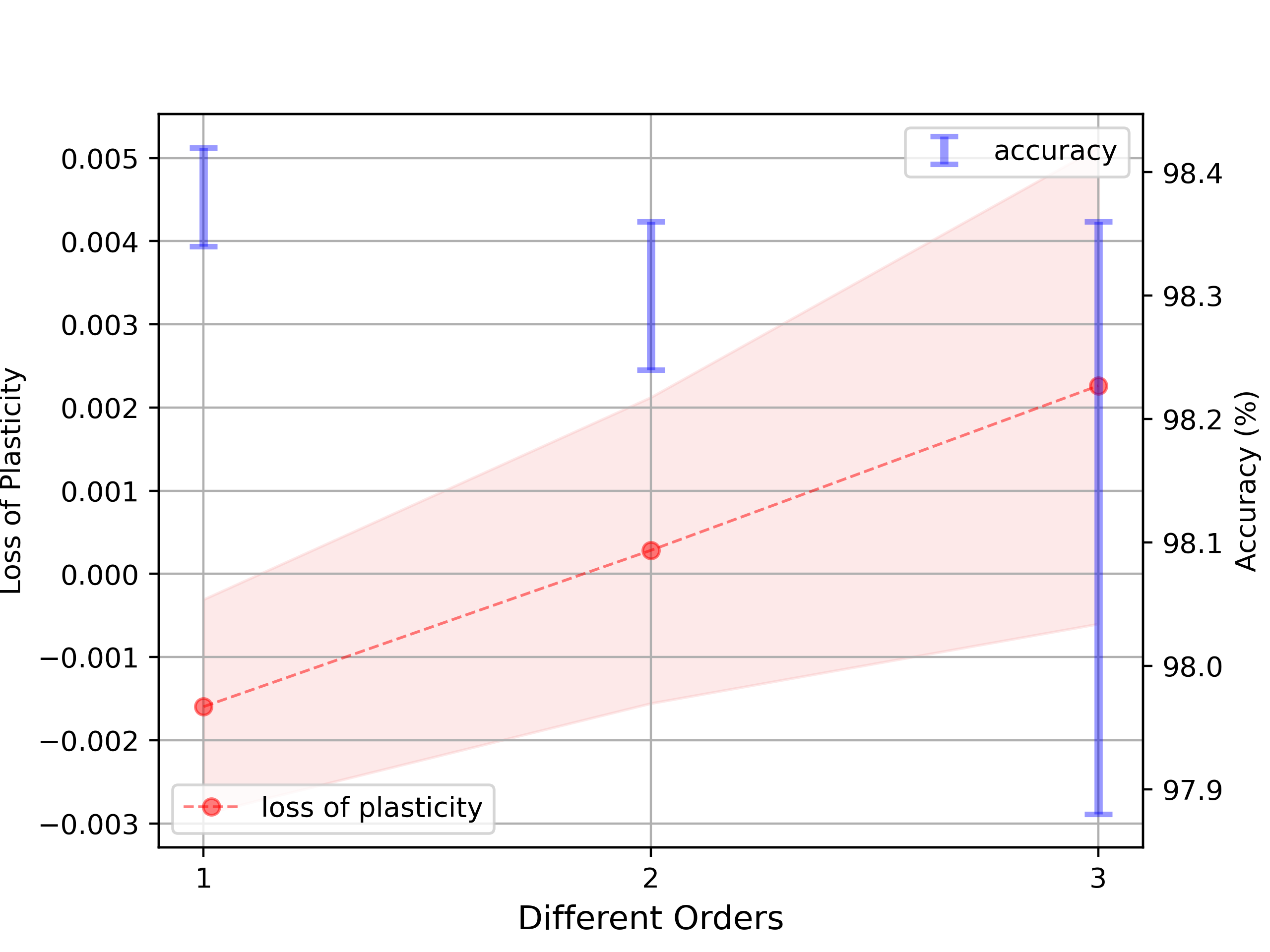}
     \end{subfigure}
     \caption{Effect of Sequence Characteristics (MNIST)}
     \label{fig:csl_diff}
\end{figure}
\begin{table}[!t]
  \scriptsize
  \caption{Loss of Plasticity with Different Sequence Lengths and Types in Continual Supervised Learning (MNIST): Loss of Plasticity(\textit{pla, left}), Accuracy Performance Drop(\textit{acc, right}). Sequence with the highest loss of plasticity is shown in \textbf{bold}, and the sequence with the largest drop in accuracy is \underline{underlined}.}
  \label{table:1}
  \centering
  \begin{tabular}{c||ccc}
    \toprule
    & \textit{Seq. 1}  & \textit{Seq. 2}  & \textit{Seq. 3}  \\
    \cmidrule(r){1-4}
    $T$     & \textit{(pla, acc)}     & \textit{(pla, acc)}  & \textit{(pla, acc)} \\
    \midrule
    3      & (-0.0016, 0.08) & (0.0003, 0.12) & (\textbf{0.0023}, \underline{0.48}) \\
    10     & (-0.0027, -0.30) & (0.0004, 0.08) & (\textbf{0.1912}, \underline{19.46}) \\
    40     & (0.0007, 0.0) & (0.0031, 0.16) & (\textbf{0.4726}, \underline{48.16}) \\
    \bottomrule
  \end{tabular}
\end{table}
\subsection{Continual Reinforcement Learning}
\begin{figure}[!t]
     \begin{subfigure}[t]{0.45\textwidth}
         \centering
         \includegraphics[height=3.5cm,width=8.5cm]{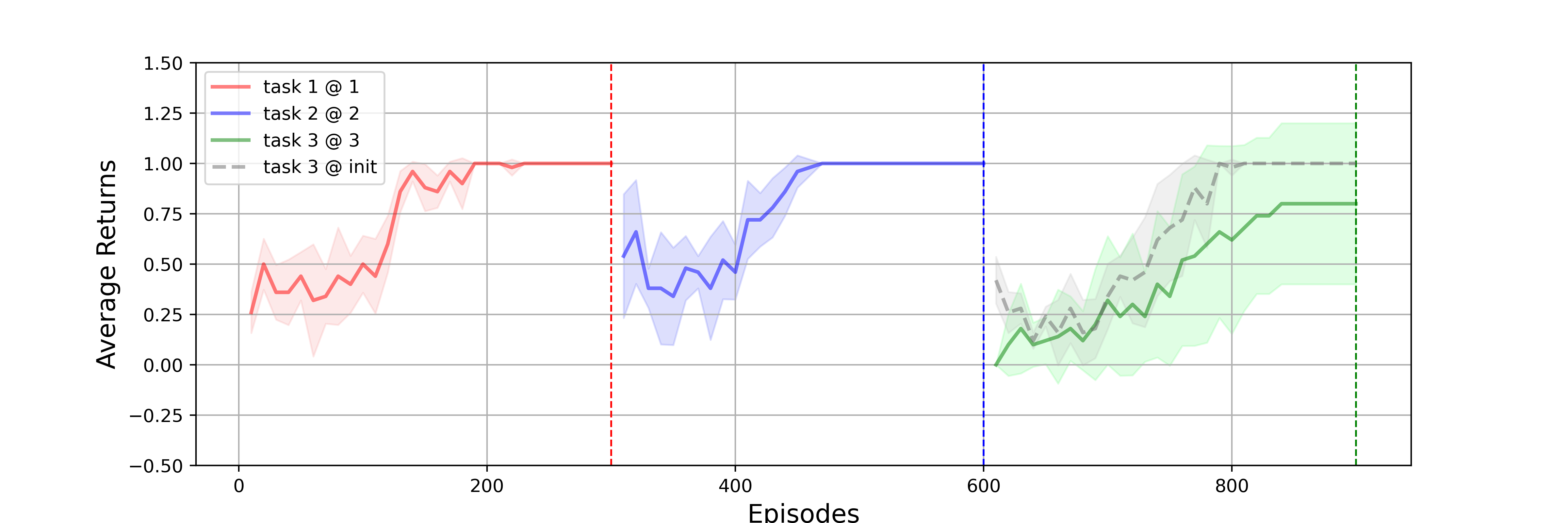}
         \caption{Two-layered MLP: 64 Hidden Nodes}
         \label{fig:crl_whole_2mlp_64}
     \end{subfigure}
     \hspace{3mm}
     \begin{subfigure}[t]{0.45\textwidth}
         \centering
         \includegraphics[height=3.5cm,width=8.5cm]{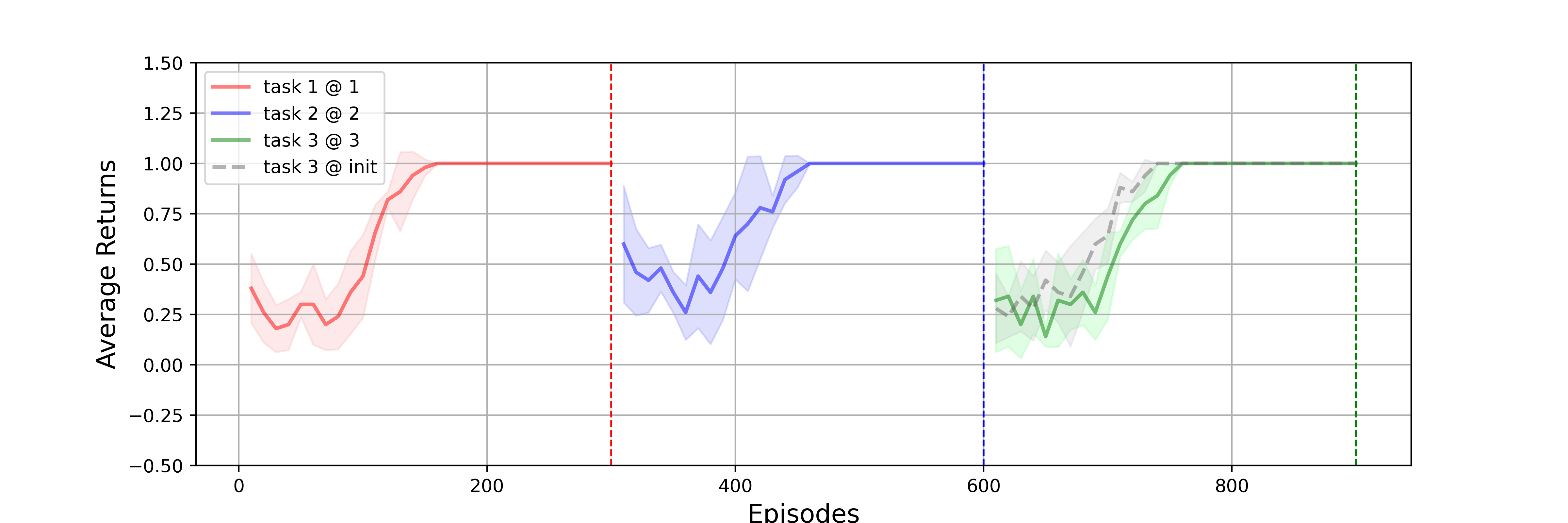}
         \caption{Two-layered MLP: 1024 Hidden Nodes}
         \label{fig:crl_whole_2mlp_1024}
     \end{subfigure}
     \caption{Continual Reinforcement Learning with Different Sizes: Performance on each task in continual learning is represented using distinct colors (\textit{red}, \textit{blue}, \textit{green}), while the \textit{gray} line indicates the performance achieved with single-task learning for comparison.} 
\end{figure}

Continual reinforcement learning inherently involves greater non-stationarity in the data, which necessitates more adaptation during the learning process. We utilized the GridWorld environment to set up continual learning scenarios, allowing for sequential training on various reinforcement learning tasks. The objective in this environment is for the agent to navigate the map and successfully find its target to complete the task. Thus, the agent must learn optimal action strategies to avoid obstacles and reach its final destination to earn positive rewards. We defined 3 different GridWorld tasks by varying the map structure within the environment. For training in this continual reinforcement learning context, we employed the Soft Actor-Critic (SAC) algorithm~\citep{haarnoja2018soft,christodoulou2019soft}. To identify the overparameterized ratio in continual reinforcement learning, we first need to define the number of samples used for training. Some studies have defined the number of samples based on the number of discovered states~\citep{thomas2022role} or the state-action transitions~\citep{xiao2022understanding} used for training. However, there is no universally accepted definition for the number of samples in reinforcement learning criteria. Therefore, we fixed the number of trajectory samples (e.g., $300$) for each task training, while varying the number of parameters in the neural network to adjust the overparameterization ratio. The level of overparameterization rises as the number of hidden nodes in the model increases. More details on this approach are in Appendix~\ref{ap:2}.
\begin{figure}[!t]
     \centering
     \begin{subfigure}[t]{0.49\textwidth}
         \centering
         \includegraphics[height=4.5cm]{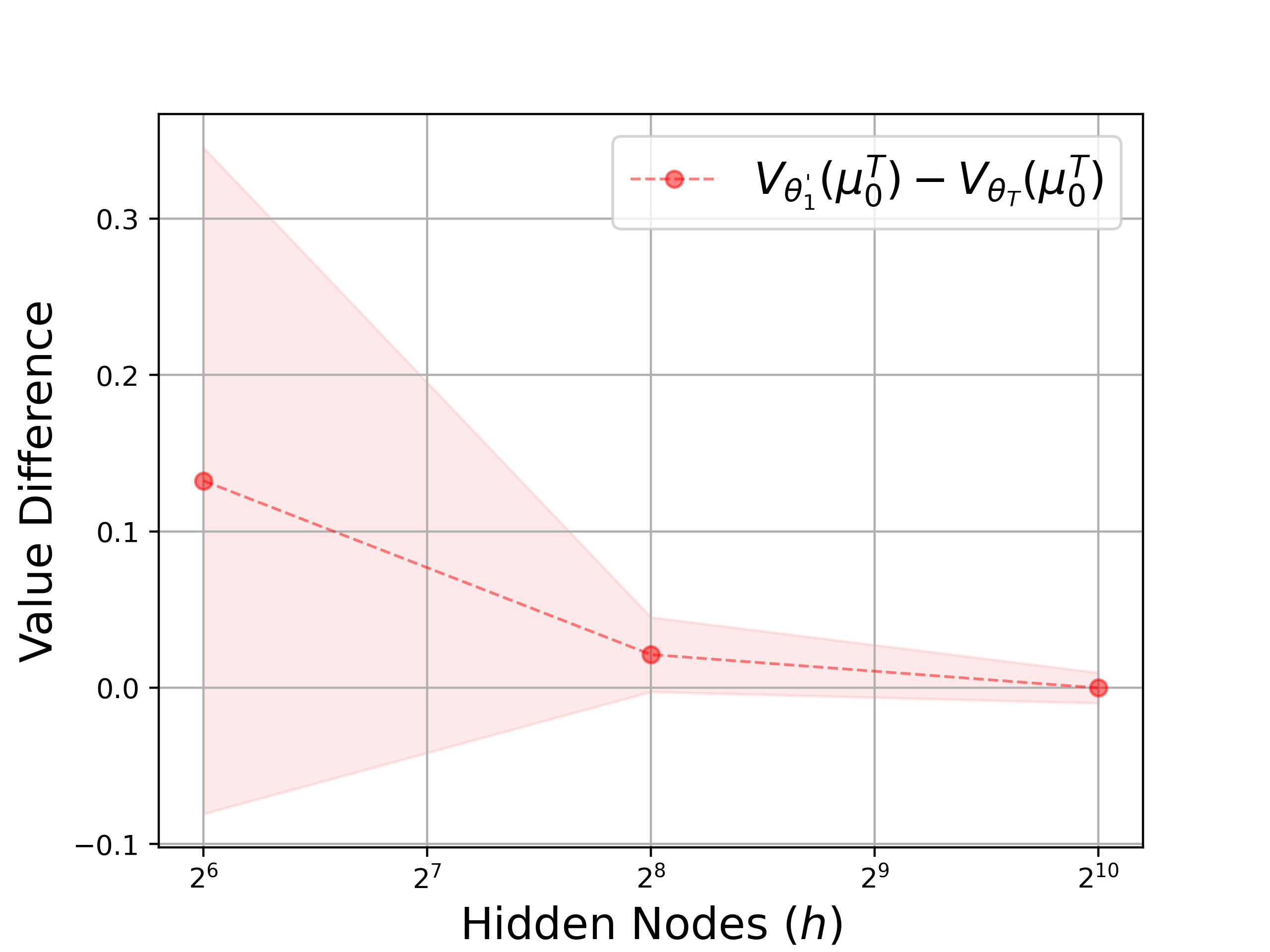}
         \caption{Two-layered MLP}
         \label{fig:crl_value_2mlp}
     \end{subfigure}
     \hfill
     \begin{subfigure}[t]{0.49\textwidth}
         \centering
         \includegraphics[height=4.5cm]{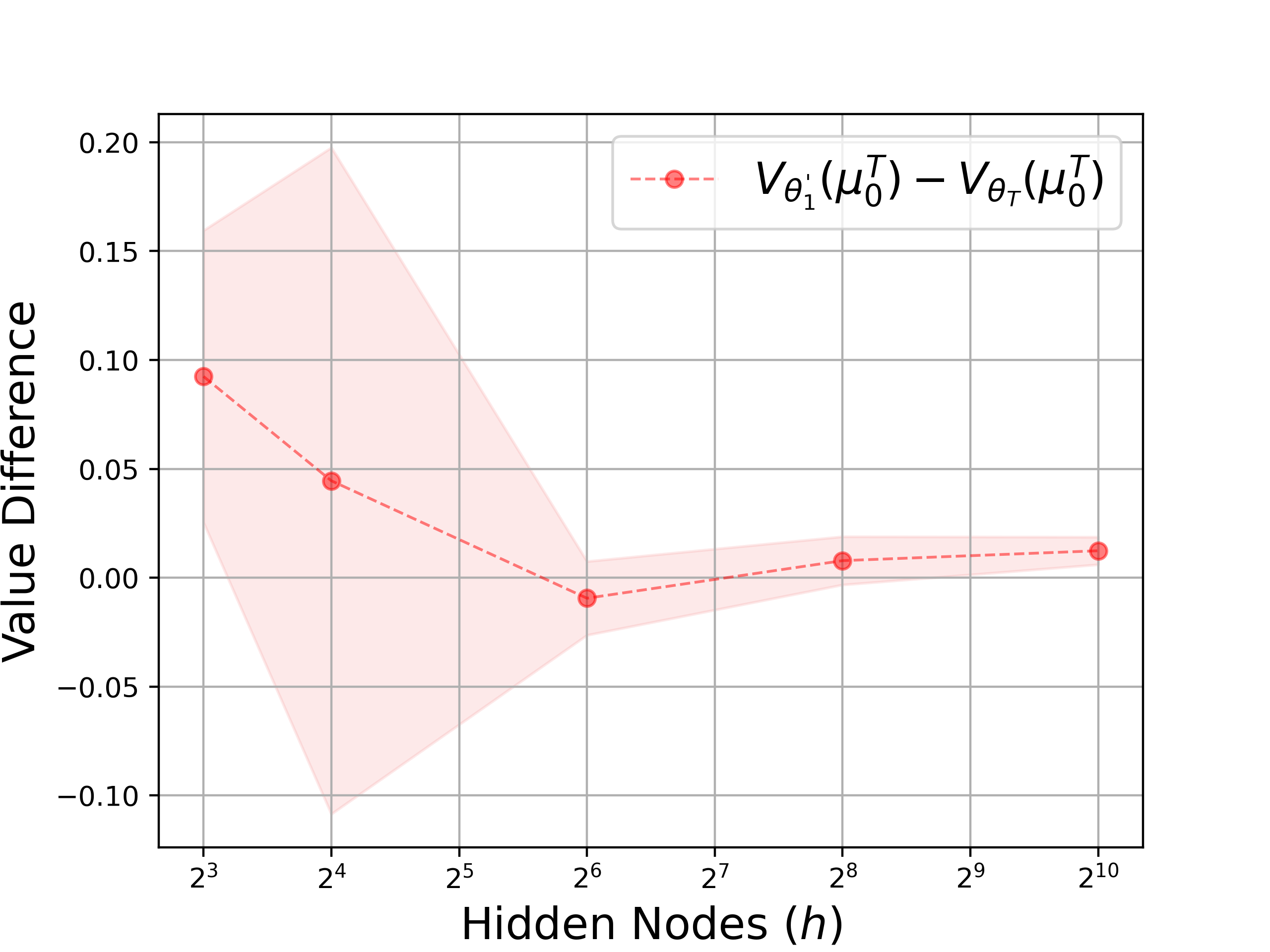}
         \caption{Three-layered MLP}
         \label{fig:crl_value_3mlp}
     \end{subfigure}
     \caption{Loss of Plasticity in Continual Reinforcement Learning}
\end{figure}
Figure~\ref{fig:crl_value_2mlp} illustrates the results of continual reinforcement learning using various hidden node levels. We measured the difference in the value function at the initial state distribution ($V_{\theta_{1}^{'}}(\mu_0^T) - V_{\theta_T}(\mu_0^T)$) to observe the loss of plasticity between the current weights after the learning sequence ($\theta_T$) and those from single-task training on the initial weights ($\theta_{1}^{'}$). The decrease in value difference shows that as the level of overparameterization in the neural network increases, the model is better able to mitigate the loss of plasticity. We also empirically found that results with a three-layered network (Figure~\ref{fig:crl_value_3mlp}) were consistent with those from two-layered networks. Moreover, Figures~\ref{fig:crl_whole_2mlp_64} and~\ref{fig:crl_whole_2mlp_1024} indicate that neural networks with a greater overparameterization (e.g., higher number of hidden nodes) are better at maintaining their learning capability during continual learning. By examining the agent's performance (e.g., average returns), the MLP with 1024 hidden nodes continues to perform well throughout the final task, while the MLP with 64 hidden nodes struggles to learn it fully. To provide a clear comparison of their final performance levels, we have overlapped the performance of $\theta_{1}^{'}$ (\textit{gray dashed line}) and $\theta_T$ (\textit{green solid line}). Furthermore, to investigate the impact of sequence length in continual reinforcement learning, we increased the sequence length to $|T|=15$ by cycling through 3 different environment tasks. We validated our findings using a three-layered MLP with $64$, $256$, and $1024$ hidden nodes. As shown in Table~\ref{table:1_1}, we observed an increase in the loss of plasticity (measured as the value difference) across all cases. These results indicate that longer training sequences lead to a greater loss of plasticity in the neural network.
\begin{table}[!t]
  \scriptsize
  \caption{Loss of Plasticity with Different Sequence Lengths in Continual Reinforcement Learning: Sequence length with highest value difference is \underline{underlined}.}
  \label{table:1_1}
  \centering
  \begin{tabular}{c||ccc}
    \toprule
    & \textit{64}  & \textit{256}  & \textit{1024}  \\
    \cmidrule(r){1-4}
    $T$     & \textit{Value Diff.}     & \textit{Value Diff.}  & \textit{Value Diff.} \\
    \midrule
    3      & -0.0094 $\pm$ 0.0169 & 0.0078 $\pm$ 0.0111 & 0.0124 $\pm$ 0.0063 \\
    15     & \underline{0.1970 $\pm$ 0.1981} & \underline{0.1493 $\pm$ 0.1855} & \underline{0.1026 $\pm$ 0.1036} \\
    \bottomrule
  \end{tabular}
\end{table}

\section{Conclusion} \label{sec:6}
We theoretically examine the impact of overparameterization on the plasticity of models in continual learning settings. Key contributions include analyzing how overparameterization affects the loss of plasticity in both linear and non-linear continual regression problems and deriving a closed-form expression for the expected loss of plasticity. Prior to this work, it was often assumed or accepted \textit{empirically} that increasing the number of hidden units or enlarging a model would reduce loss of plasticity. Our study, however, provides a solid \textit{theoretical foundation} confirming that increasing the number of trainable parameters indeed reduces loss of plasticity. Also, we demonstrate our findings across neural network models of varying sizes in both continual supervised learning and continual reinforcement learning. Through analyses of both linear models and non-linear models, particularly neural networks, we find that task similarity and the length of the training sequence are highly correlated with the loss of plasticity. Our results consistently demonstrate that overparameterization helps mitigate the loss of plasticity during continual adaptation. As a future direction, our theoretical insights suggest the potential to develop architecture-based algorithms to mitigate the loss of plasticity and to further investigate the effects and dynamics of overparameterized LLMs (e.g., transformers) on the plasticity-stability dilemma. 
%

\printbibliography

\newpage

\appendix 
\section{Appendix: Additional Lemmas}\label{ap:0}
In this section, we provide useful Lemmas used in the proof for obtaining the closed-form of the loss of plasticity in Theorem~\ref{thm:lop}. Lemma~\ref{lem:1} shows the solution for the constraint optimization in the continual regression problem. We use this Lemma to prove the Lemma~\ref{lem:a} mentioned in Section~\ref{sec:4}. Then, Lemma~\ref{lem:21} and Lemma~\ref{lem:22_2} show the expectations of weight discrepancies. These Lemmas will eventually be used to derive the closed-form solution in Theorem~\ref{thm:lop} and the subsequent Corollary~\ref{cor:lop_pf}.
\begin{lemma}[]\label{lem:1}
There is a unique solution for the weights $\theta_t$ to the constraint optimization in Eq.~\ref{eq:a2}, for every task $t \in\mathbb{T}$ in the training sequence:
\begin{align}
    &\theta_t = \theta_{t-1} + X_t(X_{t}^{\top}X_t)^{-1}(Y_t-X_{t}^{\top}\theta_{t-1}).
\end{align}

\begin{proof}

First, we define $\bar{\theta}=\theta-\theta_{t-1}$ to reformulate the optimization in Eq.~\ref{eq:a2}.
\begin{align}\label{eq:a5} 
    \min_{\theta} {||\bar{\theta}||}_{2}, \quad s.t. \quad X_{t}^{\top}\bar{\theta}=Y_t-X_{t}^{\top}\theta_{t-1} 
\end{align}

By using the Lagrange Multiplier $\lambda$, we can rewrite the optimization as
\begin{align}\label{eq:a_lm1_lm} 
        & \min_{\bar{\theta},\lambda} g(\bar{\theta},\lambda) = \min_{\bar{\theta},\lambda} \left( \frac{\bar{\theta}^{\top}\bar{\theta}}{2} + \lambda^{\top}[X_{t}^{\top}\bar{\theta}-(Y_t - X_{t}^{\top}\theta_{t-1})] \right).
\end{align}

To solve Eq.~\ref{eq:a_lm1_lm}, we utilize the first derivative of $g(\bar{\theta},\lambda)$,
\begin{align}\label{eq:a8} 
        & \frac{\partial}{\partial\bar{\theta}} g(\bar{\theta},\lambda)=\bar{\theta}+\lambda^{\top}X_{t}^{\top}=0 \nonumber\\
        & \bar{\theta}^{*}=-X_{t}\lambda \nonumber
\end{align}

Then, we apply the optimal solution $\bar{\theta}^{*}$ to the optimization constraints in Eq.~\ref{eq:a5},
\begin{align}      
        & X_{t}^{\top}\bar{\theta}^{*}=-X_{t}^{\top}X_t\lambda \nonumber\\
        & X_{t}^{\top}\bar{\theta}^{*}=Y_t - X_{t}^{\top}\theta_{t-1} \nonumber\\
        & \lambda = -(X_{t}^{\top}X_t)^{-1}(Y_t-X_{t}^{\top}\theta_{t-1}) \nonumber\\
        & \therefore \: \bar{\theta}^{*} = \theta_t -\theta_{t-1}=X_t(X_{t}^{\top}X_t)^{-1}(Y_t-X_{t}^{\top}\theta_{t-1})\nonumber
\end{align}

Finally, we can derive a solution for the weights $\theta_t$ for the optimization,
\begin{align}   
        & \theta_t = \theta_{t-1} + X_t(X_{t}^{\top}X_t)^{-1}(Y_t-X_{t}^{\top}\theta_{t-1}). \: 
\end{align}

\end{proof}

\end{lemma}
Furthermore, we are now interested in the theoretical definition and description of weight differences (e.g., squared norm) in continual linear tasks. By leveraging the similar analysis in \cite{lin2023theory} and \cite{belkin2020two}, we can derive the expected value of weight differences. Therefore, we can obtain the value of $\mathbb{E}[{||\theta_{1}^{'}-\theta_{T}^{*}||}^2]$. This value represents the expected value of square norm in weight difference between $\theta_{1}^{'}$ and $\theta_{T}^{*}$. For each notation, $\theta_{T}^{*}$ represents the weight after task $T$ where the model has been trained sequentially on tasks $\{1,2,...,T-1\}$. Meanwhile, $\theta_{1}^{'}$ can be seen as the weight optimized for a single task, where the initial weight $\theta_{1,0}$ is trained only on task $T$.
\begin{lemma}[]\label{lem:21}
If the model is in the overparameterized regime (where $p \geq N+2$), the expected difference between the weight ($\theta_1^{'}$, where $\mathcal{O}(\theta_{0},l\!=\!S_T)\rightarrow \theta_{1}^{'}$) optimized for a single task and the weight ($\theta_T^{*}$) trained across a sequence with length $|T|$ will be
\begin{align}
    &\mathbb{E}[{||\theta_{1}^{'}-\theta_{T}^{*}||}^2] = (1-\frac{N}{p}){||\theta_{0} - \theta_{T}^{*}||}^2 + \frac{N{\sigma}^{2}}{p-N-1}.
\end{align}

\begin{proof}

For any $t\in \mathbb{T}$, let's first define $\mathcal{P}_t$ as the projection on to the row space of $X_{t}^{\top}$ and define the pseudo-inverse of $X_{t}$ as in Eq.~\ref{eq:a9} and Eq.~\ref{eq:a92}, respectively.
\begin{align}\label{eq:a9} 
        &\mathcal{P}_t := X_t(X_{t}^{\top}X_t)^{-1}X_{t}^{\top}
\end{align}
\begin{align}\label{eq:a92}
        &X_{t}^{\dagger} := X_t(X_{t}^{\top}X_t)^{-1}
\end{align}

To estimate the expected value of the updated weight $\theta_1^{'}$, we will derive the single-task optimization based on the original initial weight parameter $\theta_{1,0}=\theta_0$ for task $T$. As $\mathcal{O}(\theta_{1,0},l\!=\!S_T) \rightarrow \theta_{1}^{'}$, by using the Lemma~\ref{lem:1}, we can obtain a value for $\theta_1^{'}$. For notational clarity and simplicity, we use $l\!=\!S_t$ to denote the case in which task $S_t$ is used for optimization.
\begin{align}\label{eq:a12_2} 
    & \theta_{1}^{'} = \theta_{0} + X_{T}(X_{T}^{\top}X_T)^{-1}(Y_{T}-X_{T}^{\top}\theta_{0})\nonumber\\
    & \quad = \theta_{0} + X_{T}(X_{T}^{\top}X_T)^{-1}(X_{T}^{\top}\theta_{T}^{*} +Z_{T} -X_{T}^{\top}\theta_{0})\nonumber\\
    & \quad = (I - \mathcal{P}_{T})\theta_{0} + \mathcal{P}_{T}\theta_{T}^{*} + X_{T}^{\dagger}Z_{T}
\end{align}

Then, we can rewrite the expectation of the weight difference by substituting $\theta_{1}^{'}$ with the expression from Eq.~\ref{eq:a12_2}.
\begin{align}\label{eq:a12_3} 
    & \mathbb{E}[{||\theta_{1}^{'}-\theta_{T}^{*}||}^2]\nonumber\\
    & = \mathbb{E}[{||(I - \mathcal{P}_{T})\theta_{0} - (I - \mathcal{P}_{T})\theta_{T}^{*} + X_{T}^{\dagger}Z_{T}||}^2]\nonumber \\
    & = \mathbb{E}[{||(I - \mathcal{P}_{T})(\theta_{0} - \theta_{T}^{*}) + X_{T}^{\dagger}Z_{T}||}^2]\nonumber \\
    & = \underbrace{\mathbb{E}[{||(I - \mathcal{P}_{T})(\theta_{0} - \theta_{T}^{*})||}^2]}_{(i)} + \underbrace{2\mathbb{E}[ \langle (I - \mathcal{P}_{T})(\theta_{0} - \theta_{T}^{*}), X_{T}^{\dagger}Z_{T} \rangle ]}_{(ii)} + \underbrace{\mathbb{E}[{||X_{T}^{\dagger}Z_{T}||}^2]}_{(iii)}
\end{align}
We can obtain a closed-form expectation by further analyzing each component in Eq.~\ref{eq:a12_3}. First, we examine part (i). To be specific, for step (a), we apply the Pythagorean theorem to derive the equivalence. Furthermore, since the projection matrix $\mathcal{P}_{T}$ is symmetric ($\mathcal{P}_{T}^{\top}=\mathcal{P}_{T}, \mathcal{P}_{T}^{2}=\mathcal{P}_{T}$), step (b) follows. Lastly, step (c) holds because the projection matrix $\mathcal{P}_{T}$ is orthogonal to $X_{T}$, which means it projects the $N$ sample space over the entire $p$ space.
\begin{align}\label{eq:a12_3_1} 
    & (i) \quad \mathbb{E}[{||(I - \mathcal{P}_{T})(\theta_{0} - \theta_{T}^{*})||}^2]\nonumber\\
    & \quad \overset{(a)}{=} \mathbb{E}[{||\theta_{0} - \theta_{T}^{*}||}^2] - \mathbb{E}[{||\mathcal{P}_{T}(\theta_{0} - \theta_{T}^{*})||}^2]\nonumber\\
    & \quad = \mathbb{E}[{||\theta_{0} - \theta_{T}^{*}||}^2] - \mathbb{E}[ (\theta_{0} - \theta_{T}^{*})^{\top} \mathcal{P}_{T}^{\top} \mathcal{P}_{T} (\theta_{0} - \theta_{T}^{*}) ]\nonumber\\
    & \quad \overset{(b)}{=} \mathbb{E}[{||\theta_{0} - \theta_{T}^{*}||}^2] - \mathbb{E}[ (\theta_{0} - \theta_{T}^{*})^{\top} \mathcal{P}_{T} (\theta_{0} - \theta_{T}^{*})] \nonumber \\
    & \quad = \mathbb{E}[{||\theta_{0} - \theta_{T}^{*}||}^2] - (\theta_{0} - \theta_{T}^{*})^{\top} \mathbb{E}[\mathcal{P}_{T}] (\theta_{0} - \theta_{T}^{*}) \nonumber \\
    & \quad \overset{(c)}{=} {||\theta_{0} - \theta_{T}^{*}||}^2 - \frac{N}{p}{||\theta_{0} - \theta_{T}^{*}||}^2 \nonumber\\
    & \quad = (1-\frac{N}{p}){||\theta_{0} - \theta_{T}^{*}||}^2 
\end{align}
Next, the second component (ii) is equal to zero, since $I - \mathcal{P}_{T}$ and $X_{T}^{\dagger}Z_{T}$ are orthogonal to each other.
\begin{align}\label{eq:a12_3_2} 
    & (ii) \quad 2\mathbb{E}[ \langle (I - \mathcal{P}_{T})(\theta_{0} - \theta_{T}^{*}), X_{T}^{\dagger}Z_{T} \rangle ] = 0 
\end{align}
Finally, we derive the result in the third part (iii). In detail, step (d) can be done using the trace trick technique. In step (e), $\mathbb{E}[Z_{T} Z_{T}^{\top}]$ can be expressed as $\sigma^{2}$, since it follows $Z_{T} \sim N(0,\sigma^{2}I_p)$. As a result, the third part can be summarized by apply the property of the inverse-Wishart distribution as proposed in~\citep{belkin2020two} as in step (f).
\begin{align}\label{eq:a12_3_3} 
    & (iii) \quad \mathbb{E}[{||X_{T}^{\dagger}Z_{T}||}^2]\nonumber\\
    & \quad = \mathbb{E}[ {||X_T(X_{T}^{\top}X_T)^{-1}Z_{T}||}^2 ]\nonumber\\
    & \quad = \mathbb{E}[ \textnormal{tr}((X_T(X_{T}^{\top}X_T)^{-1}Z_{T})^{\top} (X_T(X_{T}^{\top}X_T)^{-1}Z_{T})) ]\nonumber\\
    & \quad = \mathbb{E}[ \textnormal{tr}( Z_{T}^{\top}(X_{T}^{\top}X_T)^{-1}(X_{T}^{\top}X_T)(X_{T}^{\top}X_T)^{-1}Z_{T} ) ]\nonumber\\
    & \quad \overset{(d)}{=} \mathbb{E}[ \textnormal{tr}( (X_{T}^{\top}X_T)^{-1}(X_{T}^{\top}X_T)(X_{T}^{\top}X_T)^{-1} Z_{T} Z_{T}^{\top})]\nonumber\\
    & \quad = \mathbb{E}[ \textnormal{tr}( (X_{T}^{\top}X_T)^{-1} Z_{T} Z_{T}^{\top} ) ] \nonumber\\
    & \quad =  \textnormal{tr}( \mathbb{E}[(X_{T}^{\top}X_T)^{-1} Z_{T} Z_{T}^{\top}] ) \nonumber\\
    & \quad =  \textnormal{tr}( \mathbb{E}[(X_{T}^{\top}X_T)^{-1}] \mathbb{E}[[Z_{T} Z_{T}^{\top}] ) \nonumber\\
    & \quad \overset{(e)}{=}  \sigma^{2}\textnormal{tr}( \mathbb{E}[(X_{T}^{\top}X_T)^{-1}] ) \nonumber\\
    & \quad \overset{(f)}{=} \frac{N{\sigma}^{2}}{p-N-1}
\end{align}

Therefore, applying the results from each part in Eq.~\ref{eq:a12_3}, we can finally derive the expectation as follows,
\begin{align}\label{eq:a12_3_4} 
    & \mathbb{E}[{||\theta_{1}^{'}-\theta_{T}^{*}||}^2] = (1-\frac{N}{p}){||\theta_{0} - \theta_{T}^{*}||}^2 + \frac{N{\sigma}^{2}}{p-N-1}. \: 
\end{align}
\end{proof}

\end{lemma}
Also, Lemma~\ref{lem:22_2} describes the general form of the expected difference between the current task weight ($\theta_{t}$) and the optimal weights of the other tasks ($\theta_{i}^{*}$).
\begin{lemma}[]\label{lem:22_2}
(Lemma B.2 in \cite{lin2023theory}) If the model is in the overparameterized regime (where $p \geq N+2$), the expected difference between the task weight ($\theta_{t}$) at time $t$ and a previous task weight ($\theta_i^{*}$, $i \in \{1,\cdots,t\}$) will be
\begin{align}
    &\mathbb{E}[{||\theta_{t}-\theta_{i}^{*}||}^2] \nonumber \\
    & = (1-\frac{N}{p})^{t}{||\theta_{0}-\theta_{i}^{*}||}^2 + \sum_{k=1}^{t} (1-\frac{N}{p})^{t-k} \frac{N}{p} {||\theta_{k}^{*}-\theta_{i}^{*}||}^2 + \frac{N{\sigma}^{2}}{p-N-1} \sum_{k=1}^{t} (1-\frac{N}{p})^{t-k}.
\end{align}

\begin{proof} 

For the generalized form of the expectation of the difference between $\theta_{t+1}$ and $\theta_i^{*}$, we can derive by using the Lemma~\ref{lem:1},
\begin{align}\label{eq:a10} 
        & \theta_{t+1} = (I - X_{t+1}(X_{t+1}^{\top}X_{t+1})^{-1}X_{t+1}^{\top})\theta_t + X_{t+1}(X_{t+1}^{\top}X_{t+1})^{-1}Y_{t+1}\nonumber\\
        & = (I - X_{t+1}(X_{t+1}^{\top}X_{t+1})^{-1}X_{t+1}^{\top})\theta_t + X_{t+1}(X_{t+1}^{\top}X_{t+1})^{-1}(X_{t+1}^{\top}\theta_{t+1}^{*}+Z_{t+1})\nonumber\\ 
        & = (I-\mathcal{P}_{t+1})\theta_t + \mathcal{P}_{t+1}\theta_{t+1}^{*} + X_{t+1}^{\dagger}Z_{t+1}.
\end{align}

Eq.~\ref{eq:a10} shows that trained model with $\theta_{t+1}$ is obtained with the interpolation of previous learned model weight $\theta_t$, optimal model of $\theta_{t+1}^{*}$, and its noise $Z_{t+1}$. If we define $H=(I-\mathcal{P}_{t+1})(\theta_t-\theta_{i}^{*})+\mathcal{P}_{t+1}(\theta_{t+1}^{*}-\theta_{i}^{*})= (I-\mathcal{P}_{t+1})\theta_t+\mathcal{P}_{t+1}\theta_{t+1}^{*}-\theta_{i}^{*}$, we can now reformulate the expectation of weight difference ($\mathbb{E}[{||\theta_{t+1}-\theta_{i}^{*}||}^2]$) with Eq.~\ref{eq:a10} and the term $H$.
\begin{align}\label{eq:a11} 
        & \mathbb{E}[{||\theta_{t+1}-\theta_{i}^{*}||}^2] \quad (i \in [t]) \nonumber\\
        & = \mathbb{E}[{||H + X_{t+1}^{\dagger}Z_{t+1}||}^2]\nonumber\\
        & = \mathbb{E}[{||H||}^2] + 2\mathbb{E}[\langle H,X_{t+1}^{\dagger}Z_{t+1} \rangle] + \mathbb{E}[{||X_{t+1}^{\dagger}Z_{t+1}||}^2]\nonumber\\
        & = (1-\frac{N}{p})\mathbb{E}[{||\theta_{t}-\theta_{i}^{*}||}^2] + \frac{N}{p}{||\theta_{t+1}^{*}-\theta_{i}^{*}||}^2 + \frac{N{\sigma}^{2}}{p-N-1}. 
\end{align}

The proof of Eq.~\ref{eq:a11} is provided in~\citep{lin2023theory}, and it follows a process similar to that used in the proof of Lemma~\ref{lem:21}. Additionally, we can obtain the equation for $\mathbb{E}[{||\theta_{t}-\theta_{i}^{*}||}^2]$ by following derivations. To be specific, step (a) follows from applying the recursion, also with the assumption that the initial weight $\theta_{0}=\theta_{1,0}$ is considered to be the same as $\theta_{r,0}$.
\begin{align}\label{eq:a12} 
        & \mathbb{E}[{||\theta_{t}-\theta_{i}^{*}||}^2]\nonumber\\
        & = (1-\frac{N}{p})\mathbb{E}[{||\theta_{t-1}-\theta_{i}^{*}||}^2] + \frac{N}{p}{||\theta_{t}^{*}-\theta_{i}^{*}||}^2 + \frac{N{\sigma}^{2}}{p-N-1}\nonumber\\
        & = (1-\frac{N}{p})((1-\frac{N}{p})\mathbb{E}[{||\theta_{t-2}-\theta_{i}^{*}||}^2] + \frac{N}{p}{||\theta_{t-1}^{*}-\theta_{i}^{*}||}^2 + \frac{N{\sigma}^{2}}{p-N-1}) + \frac{N}{p}{||\theta_{t}^{*}-\theta_{i}^{*}||}^2 \nonumber\\
        & \quad\quad + \frac{N{\sigma}^{2}}{p-N-1}\nonumber\\
        & \overset{(a)}{=}  (1-\frac{N}{p})^{t}\mathbb{E}[{||\theta_{0}-\theta_{i}^{*}||}^2] + \sum_{k=1}^{t} (1-\frac{N}{p})^{t-k} \frac{N}{p} {||\theta_{k}^{*}-\theta_{i}^{*}||}^2 + \frac{N{\sigma}^{2}}{p-N-1} \sum_{k=1}^{t} (1-\frac{N}{p})^{t-k}\nonumber\\
        & = (1-\frac{N}{p})^{t}{||\theta_{0}-\theta_{i}^{*}||}^2 + \sum_{k=1}^{t} (1-\frac{N}{p})^{t-k} \frac{N}{p} {||\theta_{k}^{*}-\theta_{i}^{*}||}^2 + \frac{N{\sigma}^{2}}{p-N-1} \sum_{k=1}^{t} (1-\frac{N}{p})^{t-k}. 
\end{align}
\end{proof}
\end{lemma}

\section{Appendix: Detailed Proofs for the Loss of Plasticity in Linear Models}\label{ap:1}
In this section, we provide a detailed proof of Theorem~\ref{thm:lop} by using other Lemmas to derive a closed-form solution for the loss of plasticity in the model. We first begin the proof by using the definition of the loss of plasticity as described in Section~\ref{sec:3}. Then, we apply Lemma~\ref{lem:21} and Lemma~\ref{lem:22_2} to express each expected value term of the weight differences. Recall from the previous sections that we defined the overparameterization ratio as $c:=1-\frac{N}{p}$. These steps allow us to finalize the expression for the loss of plasticity after $T$-th task ($\mathbb{E}[P_T]$). Furthermore, we derive Corollary~\ref{cor:lop_pf} and Corollary~\ref{cor:lop_pf_general_num} as a consequence of Theorem~\ref{thm:lop}.

\begin{theorem}[]\label{thm:lop_pf}
If the model is in the overparameterized regime (where $p \geq N+2$), the expected loss of plasticity after $T$ tasks will be as follows:
\begin{align}
    &\mathbb{E}[P_T] = (c^{T}-c){||\theta_0-\theta_{T}^{*}||}^2 + \sum_{k=1}^{T}c^{T-k}(1-c){||\theta_{k}^{*}-\theta_{T}^{*}||}^{2} + (c - c^{T})\frac{p{\sigma}^{2}}{p-N-1}.
\end{align}

\begin{proof}

We start with the definition of the model's loss of plasticity to derive an expression for the expected value. Furthermore, by using the predefined loss function ($\mathcal{L}$) as given in Eq.~\ref{eq:a3}, the expression for the loss of plasticity after the $t$-th task can be simplified to Eq.~\ref{eq:a13}.  
\begin{align}\label{eq:a13} 
    & P_{t} =\mathcal{L}_{l\!=\!S_{t}}(\mathcal{O}(\theta_{t,0},l\!=\!S_{t})\rightarrow \theta_{t}) - \mathcal{L}_{l\!=\!S_{t}}(\mathcal{O}(\theta_{r,0},l\!=\!S_{t})\rightarrow \theta_r) \nonumber \\
    &\quad \quad = {||\theta_t-\theta_{t}^{*}||}^{2} - {||\theta_r-\theta_{t}^{*}||}^{2}
\end{align}

We can now derive an expression for the expectation of the loss of plasticity by substituting the expected values with the previous results. In step (a), we first used Lemma~\ref{lem:21} and Lemma~\ref{lem:22_2} to replace each term in the definition of the loss of plasticity. Next, in step (b), we can finalize our closed-form expression by eliminating the expectation in the first term, as the difference between the initial weight and the optimal weight is deterministic. For insight, initialization in machine learning seems to play an important role in overall training. However, based on our theoretical results, simply reducing the norm or scale of the initial weights has limited effectiveness in mitigating the loss of plasticity; proper initialization itself cannot be proven to eliminate the loss of plasticity completely. As shown in our derivation (Eq.~\ref{eq:a14}), if the initial weights $\theta_{0}$ are set very close to the final optimal weights $\theta_{T}^{*}$, the first term can be made arbitrarily small, which helps reduce the overall loss of plasticity. However, the second and third terms in the equation are independent of the initial weights, and thus the loss of plasticity caused by weight updates still persists. Therefore, while carefully tuning the initial weights in a continual learning setting may help reduce the loss of plasticity to some extent, we found that it does not achieve the asymptotic zero loss effect observed in the overparameterized regime. 

\begin{align}\label{eq:a14} 
    &\mathbb{E}[P_T] = \mathbb{E}[{||\theta_T-\theta_{T}^{*}||}^{2} - {||\theta_r-\theta_{T}^{*}||}^{2}]\nonumber\\
    & = \mathbb{E}[{||\theta_T-\theta_{T}^{*}||}^{2} - {||\theta_{1}^{'}-\theta_{T}^{*}||}^{2}] \quad\quad (\because \theta_{r,0}= \theta_{1,0}, \: \mathcal{O}(\theta_{1,0},l\!=\!S_{T}) \rightarrow \theta_{1}^{'})\nonumber\\
    &\overset{(a)}{=} (1-\frac{N}{p})^{T}\mathbb{E}[{||\theta_0-\theta_{T}^{*}||}^2] + \sum_{k=1}^{T} (1-\frac{N}{p})^{T-k} \frac{N}{p} {||\theta_{k}^{*}-\theta_{T}^{*}||}^2 + \frac{N{\sigma}^{2}}{p-N-1} \sum_{k=1}^{T} (1-\frac{N}{p})^{T-k}\nonumber\\
    & \quad - \left[(1-\frac{N}{p})\mathbb{E}[{||\theta_{0} - \theta_{T}^{*}||}^2] + \frac{N{\sigma}^{2}}{p-N-1} \right]\nonumber\\
    &= \left[ (1-\frac{N}{p})^{T}-(1-\frac{N}{p}) \right] \mathbb{E}[{||\theta_0-\theta_{T}^{*}||}^2] +\sum_{k=1}^{T} (1-\frac{N}{p})^{T-k} \frac{N}{p}{||\theta_{k}^{*}-\theta_{T}^{*}||}^{2}\nonumber\\
    &\quad + \left[ \sum_{k=1}^{T} (1-\frac{N}{p})^{T-k} -1 \right] \frac{N{\sigma}^{2}}{p-N-1}\nonumber\\ 
    &= (c^{T}-c)\mathbb{E}[{||\theta_0-\theta_{T}^{*}||}^2] + \sum_{k=1}^{T}c^{T-k}(1-c){||\theta_{k}^{*}-\theta_{T}^{*}||}^{2} \nonumber\\
    &\quad + \left( \frac{1-(1-\frac{N}{p})^{T}}{1-(1-\frac{N}{p})}-1 \right) \frac{N{\sigma}^{2}}{p-N-1} \quad\quad (\because c:=1-\frac{N}{p})\nonumber\\
    &= (c^{T}-c)\mathbb{E}[{||\theta_0-\theta_{T}^{*}||}^2] + \sum_{k=1}^{T}c^{T-k}(1-c){||\theta_{k}^{*}-\theta_{T}^{*}||}^{2} + (c - c^{T})\frac{p{\sigma}^{2}}{p-N-1} \nonumber \\
    &\overset{(b)}{=} (c^{T}-c){||\theta_0-\theta_{T}^{*}||}^2 + \sum_{k=1}^{T}c^{T-k}(1-c){||\theta_{k}^{*}-\theta_{T}^{*}||}^{2} + (c - c^{T})\frac{p{\sigma}^{2}}{p-N-1}. \: 
\end{align} 
\end{proof}
\end{theorem}

\begin{corollary}[]\label{cor:lop_pf}
\textbf{[No Loss of Plasticity with Infinite-Parameter Linear Model]} 
Consider a linear model $X^{\top}\theta$ with initial weights $\theta_0$ such that $\left\Vert \theta_0 \right\Vert^2 =o(p)$. If the squared norm of the optimal weights for each task satisfies $\left\Vert \theta_t^* \right\Vert^2 =o(p)$ for all $t \in [T]$ as $p \rightarrow \infty$, then the expected loss of plasticity after task $T$ satisfies
\begin{align}
    & \lim_{p \rightarrow \infty} \mathbb{E}[P_T] = 0 .
\end{align}

\begin{proof}

Based on the results from Theorem~\ref{thm:lop}, we obtain a closed-form expression for the expected loss of plasticity after $T$ tasks. In the overparameterized regime where the number of parameters $p$ approaches infinity, the overparameterization ratio $c$ converges to 1 by definition. 

\begin{align}
    & \mathbb{E}[P_T] = \underbrace{(c^{T}-c){||\theta_0-\theta_{T}^{*}||}^2}_{(i)} + \underbrace{\sum_{k=1}^{T}c^{T-k}(1-c){||\theta_{k}^{*}-\theta_{T}^{*}||}^{2}}_{(ii)} + \underbrace{(c - c^{T})\frac{p{\sigma}^{2}}{p-N-1}}_{(iii)} 
\end{align}

By closely examining the closed-form expression of the expected loss of plasticity, we observe that term (i) converges to zero as $c$ approaches 1, since $(c^T-c)$ vanishes and the remaining factors remain finite under our assumptions. Also, term (ii) converges to zero due to the $(1-c)$ factor, while the weight difference terms remain finite. Finally, term (iii) vanishes because of the $(c-c^T)$ factor, while its coefficient remains finite. Detailed derivation is described as follows. At step (c), we applied the binomial approximation since $\frac{N}{p} \ll 1$ as $p$ approaches infinity, and used the condition that the squared norm of each weight satisfies $o(p)$.

\begin{align}
    & \lim_{p \rightarrow \infty}\mathbb{E}[P_T] = \lim_{p \rightarrow \infty}  \left( (c^{T}-c){||\theta_0-\theta_{T}^{*}||}^2 + \sum_{k=1}^{T}c^{T-k}(1-c){||\theta_{k}^{*}-\theta_{T}^{*}||}^{2} + (c - c^{T})\frac{p{\sigma}^{2}}{p-N-1} \right) \nonumber \\
    & = \lim_{p \rightarrow \infty}  \left((1-\frac{N}{p})^{T}-(1-\frac{N}{p})\right){||\theta_0-\theta_{T}^{*}||}^2 + \lim_{p \rightarrow \infty} \sum_{k=1}^{T}(1-\frac{N}{p})^{T-k}(1-(1-\frac{N}{p})){||\theta_{k}^{*}-\theta_{T}^{*}||}^{2}  \nonumber \\
    & \quad \quad \quad+ \lim_{p \rightarrow \infty} \left((1-\frac{N}{p}) - (1-\frac{N}{p})^{T}\right)\frac{p{\sigma}^{2}}{p-N-1}  \nonumber \\
    & \overset{(c)}{=} \lim_{p \rightarrow \infty}  \left((1-T\frac{N}{p})-(1-\frac{N}{p})\right) \cdot p \cdot \frac{o(p)}{p} + \lim_{p \rightarrow \infty} \sum_{k=1}^{T}(1-\frac{N}{p})^{T-k} \cdot N \cdot \frac{o(p)}{p}  \nonumber \\
    & \quad \quad \quad + \lim_{p \rightarrow \infty} \left((1-\frac{N}{p}) - (1-\frac{N}{p})^{T}\right)\frac{{\sigma}^{2}}{1-\frac{N}{p}-\frac{1}{p}}  \nonumber \\
    & = \lim_{p \rightarrow \infty}  \left(N-NT\right) \cancelto{0}{\frac{o(p)}{p}} + \sum_{k=1}^{T}\lim_{p \rightarrow \infty}(1-\cancelto{0}{\frac{N}{p}})^{T-k} N \cancelto{0}{\frac{o(p)}{p}} + \lim_{p \rightarrow \infty} \left((1-\cancelto{0}{\frac{N}{p}}) - (1-\cancelto{0}{\frac{N}{p}})^{T}\right)\frac{{\sigma}^{2}}{1-\cancelto{0}{\frac{N}{p}}-\cancelto{0}{\frac{1}{p}}}  \nonumber \\
    & =0 
\end{align}

Therefore, we can conclude that a linear network with an infinite number of parameters leads to no model plasticity degradation during continual learning, resulting in no expected loss of plasticity after $T$ tasks. \end{proof}

\end{corollary}

\begin{corollary}[]\label{cor:lop_pf_general_num}
\textbf{[Generalization Across Training Sample Sizes and Noise Variances in Continual Learning with Infinite-Parameter Linear Model]}
Consider a linear model $X^{\top}\theta$ with initial weights $\theta_0$ such that $\left\Vert \theta_0 \right\Vert^2 =o(p)$. If, for each task $t \in [T]$ in continual regression, the number of training samples is $N_t$ and the noise level is $\sigma_t$, and if the squared norm of the optimal weights for each task satisfies $\left\Vert \theta_t^* \right\Vert^2 =o(p)$ for all $t$ as $p \rightarrow \infty$, then the expected loss of plasticity after task $T$ still satisfies
\begin{align}
    & \lim_{p \rightarrow \infty} \mathbb{E}[P_T] = 0 .
\end{align}

\begin{proof}

In this corollary, we show that allowing each task to have its own number of training samples and noise variance does not alter the original claim that the model does not suffer from the loss of plasticity as long as it remains overparameterized across all tasks (i.e., $p \geq N_t +2$ and $Z_t \sim \mathcal{N}(0,\sigma_t^2 I_p)$). We thus relax the assumption that all tasks in the continual learning sequence share the same number of training samples and noise level. As mentioned in Section~\ref{sec:3}, each task $t \in [T]$ is allowed to have its own sample size $N_t$ and noise variance $\sigma_t$. Then, based on the results of Theorem~\ref{thm:lop}, we obtain expressions for the expected loss of plasticity after $T$ tasks that account for varying numbers of training samples and noise levels. The analysis can be carried out separately for each task, allowing for different sample sizes and noise levels.

\begin{align}\label{eq:a_extra1} 
    &\mathbb{E}[P_T] =  (1-\frac{N_T}{p})\mathbb{E}[{||\theta_{T-1}-\theta_{T}^{*}||}^2] + \frac{N_T}{p} {||\theta_{T}^{*}-\theta_{T}^{*}||}^2 + \frac{N_T{\sigma_T}^{2}}{p-N_T-1} \nonumber\\
    & \quad \quad \quad \quad  - \left[(1-\frac{N_T}{p})\mathbb{E}[{||\theta_{0} - \theta_{T}^{*}||}^2] + \frac{N_T{\sigma_T}^{2}}{p-N_T-1} \right]\nonumber \\
    & \quad \quad \quad = (1-\frac{N_T}{p})  \left[  (1-\frac{N_{T-1}}{p})\mathbb{E}[{||\theta_{T-2}-\theta_{T}^{*}||}^2] + \frac{N_{T-1}}{p} {||\theta_{T-1}^{*}-\theta_{T}^{*}||}^2 + \frac{N_{T-1}\sigma_{T-1}^{2}}{p-N_{T-1}-1}  \right] \nonumber \\
    & \quad \quad \quad \quad + \frac{N_{T}}{p} {||\theta_{T}^{*}-\theta_{T}^{*}||}^2 + \frac{N_T{\sigma_T}^{2}}{p-N_T-1}  - \left[(1-\frac{N_T}{p})\mathbb{E}[{||\theta_{0} - \theta_{T}^{*}||}^2] + \frac{N_T{\sigma_T}^{2}}{p-N_T-1} \right] \nonumber \\
    & \quad \quad \quad = \mathbb{E}[||\theta_{0}-\theta_{T}^{*}||^2] \cdot \prod_{k=1}^{T}(1-\frac{N_k}{p}) \nonumber \\
    & \quad \quad \quad \quad + \frac{N_T}{p} {||\theta_{T}^{*}-\theta_{T}^{*}||}^2+ (1-\frac{N_T}{p})\frac{N_{T-1}}{p} {||\theta_{T-1}^{*}-\theta_{T}^{*}||}^2 + \cdots + (1-\frac{N_T}{p})\cdots(1-\frac{N_2}{p})\frac{N_{1}}{p}{||\theta_{1}^{*}-\theta_{T}^{*}||}^2 \nonumber \\
    & \quad \quad \quad \quad +  \frac{N_T{\sigma_T}^{2}}{p-N_T-1} +  (1-\frac{N_T}{p})\frac{N_{T-1}{\sigma_{T-1}}^{2}}{p-N_{T-1}-1} + \cdots + (1-\frac{N_T}{p})\cdots(1-\frac{N_2}{p})\frac{N_{1}{\sigma_{1}}^{2}}{p-N_{1}-1} \nonumber \\
    & \quad \quad \quad \quad  - \left[(1-\frac{N_T}{p})\mathbb{E}[{||\theta_{0} - \theta_{T}^{*}||}^2] + \frac{N_T{\sigma_T}^{2}}{p-N_T-1} \right]\nonumber \\
    & \quad \quad \quad = \left( \prod_{k=1}^{T}(1-\frac{N_k}{p}) - (1-\frac{N_T}{p}) \right) \cdot {||\theta_{0} - \theta_{T}^{*}||}^2 \nonumber \\
    & \quad \quad \quad \quad + \frac{N_T}{p} {||\theta_{T}^{*}-\theta_{T}^{*}||}^2+ (1-\frac{N_T}{p})\frac{N_{T-1}}{p} {||\theta_{T-1}^{*}-\theta_{T}^{*}||}^2 + \cdots + (1-\frac{N_T}{p})\cdots(1-\frac{N_2}{p})\frac{N_{1}}{p}{||\theta_{1}^{*}-\theta_{T}^{*}||}^2 \nonumber \\
    & \quad \quad \quad \quad  +  (1-\frac{N_T}{p})\frac{N_{T-1}{\sigma_{T-1}}^{2}}{p-N_{T-1}-1} + \cdots + (1-\frac{N_T}{p})\cdots(1-\frac{N_2}{p})\frac{N_{1}{\sigma_{1}}^{2}}{p-N_{1}-1} 
\end{align}

From the definition of the overparameterization ratio, we can interpret $1-\frac{N_t}{p}$ as the task-specific overparameterization ratio $c_t$. Therefore, in the overparameterized regime, where the number of parameters $p$ approaches infinity, each task's overparameterization ratio $c_t$ converges to 1 by definition. At step (d), each term in the expression converges to zero as $p \rightarrow \infty$. More specifically, in the first term, only the remaining components are strictly of order $p^{-1}$ or smaller, and the rest of terms contains zero terms that ultimately leading to zero loss of plasticity.

\begin{align}
    & \lim_{p \rightarrow \infty}\mathbb{E}[P_T] = \lim_{p \rightarrow \infty}  \left( (\prod_{k=1}^{T}(1-\frac{N_k}{p}) - (1-\frac{N_T}{p})) \cdot {||\theta_{0} - \theta_{T}^{*}||}^2 \right) \nonumber \\
    & \quad \quad \quad \quad + \lim_{p \rightarrow \infty}  \left( \frac{N_T}{p} {||\theta_{T}^{*}-\theta_{T}^{*}||}^2+ (1-\frac{N_T}{p})\frac{N_{T-1}}{p} {||\theta_{T-1}^{*}-\theta_{T}^{*}||}^2 + \cdots + (1-\frac{N_T}{p})\cdots(1-\frac{N_2}{p})\frac{N_{1}}{p}{||\theta_{1}^{*}-\theta_{T}^{*}||}^2  \right) \nonumber \\
    & \quad \quad \quad \quad  +  \lim_{p \rightarrow \infty}  \left( (1-\frac{N_T}{p})\frac{N_{T-1}{\sigma_{T-1}}^{2}}{p-N_{T-1}-1} + \cdots + (1-\frac{N_T}{p})\cdots(1-\frac{N_2}{p})\frac{N_{1}{\sigma_{1}}^{2}}{p-N_{1}-1} \right) \nonumber
\end{align}

\begin{align}
    & \quad \quad \quad \quad \quad = \lim_{p \rightarrow \infty}  \left( ((1-\frac{N_1}{p})\cdots(1-\frac{N_T}{p}) - (1-\frac{N_T}{p})) \cdot p \cdot \frac{{||\theta_{0} - \theta_{T}^{*}||}^2}{p} \right) \nonumber \\
    & \quad \quad \quad \quad + \lim_{p \rightarrow \infty}  \left( N_T \frac{{||\theta_{T}^{*}-\theta_{T}^{*}||}^2}{p}+ (1-\frac{N_T}{p}) N_{T-1} \frac{{||\theta_{T-1}^{*}-\theta_{T}^{*}||}^2}{p} + \cdots + (1-\frac{N_T}{p})\cdots(1-\frac{N_2}{p})N_{1} \frac{{||\theta_{1}^{*}-\theta_{T}^{*}||}^2}{p}  \right) \nonumber \\
    & \quad \quad \quad \quad  +  \lim_{p \rightarrow \infty}  \left( (1-\frac{N_T}{p})\frac{ \frac{N_{T-1}}{p}{\sigma_{T-1}}^{2}}{1-\frac{N_{T-1}}{p}-\frac{1}{p}} + \cdots + (1-\frac{N_T}{p})\cdots(1-\frac{N_2}{p})\frac{ \frac{N_{1}}{p}{\sigma_{1}}^{2}}{1-\frac{N_{1}}{p}-\frac{1}{p}} \right) \nonumber \\
    & \quad \quad \quad \quad \quad \overset{(d)}{=} \lim_{p \rightarrow \infty}  \left( ((\cancelto{}{p}-N_1)\cdots(\cancelto{}{1}-\frac{N_T}{p}) - (\cancelto{}{p}-N_T)) \cdot \cancelto{0}{\frac{o(p)}{p}} \right) \nonumber \\
    & \quad \quad \quad \quad + \lim_{p \rightarrow \infty}  \left( N_T \cancelto{0}{\frac{o(p)}{p}}+ (1-\cancelto{0}{\frac{N_T}{p}}) N_{T-1} \cancelto{0}{\frac{o(p)}{p}} + \cdots + (1-\cancelto{0}{\frac{N_T}{p}})\cdots(1-\cancelto{0}{\frac{N_2}{p}})N_{1} \cancelto{0}{\frac{o(p)}{p}}  \right) \nonumber \\
    & \quad \quad \quad \quad  +  \lim_{p \rightarrow \infty}  \left( (1-\cancelto{0}{\frac{N_T}{p}})\frac{ \cancelto{0}{\frac{N_{T-1}}{p}}{\sigma_{T-1}}^{2}}{1-\cancelto{0}{\frac{N_{T-1}}{p}}-\cancelto{0}{\frac{1}{p}}} + \cdots + (1-\cancelto{0}{\frac{N_T}{p}})\cdots(1-\cancelto{0}{\frac{N_2}{p}})\frac{ \cancelto{0}{\frac{N_{1}}{p}}{\sigma_{1}}^{2}}{1-\cancelto{0}{\frac{N_{1}}{p}}-\cancelto{0}{\frac{1}{p}}} \right) \nonumber \\
    & \quad \quad \quad \quad \quad = 0 
\end{align}

Therefore, we conclude that a linear model with infinitely many parameters does not suffer from plasticity degradation during continual learning, resulting in no expected loss of plasticity after $T$ tasks. Moreover, relaxing the assumption that all tasks share identical training sample sizes and noise levels does not affect the final result. We adopt these simplifying assumptions only to streamline the representation of the final theoretical result, which aggregates the terms computed across tasks to derive the final loss of plasticity. These assumptions improve interpretability without changing the core findings. As verified in this corollary, the sample sizes and noise levels need not be identical across tasks, provided the model maintains its overparameterization across all tasks. \end{proof}

\end{corollary}

\section{Appendix: Detailed Proofs for the Loss of Plasticity in Neural Networks}\label{ap:1_2}
Based on the continual learning setting with a neural network, we present several useful lemmas that are used in the proof of the closed-form expression for the loss of plasticity in Theorem~\ref{thm:lop_ntk}. Lemma~\ref{lem:n_1} characterizes the differences in weights across continual task updates, while Lemma~\ref{lem:n_2} provides the expected value of weight discrepancies during continual learning. By combining these lemmas, the closed-form solution can be derived as shown in Theorem~\ref{thm:lop_ntk}. Furthermore, we derive Corollary~\ref{cor:lop_ntk_pf} and Corollary~\ref{cor:lop_ntk_pf_general_num} as a consequence of Theorem~\ref{thm:lop_ntk}.
\begin{lemma}[]\label{lem:n_1}
Under the NTK regime, there exists a unique solution for the weights $\theta_t$ for every task $t \in [T]$ in the training sequence:
\begin{align}
    &\theta_{t} - \theta_{t-1} = - \frac{\partial f(X_t,\theta_{t-1})}{\partial \theta}^{\dagger} \cdot (f(X_t,\theta_{t-1}) - Y_t) \nonumber \\
    & \quad \quad \quad \quad =  - \frac{\partial f(X_{t},\theta_{t-1})}{\partial \theta}^{\top} \left( \frac{\partial f(X_{t},\theta_{t-1})}{\partial \theta} \cdot \frac{\partial f(X_{t},\theta_{t-1})}{\partial \theta}^{\top} \right)^{-1} \cdot \left(f(X_{t},\theta_{t-1}) - Y_{t}\right).
\end{align}

\begin{proof} 

Based on Neural Tangent Kernel (NTK) analysis, as the model width goes to infinity (i.e., the parameter size $D$ at each layer becomes infinite), the network becomes significantly overparameterized. In this case, it is well-observed and verified that the training dynamics fall into the NTK regime, leading to lazy training~\citep{chizat2019lazy,jacot2018neural,lee2019wide}. 

This implies that the weights do not deviate significantly from their initialization point. Therefore, we can now approximate the original function using a first-order Taylor expansion around the initial weights $\theta_0$ (or equivalently, the previous task weights $\theta_{t-1}$), which facilitates deriving the relationship between weights across different tasks. Higher-order terms in this Taylor expansion can be neglected, with the approximation error (step (a)) being inversely proportional to the number of parameters~\citep{bai2019beyond,liu2020linearity}.

\begin{align}\label{eq:non_02} 
    & f(X,\theta) = f(X,\theta_{0}) + \nabla f(X,\theta_0)^{\top}(\theta-\theta_0) + \underbrace{ \frac{1}{2}(\theta-\theta_0)^{\top}\nabla^2 f(X,\theta_0) (\theta-\theta_0) + \cdots }_{\text{higher order terms}} \nonumber \\
    & \quad \quad \quad\quad \overset{(a)}{=} f(X,\theta_{0}) + \frac{\partial f(X,\theta_0)}{\partial \theta}(\theta-\theta_0) + O(\frac{1}{\sqrt{D}}) \nonumber \\
    & \quad \quad \quad\quad = f(X,\theta_{0}) + \frac{\partial f(X,\theta_0)}{\partial \theta}(\theta-\theta_0) \quad \quad (\because when \: D \rightarrow \infty) 
\end{align}

We now examine the update of the weight parameters for task $t$. The weight at time step $i$ is denoted as $\theta_{(i)}^t$ (hereafter denoted as $\theta_{(i)}$ for convenience) and is updated via gradient descent, as described in Eq.~\ref{eq:non_03_1}. At each step, it computes the gradient of ${L}_{t}(\theta) = \frac{1}{2}\left \Vert f(X,\theta_{(i)}) -Y \right\Vert^2$ for the parameter update. Additionally, we set $\alpha$ to be sufficiently small. 

\begin{align}\label{eq:non_03_1} 
    & \theta_{(i+1)} = \theta_{(i)} - \alpha \frac{\partial {L}}{\partial\theta}
\end{align}

\begin{align}\label{eq:non_03_1_1} 
    & \frac{\theta_{(i+1)}-\theta_{(i)}}{\alpha} = \frac{\partial\theta}{\partial i}=-\frac{\partial {L}}{\partial \theta} = -\frac{\partial}{\partial \theta} \left[ \frac{1}{2}(f(X,\theta_{(i)})-Y)^{\top}(f(X,\theta_{(i)})-Y) \right] \nonumber \\ 
    & \quad \quad \quad = - \frac{\partial f(X,\theta_{(i)}) }{\partial \theta}^{\top}(f(X,\theta_{(i)})-Y) \nonumber \\
    & \frac{d}{di}(f(X,\theta_{(i)})-Y) = \frac{d}{di}(f(X,\theta_{(i)}))=\frac{\partial f(X,\theta_{(i)})}{\partial \theta} \cdot \frac{\partial \theta}{\partial i} \nonumber \\
    & \quad \quad \quad = - \frac{\partial f(X,\theta_{(i)}) }{\partial \theta} \cdot \frac{\partial {L}}{\partial \theta} \nonumber \\
    & \quad \quad \quad = - \frac{\partial f(X,\theta_{(i)}) }{\partial \theta} \cdot \frac{\partial f(X,\theta_{(i)}) }{\partial \theta}^{\top}(f(X,\theta_{(i)})-Y) \nonumber \\
    & \quad \quad \quad = - NTK[X,X] \cdot (f(X,\theta_{(i)})-Y) 
\end{align}

From the ordinary differential equation, we can obtain the exact solution to Eq.~\ref{eq:non_03_1_1}, since the NTK remains constant throughout training in the NTK regime and is diagonalizable.

\begin{align}\label{eq:non_03_2} 
    & \frac{d(f(X,\theta_{(i)})-Y)}{di} =  - NTK[X,X] \cdot (f(X,\theta_{(i)})-Y) \nonumber \\
    & f(X,\theta_{(i)})-Y = \text{exp}\left[-NTK[X,X] \cdot i \right] \cdot (f(X,\theta_{0})-Y)
\end{align}

Using the first-order approximation of the function and the result in Eq.~\ref{eq:non_03_2}, we can observe the weight difference between consecutive tasks.

\begin{align}\label{eq:non_03_3} 
    & f(X,\theta_{(i)}) = f(X,\theta_{0}) + \frac{\partial f(X,\theta_0)}{\partial \theta}(\theta_{(i)}-\theta_0) \nonumber \\
    & \quad \quad \quad \quad = Y + \text{exp}\left[-NTK[X,X] \cdot i \right] \cdot (f(X,\theta_0)-Y) \nonumber \\
    &\frac{\partial f(X,\theta_0)}{\partial \theta}(\theta_{(i)}-\theta_0) = \text{exp}\left[-NTK[X,X] \cdot i \right] \cdot (f(X,\theta_0)-Y) - (f(X,\theta_{0}) - Y) \nonumber \\
    & \quad \quad  \quad \quad \quad \quad \quad \quad = - \left(I-\text{exp}\left[-NTK[X,X] \cdot i \right] \right) \cdot (f(X,\theta_{0}) - Y) 
\end{align}

Therefore, at time step $i$ in task $t$,

\begin{align}\label{eq:non_03_3_1} 
    & \theta_{(i)}^t - \theta_0^t = - \frac{\partial f(X,\theta_{0})}{\partial \theta}^{\dagger} \cdot \left(I-\text{exp}\left[-NTK[X,X] \cdot i \right] \right) \cdot (f(X,\theta_{0}) - Y) \\
    & \text{if training step $i \rightarrow \mathbb{I}$ and $\mathbb{I}$ is large enough,} \nonumber \\
    & \therefore \: \theta_{(\mathbb{I})}^t - \theta_0^t = \theta_t - \theta_{t-1} = - \frac{\partial f(X_t,\theta_{t-1})}{\partial \theta}^{\dagger} \cdot (f(X_t,\theta_{t-1}) - Y_t) \nonumber \\
    & \quad \quad \quad \quad \quad =  - \frac{\partial f(X_{t},\theta_{t-1})}{\partial \theta}^{\top} \left( \frac{\partial f(X_{t},\theta_{t-1})}{\partial \theta} \cdot \frac{\partial f(X_{t},\theta_{t-1})}{\partial \theta}^{\top} \right)^{-1} \cdot \left(f(X_{t},\theta_{t-1}) - Y_{t}\right).
\end{align}

This weight difference holds for any continual learning task $t \in [T]$, where task $t$ is initialized from the previous task's weights ($\theta_0 = \theta_{t-1}$). This derivation also aligns with the results of constraint optimization, where $\min_{\theta} || \theta - \theta_0 ||_{2} \: \text{s.t.} \: Y= f(X,\theta_{0}) + \frac{\partial f(X,\theta_0)}{\partial \theta}(\theta-\theta_0)$. Both approaches yield the same unique solution for the weights $\theta_t$ during training. \end{proof}

\end{lemma}
\begin{lemma}[]\label{lem:n_2}
If the model is in the NTK regime, the expected difference between the current task weight ($\theta_t$) and the previous optimal task weight ($\theta_i^*, i\in[1:t]$) will be
\begin{align}
    & \mathbb{E}[|| (\theta_{t} - \theta_i^*) ||^2] \nonumber \\
    & \quad = \left( 1 - \frac{N}{|\theta|} \right)^{t}\mathbb{E}[|| \theta_{0}-\theta_i^* ||^2] + \frac{N}{|\theta|} \sum_{k=1}^{t}\left( 1 - \frac{N}{|\theta|} \right)^{t-k}|| \theta_{k}^*-\theta_i^* ||^2 + \sum_{k=1}^{t}\left( 1 - \frac{N}{|\theta|} \right)^{t-k}\frac{\sigma^2\text{tr}(\Sigma)}{|\theta|-N-1}.
\end{align}

\begin{proof} 

From the result in Lemma~\ref{lem:n_1}, we can now measure the weight difference between two consecutive tasks. Using this result, we further derive a closed-form expression for the expected weight difference relative to the optimal weight at any task in the sequence. To account for the noise in this expectation, we incorporate task-specific noise (denoted as $Z_t \sim \mathcal{N}(0, \sigma^2 I_p)$, $\forall t \in [T]$), defining the target as $Y_t = f(X_t, \theta_t^*) + Z_t$. Similar to the previous continual learning setting in Section~\ref{sec:4}, we also assume that the noise $Z_t$ for each task follows the same standard distribution $\mathcal{N}(0, \sigma^2 I_p)$, and that every task $t$ ($t \in [T]$) has an identical number of samples, $N$. This can be described by the following equations.

\begin{align}\label{eq:non_03_4} 
    & \theta_{t+1} = \theta_t  - \frac{\partial f(X_{t+1},\theta_{t})}{\partial \theta}^{\top} \left( \frac{\partial f(X_{t+1},\theta_{t})}{\partial \theta} \cdot \frac{\partial f(X_{t+1},\theta_{t})}{\partial \theta}^{\top} \right)^{-1} \cdot \left(f(X_{t+1},\theta_{t}) - Y_{t+1}\right) \nonumber \\
    & \quad \quad = \theta_t  + \frac{\partial f(X_{t+1},\theta_{t})}{\partial \theta}^{\dagger} \cdot (Y_{t+1} - f(X_{t+1},\theta_{t})) \nonumber \\
    & \quad \quad = \theta_t  + \frac{\partial f(X_{t+1},\theta_{t})}{\partial \theta}^{\dagger} \cdot (f(X_{t+1},\theta_{t+1}^*) + Z_{t+1} - f(X_{t+1},\theta_{t})) \nonumber \\
    & \quad \quad = \theta_t  + \frac{\partial f(X_{t+1},\theta_{t})}{\partial \theta}^{\dagger} \cdot \left( f(X_{t+1},\theta_{t+1}^*) - f(X_{t+1},\theta_{t}) \right) + \frac{\partial f(X_{t+1},\theta_{t})}{\partial \theta}^{\dagger} \cdot Z_{t+1} \nonumber \\
    & \quad \quad = \theta_t  + \frac{\partial f(X_{t+1},\theta_{t})}{\partial \theta}^{\dagger}\frac{\partial f(X_{t+1},\theta_{t})}{\partial \theta} \cdot \left( \theta_{t+1}^* - \theta_{t}  \right) + \frac{\partial f(X_{t+1},\theta_{t})}{\partial \theta}^{\dagger} \cdot Z_{t+1} \nonumber \\
    & \therefore \theta_{t+1} = \left( I - \frac{\partial f(X_{t+1},\theta_{t})}{\partial \theta}^{\dagger}\frac{\partial f(X_{t+1},\theta_{t})}{\partial \theta}\right) \theta_t  + \frac{\partial f(X_{t+1},\theta_{t})}{\partial \theta}^{\dagger}\frac{\partial f(X_{t+1},\theta_{t})}{\partial \theta} \theta_{t+1}^* + \frac{\partial f(X_{t+1},\theta_{t})}{\partial \theta}^{\dagger} Z_{t+1}
\end{align}

As described in Eq.~\ref{eq:non_03_4}, the updated weight at task $t+1$ ($\theta_{t+1}$) comprises: \textit{(1)} the final weight from the previous task $t$ ($\theta_t$; also serving as the initialization for task $t+1$), \textit{(2)} the optimal weight at task $t+1$ ($\theta_{t+1}^*$), and \textit{(3)} the task-specific noise at task $t+1$ ($Z_{t+1}$). For further derivations, we define matrices $\mathcal{P}_{t+1}=\frac{\partial f(X_{t+1},\theta_{t})}{\partial \theta}^{\dagger}\frac{\partial f(X_{t+1},\theta_{t})}{\partial \theta}$, $Q_{t+1}=\frac{\partial f(X_{t+1},\theta_{t})}{\partial \theta}^{\dagger}$, and $J_{t+1}=\frac{\partial f(X_{t+1},\theta_{t})}{\partial \theta}$. We also observe that $\mathcal{P}_{t+1}$ is the projection matrix of $J_{t+1}$.

\begin{align}\label{eq:non_04_4} 
    & \theta_{t+1} = \left( I - \frac{\partial f(X_{t+1},\theta_{t})}{\partial \theta}^{\dagger}\frac{\partial f(X_{t+1},\theta_{t})}{\partial \theta}\right) \theta_t  + \frac{\partial f(X_{t+1},\theta_{t})}{\partial \theta}^{\dagger}\frac{\partial f(X_{t+1},\theta_{t})}{\partial \theta} \theta_{t+1}^* + \frac{\partial f(X_{t+1},\theta_{t})}{\partial \theta}^{\dagger} Z_{t+1} \nonumber \\
    &\quad \quad = (I - \mathcal{P}_{t+1})\theta_t + \mathcal{P}_{t+1}\theta_{t+1}^* + Q_{t+1}Z_{t+1}
\end{align}

Therefore, using the result from Eq.~\ref{eq:non_04_4}, we can now express the weight difference relative to the optimal task weights as follows.

\begin{align}\label{eq:non_04_4_1} 
    & \text{$\forall i \in [t]$} \nonumber \\
    & \theta_{t+1} - \theta_i^*= (I - \mathcal{P}_{t+1})(\theta_t-\theta_i^*) + \mathcal{P}_{t+1}(\theta_{t+1}^*-\theta_i^*) + Q_{t+1}Z_{t+1} = H + Q_{t+1}Z_{t+1}  \nonumber \\
    & \mathbb{E}[|| (\theta_{t+1} - \theta_i^*) ||^2] = \mathbb{E}[|| (H + Q_{t+1}Z_{t+1}) ||^2] = \underbrace{\mathbb{E}[|| H ||^2]}_{(i)} + \underbrace{2\mathbb{E}[ \langle H,Q_{t+1}Z_{t+1} \rangle] }_{(ii)} + \underbrace{\mathbb{E}[|| Q_{t+1}Z_{t+1} ||^2]}_{(iii)}
\end{align}

We now examine each term in Eq.~\ref{eq:non_04_4_1} in detail. First, by reorganizing term \textit{(i)}, the inner product vanishes from step (b), as the two terms are orthogonal. Next, for step (c), it is well known that a neural network can be viewed as a function drawn from a Gaussian process, with its derivatives also following a Gaussian distribution~\citep{lee2017deep, matthews2018gaussian, neal2012bayesian}. In particular, for an infinite-width limit neural network after initialization, we can assume that $J$ satisfies the isometry property. Furthermore, studies have shown that orthogonal initialization ensures dynamical isometry in the corresponding Jacobian matrix~\citep{xiao2018dynamical}. Thus, its expectation can be expressed in the projection space.

\begin{align}\label{eq:non_04_5} 
    & \mathbb{E}[|| H ||^2]=\mathbb{E}[|| (I - \mathcal{P}_{t+1})(\theta_t-\theta_i^*) + \mathcal{P}_{t+1}(\theta_{t+1}^*-\theta_i^*) ||^2] \nonumber \\
    & \quad \quad = \mathbb{E}[|| (I - \mathcal{P}_{t+1})(\theta_t-\theta_i^*) ||^2] + 2\mathbb{E}[\langle (I - \mathcal{P}_{t+1})(\theta_t-\theta_i^*), \mathcal{P}_{t+1}(\theta_{t+1}^*-\theta_i^*)  \rangle] + \mathbb{E}[|| \mathcal{P}_{t+1}(\theta_{t+1}^*-\theta_i^*) ||^2] \nonumber \\
    & \quad \quad \overset{(b)}{=} \mathbb{E}[|| (I - \mathcal{P}_{t+1})(\theta_t-\theta_i^*) ||^2] + \mathbb{E}[|| \mathcal{P}_{t+1}(\theta_{t+1}^*-\theta_i^*) ||^2] \nonumber \\
    & \quad \quad = \mathbb{E}[|| \theta_t-\theta_i^* ||^2] - \mathbb{E}[|| \mathcal{P}_{t+1}(\theta_t-\theta_i^*) ||^2] + \mathbb{E}[|| \mathcal{P}_{t+1}(\theta_{t+1}^*-\theta_i^*) ||^2] \nonumber \\
    & \quad \quad \overset{(c)}{=} \mathbb{E}[|| \theta_t-\theta_i^* ||^2] - \frac{N}{|\theta|}\mathbb{E}[|| \theta_t-\theta_i^* ||^2] + \frac{N}{|\theta|}|| \theta_{t+1}^*-\theta_i^* ||^2
\end{align}

Next, the \textit{(ii)} term is zero, since $I-\mathcal{P}_{t+1}$ and $Q_{t+1}$ are orthogonal.

\begin{align}\label{eq:non_04_6} 
    & \mathbb{E}[ \langle H,Q_{t+1}Z_{t+1} \rangle] = \mathbb{E}[ \langle (I - \mathcal{P}_{t+1})(\theta_t-\theta_i^*) + \mathcal{P}_{t+1}(\theta_{t+1}^*-\theta_i^*),Q_{t+1}Z_{t+1} \rangle] \nonumber \\
    & \quad \quad = \mathbb{E}[ \langle (I - \mathcal{P}_{t+1})(\theta_t-\theta_i^*),Q_{t+1}Z_{t+1} \rangle] + \mathbb{E}[ \langle  \mathcal{P}_{t+1}(\theta_{t+1}^*-\theta_i^*),Q_{t+1}Z_{t+1} \rangle]  \nonumber \\
    & \quad \quad = \mathbb{E}[ \langle (I - \mathcal{P}_{t+1})(\theta_t-\theta_i^*),Q_{t+1}Z_{t+1} \rangle] + \mathbb{E}[ \langle  (Q_{t+1})^{\top}\mathcal{P}_{t+1}(\theta_{t+1}^*-\theta_i^*),Z_{t+1} \rangle]  \nonumber \\
    & \quad \quad = 0
\end{align}

Finally, for the last term \textit{(iii)}, we can simplify it by applying the trace trick. The term $(J_{t+1}\cdot J_{t+1}^{\top})^{-1}$ follows an inverse-Wishart distribution with $|\theta|$ degrees of freedom and scale matrix $\Sigma\in\mathbb{R}^{N\times N}$ as each column in $J_{t+1}$ follows $\mathcal{N}(0,\Sigma)$. Regarding the trace, the reciprocal of each diagonal component in $(J_{t+1}\cdot J_{t+1}^{\top})^{-1}$ follows a $\chi^2$ distribution with $|\theta|-N+1$ degrees of freedom~\citep{cook2011mean,eaton2007wishart,belkin2020two}. Therefore, the trace of the entire expectation term can be simplified to $\frac{\sigma^2\text{tr}(\Sigma)}{|\theta|-N-1}$ by following step (d).

\begin{align}\label{eq:non_04_7} 
    & \mathbb{E}[|| Q_{t+1}Z_{t+1} ||^2] = \mathbb{E} \left[ \left\Vert \frac{\partial f(X_{t+1},\theta_{t})}{\partial \theta}^{\top}\left( \frac{\partial f(X_{t+1},\theta_{t})}{\partial \theta}\cdot\frac{\partial f(X_{t+1},\theta_{t})}{\partial \theta}^{\top} \right)^{-1}Z_{t+1} \right\Vert^{2}\right] \nonumber \\
    & \quad \quad \quad \quad \quad \quad \quad = \mathbb{E} \left[ \left\Vert 
    J_{t+1}^{\top}\left( J_{t+1}\cdot J_{t+1}^{\top} \right)^{-1}Z_{t+1} \right\Vert^{2}\right] \nonumber \\
    & \quad \quad \quad \quad \quad \quad \quad = \mathbb{E} \left[ 
    \text{tr}( (J_{t+1}\cdot J_{t+1}^{\top})^{-1} Z_{t+1}Z_{t+1}^{\top}) \right] \nonumber \\
    & \quad \quad \quad \quad \quad \quad \quad = 
    \text{tr}( \mathbb{E} \left[(J_{t+1}\cdot J_{t+1}^{\top})^{-1} Z_{t+1}Z_{t+1}^{\top}\right])  \nonumber \\
    & \quad \quad \quad \quad \quad \quad \quad =
    \text{tr}( \mathbb{E} \left[(J_{t+1}\cdot J_{t+1}^{\top})^{-1} \right] \mathbb{E} \left[Z_{t+1}Z_{t+1}^{\top}\right])  \nonumber \\
    & \quad \quad \quad \quad \quad \quad \quad = \sigma^2\text{tr}( \mathbb{E} \left[(J_{t+1}\cdot J_{t+1}^{\top})^{-1} \right]) \nonumber \\
    & \quad \quad \quad \quad \quad \quad \quad  \overset{(d)}{=} \frac{\sigma^2\text{tr}(\Sigma)}{|\theta|-N-1}
\end{align}

By substituting the results from Eq.~\ref{eq:non_04_5}, Eq.~\ref{eq:non_04_6}, and Eq.~\ref{eq:non_04_7} into the terms in Eq.~\ref{eq:non_04_4_1}, we obtain a closed-form expression for the weight difference. Furthermore, by recursively applying this result as in step (e), we obtain a closed-form solution for the expected weight difference in continual learning.

\begin{align}\label{eq:non_04_8} 
    & \mathbb{E}[|| (\theta_{t} - \theta_i^*) ||^2] = \left( 1 - \frac{N}{|\theta|} \right)\mathbb{E}[|| \theta_{t-1}-\theta_i^* ||^2] + \frac{N}{|\theta|}|| \theta_{t}^*-\theta_i^* ||^2 + \frac{\sigma^2\text{tr}(\Sigma)}{|\theta|-N-1} \nonumber \\
    & \mathbb{E}[|| (\theta_{t} - \theta_i^*) ||^2] = \left( 1 - \frac{N}{|\theta|} \right) \left(\left( 1 - \frac{N}{|\theta|} \right)\mathbb{E}[|| \theta_{t-2}-\theta_i^* ||^2] + \frac{N}{|\theta|}|| \theta_{t-1}^*-\theta_i^* ||^2 + \frac{\sigma^2\text{tr}(\Sigma)}{|\theta|-N-1} \right) \nonumber \\
    & \quad \quad \quad \quad \quad \quad \quad \quad \quad+ \frac{N}{|\theta|}|| \theta_{t}^*-\theta_i^* ||^2 + \frac{\sigma^2\text{tr}(\Sigma)}{|\theta|-N-1} \nonumber \\
    & \quad \quad \overset{(e)}{=} \left( 1 - \frac{N}{|\theta|} \right)^{t}\mathbb{E}[|| \theta_{0}-\theta_i^* ||^2] + \frac{N}{|\theta|} \sum_{k=1}^{t}\left( 1 - \frac{N}{|\theta|} \right)^{t-k}|| \theta_{k}^*-\theta_i^* ||^2 + \sum_{k=1}^{t}\left( 1 - \frac{N}{|\theta|} \right)^{t-k}\frac{\sigma^2\text{tr}(\Sigma)}{|\theta|-N-1}. 
\end{align}

\end{proof}

\end{lemma}

\begin{theorem}[]\label{thm:lop_ntk_pf}
If the model is within the NTK regime, the expected loss of plasticity after $T$ tasks will be as follows (where $|\theta| \geq N+2$, $c:=1-\frac{N}{|\theta|}$): 
\begin{align}
    & \mathbb{E}[P_T] = \left(c^{T} - c \right)\mathbb{E}[|| \theta_{0}-\theta_T^* ||^2] + (1-c) \sum_{k=1}^{T} c^{T-k}|| \theta_{k}^*-\theta_T^* ||^2 + \frac{|\theta|\sigma^2\text{tr}(\Sigma)}{N(|\theta|-N-1)} \left(c-c^T\right).
\end{align}

\begin{proof} 

To analyze the loss of plasticity $P_t$, we follow the previous definition that compares the loss between $\theta_t$ and $\theta_t^r=\theta_r$. Here, $\theta_{t}^{r}$ represents the weights trained exclusively on task $t$ starting from the random initialization point $\theta_0$, whereas $\theta_{t}$ denotes the weights trained after sequential training on tasks $[1,t]$. Additionally, $\theta_{t}^{*}$ represents the optimal weights for task $t$. In line with the prior continual learning setting, the loss for task $t$ is defined as $\mathcal{L}_{t}(\theta) = \left\Vert \theta - \theta_t^* \right\Vert^2$, measuring the squared distance from the optimal weights $\theta_t^*$.

\begin{align}\label{eq:non_04_1} 
    & P_{t} =\mathcal{L}_{l\!=\!S_{t}}(\mathcal{O}(\theta_{t,0}\!=\!\theta_{t-1},l\!=\!S_{t})\rightarrow \theta_{t}) - \mathcal{L}_{l\!=\!S_{t}}(\mathcal{O}(\theta_{r,0},l\!=\!S_{t})\rightarrow \theta_r) \nonumber \\
    & \quad \quad = {\left\Vert \theta_t-\theta_{t}^{*} \right\Vert}^{2} - { \left\Vert\theta_r-\theta_{t}^{*} \right\Vert}^{2}
\end{align}

For step (f), we use Lemma~\ref{lem:n_2} to represent each expected weight difference in the continual learning setting. Then we can finally come up with a closed-form solution for the expected loss of plasticity with the overparameterization ratio $c= 1 - \frac{N}{|\theta|} $.

\begin{align}\label{eq:non_05_1} 
    & \mathbb{E}[P_T] = \mathbb{E}\left[{\left\Vert \theta_T-\theta_{T}^{*} \right\Vert}^{2} - { \left\Vert\theta_r-\theta_{T}^{*} \right\Vert}^{2}\right]  \nonumber \\
    & \quad \quad = \mathbb{E}\left[{\left\Vert \theta_T-\theta_{T}^{*} \right\Vert}^{2} \right] - \mathbb{E}\left[ { \left\Vert\theta_r-\theta_{T}^{*} \right\Vert}^{2}\right]   \nonumber \\
    & \quad \quad \overset{(f)}{=} \left( 1 - \frac{N}{|\theta|} \right)^{T}\mathbb{E}[|| \theta_{0}-\theta_T^* ||^2] + \frac{N}{|\theta|} \sum_{k=1}^{T}\left( 1 - \frac{N}{|\theta|} \right)^{T-k}|| \theta_{k}^*-\theta_T^* ||^2 + \sum_{k=1}^{T}\left( 1 - \frac{N}{|\theta|} \right)^{T-k}\frac{\sigma^2\text{tr}(\Sigma)}{|\theta|-N-1} \nonumber \\
    & \quad \quad \quad \quad - \left( \left( 1 - \frac{N}{|\theta|} \right)\mathbb{E}[|| \theta_{0}-\theta_T^* ||^2] + \frac{\sigma^2\text{tr}(\Sigma)}{|\theta|-N-1}  \right) \nonumber \\
    & \quad \quad = \left(\left( 1 - \frac{N}{|\theta|} \right)^{T} - \left( 1 - \frac{N}{|\theta|} \right) \right)\mathbb{E}[|| \theta_{0}-\theta_T^* ||^2] + \frac{N}{|\theta|} \sum_{k=1}^{T}\left( 1 - \frac{N}{|\theta|} \right)^{T-k}|| \theta_{k}^*-\theta_T^* ||^2 \nonumber \\
    & \quad \quad \quad \quad + \frac{\sigma^2\text{tr}(\Sigma)}{|\theta|-N-1} \left( \sum_{k=1}^{T}\left( 1 - \frac{N}{|\theta|} \right)^{T-k} -1 \right) \nonumber \\
    & \quad \quad =  \left(c^{T} - c \right)\mathbb{E}[|| \theta_{0}-\theta_T^* ||^2] + (1-c) \sum_{k=1}^{T} c^{T-k}|| \theta_{k}^*-\theta_T^* ||^2 + \frac{\sigma^2\text{tr}(\Sigma)}{|\theta|-N-1} \left( \frac{c-c^T}{1-c} \right) \nonumber \\
    & \quad \quad =  \left(c^{T} - c \right)\mathbb{E}[|| \theta_{0}-\theta_T^* ||^2] + (1-c) \sum_{k=1}^{T} c^{T-k}|| \theta_{k}^*-\theta_T^* ||^2 + \frac{|\theta|\sigma^2\text{tr}(\Sigma)}{N(|\theta|-N-1)} \left(c-c^T\right). \: 
\end{align}
\end{proof}

\end{theorem}

\begin{corollary}[]\label{cor:lop_ntk_pf}
\textbf{[No Loss of Plasticity with Infinite-Width Neural Networks]} 
Consider a two-layer neural network $f(X,\theta)$ with a linear output layer and initial weights $\theta_0$ such that $\left\Vert \theta_0 \right\Vert^2 =o(|\theta|)$. If the squared norm of the optimal weights $\theta_t^*$ for each task satisfies $\left\Vert \theta_t^* \right\Vert^2 =o(|\theta|)$ for all $t \in [T]$ as $D \rightarrow \infty$, then the expected loss of plasticity after task $T$ satisfies (where $|\theta|=pD$ and $D$ is the layer width of the network) 
\begin{align}
    & \lim_{D \rightarrow \infty} \mathbb{E}[P_T] = 0 .
\end{align}

\begin{proof}

Based on the results from Theorem~\ref{thm:lop_ntk}, we obtain a closed-form expression for the expected loss of plasticity after $T$ tasks. In the overparameterized regime where the width $D$ approaches infinity, the parameter dimension $|\theta|$ also increases to infinity, as $|\theta|$ scales with $pD$ in our setting. Consequently, the overparameterization ratio $c$ converges to 1 from its definition.

\begin{align}
    & \mathbb{E}[P_T] = \underbrace{\left(c^{T} - c \right)\mathbb{E}[|| \theta_{0}-\theta_T^* ||^2]}_{(i)} + \underbrace{(1-c) \sum_{k=1}^{T} c^{T-k}|| \theta_{k}^*-\theta_T^* ||^2}_{(ii)} + \underbrace{\frac{|\theta|\sigma^2\text{tr}(\Sigma)}{N(|\theta|-N-1)} \left(c-c^T\right)}_{(iii)}
\end{align}

By closely examining the closed-form expression of the expected loss of plasticity, we observe that term (i) converges to zero as $c$ converges to 1, since $(c^T-c)$ vanishes and the remaining factors are finite under our assumptions. Similarly, term (ii) converges to zero because of the $(1-c)$ factor, while the weight difference terms remain finite. Finally, term (iii) converges to zero due to the $(c-c^T)$ factor, while the coefficient remains finite as the trace of scale matrix $\Sigma$ is bounded within $N$ dimensions. The detailed derivation proceeds as follows. At step (g), we applied the binomial approximation since $\frac{N}{|\theta|} \ll 1$ as $|\theta|$ approaches infinity, and used the condition that the squared norm of each weight satisfies $o(|\theta|)$.

\begin{align}
    & \lim_{D \rightarrow \infty}\mathbb{E}[P_T] = \lim_{D \rightarrow \infty}  \left( \left(c^{T} - c \right)\mathbb{E}[|| \theta_{0}-\theta_T^* ||^2] + (1-c) \sum_{k=1}^{T} c^{T-k}|| \theta_{k}^*-\theta_T^* ||^2 + \frac{|\theta|\sigma^2\text{tr}(\Sigma)}{N(|\theta|-N-1)} \left(c-c^T\right) \right) \nonumber \\
    & = \lim_{D \rightarrow \infty}  \left((1-\frac{N}{|\theta|})^{T}-(1-\frac{N}{|\theta|})\right)\mathbb{E}[|| \theta_{0}-\theta_T^* ||^2] + \lim_{D \rightarrow \infty} \sum_{k=1}^{T}(1-\frac{N}{|\theta|})^{T-k}(1-(1-\frac{N}{|\theta|})){||\theta_{k}^{*}-\theta_{T}^{*}||}^{2}  \nonumber \\
    & \quad \quad \quad+ \lim_{D \rightarrow \infty} \left((1-\frac{N}{|\theta|}) - (1-\frac{N}{|\theta|})^{T}\right)\frac{|\theta|\sigma^2\text{tr}(\Sigma)}{N(|\theta|-N-1)}  \nonumber \\
    & \overset{(g)}{=} \lim_{D \rightarrow \infty}  \left((1-T\frac{N}{|\theta|})-(1-\frac{N}{|\theta|})\right) \cdot |\theta| \cdot \frac{o(|\theta|)}{|\theta|} + \lim_{D \rightarrow \infty} \sum_{k=1}^{T}(1-\frac{N}{|\theta|})^{T-k} \cdot N \cdot \frac{o(|\theta|)}{|\theta|}  \nonumber \\
    & \quad \quad \quad + \lim_{D \rightarrow \infty} \left((1-\frac{N}{|\theta|}) - (1-\frac{N}{|\theta|})^{T}\right)\frac{{\sigma}^{2}\text{tr}(\Sigma)}{N-\frac{N^2}{|\theta|}-\frac{N}{|\theta|}}  \nonumber \\
    & = \lim_{D \rightarrow \infty}  \left(N-NT\right) \cancelto{0}{\frac{o(|\theta|)}{|\theta|}} + \sum_{k=1}^{T}\lim_{D \rightarrow \infty}(1-\cancelto{0}{\frac{N}{|\theta|}})^{T-k} N \cancelto{0}{\frac{o(|\theta|)}{|\theta|}} + \lim_{D \rightarrow \infty} \left((1-\cancelto{0}{\frac{N}{|\theta|}}) - (1-\cancelto{0}{\frac{N}{|\theta|}})^{T}\right)\frac{{\sigma}^{2}\text{tr}(\Sigma)}{N-\cancelto{0}{\frac{N^2}{|\theta|}}-\cancelto{0}{\frac{N}{|\theta|}}}  \nonumber \\
    & = 0 
\end{align}

As a result, we can assert that a two-layer neural network with infinite width exhibits no model plasticity degradation during continual learning, resulting in no expected loss of plasticity after $T$ tasks. \end{proof}

\end{corollary}

\begin{corollary}[]\label{cor:lop_ntk_pf_general_num}
\textbf{[Generalization Across Training Sample Sizes and Noise Variances in Continual Learning with Infinite-Width Neural Networks]}
Consider a two-layer neural network $f(X,\theta)$ with a linear output layer and initial weights $\theta_0$ such that $\left\Vert \theta_0 \right\Vert^2 =o(|\theta|)$. If, for each task $t \in [T]$ in continual regression setting, the training sample size is $N_t$ and the noise level is $\sigma_t$, and if the squared norm of the optimal weights for each task satisfies $\left\Vert \theta_t^* \right\Vert^2 =o(|\theta|)$ for all $t$ as $D\rightarrow \infty$, then the expected loss of plasticity after task $T$ still satisfies (where $|\theta|=pD$ and $D$ is the layer width of the network):
\begin{align}
    & \lim_{D \rightarrow \infty} \mathbb{E}[P_T] = 0 .
\end{align}

\begin{proof}

As in Corollary~\ref{cor:lop_pf_general_num}, we show that even when tasks have different numbers of training samples and noise variances, an overparameterized linear model does not suffer from loss of plasticity. In the following analysis, we extend this result to an overparameterized neural network in a continual learning setting, where each task $t \in [T]$ has $N_t$ training samples, with corresponding scale matrix $\Sigma_t$ for inverse-Wishart distribution of $(J_{t}\cdot J_{t}^{\top})^{-1}$, and noise level $\sigma_t$.

\begin{align}\label{eq:a_extra2} 
    &\mathbb{E}[P_T] = \left( \prod_{k=1}^{T}(1-\frac{N_k}{|\theta|}) - (1-\frac{N_T}{|\theta|}) \right) \cdot \mathbb{E}[{||\theta_{0} - \theta_{T}^{*}||}^2] \nonumber \\
    & \quad \quad \quad \quad + \frac{N_T}{|\theta|} {||\theta_{T}^{*}-\theta_{T}^{*}||}^2+ (1-\frac{N_T}{|\theta|})\frac{N_{T-1}}{|\theta|} {||\theta_{T-1}^{*}-\theta_{T}^{*}||}^2 + \cdots + (1-\frac{N_T}{|\theta|})\cdots(1-\frac{N_2}{|\theta|})\frac{N_{1}}{|\theta|}{||\theta_{1}^{*}-\theta_{T}^{*}||}^2 \nonumber \\
    & \quad \quad \quad \quad  +  (1-\frac{N_T}{|\theta|})\frac{{\sigma_{T-1}}^{2}tr(\Sigma_{T-1})}{|\theta|-N_{T-1}-1} + \cdots + (1-\frac{N_T}{|\theta|})\cdots(1-\frac{N_2}{|\theta|})\frac{{\sigma_{1}}^{2}tr(\Sigma_{1})}{|\theta|-N_{1}-1}
\end{align}

From the definition of the overparameterization ratio, we can interpret $1-\frac{N_t}{|\theta|}$ as the task-specific overparameterization ratio $c_t$. In the overparameterized regime, where the network width $D$ approaches infinity, the number of parameters $|\theta|$ also grows accordingly, and thus each task's overparameterization ratio $c_t$ converges to 1 by definition. At step (h), each term in the expression converges to zero as $D \rightarrow \infty$. More specifically, in the first term, only the remaining components are strictly of order $|\theta|^{-1}$ or smaller, and the rest of terms contains zero terms that ultimately leading to no loss of plasticity.

\begin{align}
    & \lim_{D \rightarrow \infty}\mathbb{E}[P_T] = \lim_{D \rightarrow \infty}  \left( ( \prod_{k=1}^{T}(1-\frac{N_k}{|\theta|}) - (1-\frac{N_T}{|\theta|}) ) \cdot \mathbb{E}[{||\theta_{0} - \theta_{T}^{*}||}^2] \right) \nonumber \\
    & + \lim_{D \rightarrow \infty} \left(   \frac{N_T}{|\theta|} {||\theta_{T}^{*}-\theta_{T}^{*}||}^2+ (1-\frac{N_T}{|\theta|})\frac{N_{T-1}}{|\theta|} {||\theta_{T-1}^{*}-\theta_{T}^{*}||}^2 + \cdots + (1-\frac{N_T}{|\theta|})\cdots(1-\frac{N_2}{|\theta|})\frac{N_{1}}{|\theta|}{||\theta_{1}^{*}-\theta_{T}^{*}||}^2   \right) \nonumber \\
    & + \lim_{D \rightarrow \infty} \left(    (1-\frac{N_T}{|\theta|})\frac{{\sigma_{T-1}}^{2}tr(\Sigma_{T-1})}{|\theta|-N_{T-1}-1} + \cdots + (1-\frac{N_T}{|\theta|})\cdots(1-\frac{N_2}{|\theta|})\frac{{\sigma_{1}}^{2}tr(\Sigma_{1})}{|\theta|-N_{1}-1}   \right) \nonumber \\
    & \quad \quad \quad \quad \quad \overset{(h)}{=} \lim_{D \rightarrow \infty}  \left( ( (\cancelto{}{|\theta|}-N_1)\cdots(\cancelto{}{1}-\frac{N_T}{|\theta|}) - (\cancelto{}{|\theta|}-N_T) ) \cdot \cancelto{0}{\frac{o(|\theta|)}{|\theta|}} \right) \nonumber \\
    & + \lim_{D \rightarrow \infty} \left(   N_T \cancelto{0}{\frac{o(|\theta|)}{|\theta|}}+ (1-\cancelto{0}{\frac{N_T}{|\theta|}})N_{T-1} \cancelto{0}{\frac{o(|\theta|)}{|\theta|}} + \cdots + (1-\cancelto{0}{\frac{N_T}{|\theta|}})\cdots(1-\cancelto{0}{\frac{N_2}{|\theta|}})N_{1}\cancelto{0}{\frac{o(|\theta|)}{|\theta|}}   \right) \nonumber \\
    & + \lim_{D \rightarrow \infty} \left(    (1-\cancelto{0}{\frac{N_T}{|\theta|}})\frac{ \cancelto{0}{\frac{{\sigma_{T-1}}^{2}tr(\Sigma_{T-1})}{|\theta|}}}{1-\cancelto{0}{\frac{N_{T-1}}{|\theta|}}-\cancelto{0}{\frac{1}{|\theta|}}} + \cdots + (1-\cancelto{0}{\frac{N_T}{|\theta|}})\cdots(1-\cancelto{0}{\frac{N_2}{|\theta|}})\frac{\cancelto{0}{\frac{{\sigma_{1}}^{2}tr(\Sigma_{1})}{|\theta|}}}{1-\cancelto{0}{\frac{N_{1}}{|\theta|}}-\cancelto{0}{\frac{1}{|\theta|}}}   \right) \nonumber \\
    & = 0 
\end{align}

Therefore, we show that a neural network model with infinite width does not suffer from plasticity degradation during continual learning, resulting in no expected loss of plasticity after $T$ tasks. Moreover, relaxing the assumption that all tasks share identical training sample sizes and noise levels does not affect the final result. This shows that the result in Theorem~\ref{thm:lop_ntk} is not a restrictive, but rather reflects a choice that enables a simplified closed-form expression to clearly illustrate the underlying relationships. As verified in this corollary, the result also holds for variant types of tasks in continual regression sequences. In particular, the sample sizes and noise levels need not be identical across tasks, provided the neural network model remains its overparameterization across all tasks. \end{proof}

\end{corollary}

\newpage
\section{Appendix: Experimental Settings}\label{ap:2}
In this section, we provide additional experimental details and results from the continual linear regression tasks experiment (\ref{ap:21}), the continual supervised learning experiments (\ref{ap:22}), and the continual reinforcement learning experiments (\ref{ap:23}).

\subsection{Continual Linear Regression Tasks}\label{ap:21}
In our experiment on continual regression tasks, in addition to evaluating the \textit{loss of plasticity}, we also assessed \textit{forgetting} and \textit{generalization error}, which are other important aspects of model performance in continual learning. \textit{Forgetting} ($\mathbb{E}[F]$, Theorem~\ref{thm:for}) evaluates how well a model avoids catastrophic forgetting, which measures how much the model retains the previously acquired knowledge. In addition, \textit{generalization performance} ($\mathbb{E}[G]$, Theorem~\ref{thm:gen}) evaluates the average performance of the final trained weights across all previous tasks. We directly applied the closed-form expressions for each term, as described in~\citep{lin2023theory}, to facilitate comparison with our proposed loss of plasticity factor. 

\begin{theorem}[]\label{thm:for} \textnormal{[Forgetting]}
If the model is in the overparameterized regime (where $p \geq N+2$), the expected forgetting after $T$ tasks will be as follows:
\begin{align} 
    &\mathbb{E}[F_T] = \frac{1}{T-1} \sum_{i=1}^{T-1} \Bigg[ (c^T-c^i){||\theta_0-\theta_{i}^{*}||}^2 + \sum_{j>i}^{T}(1-c)(c^{T-i}-c^{j-i}+c^{T-j}){||\theta_{i}^{*}-\theta_{j}^{*}||}^{2} \nonumber \\
    & \quad\quad\quad + \frac{p{\sigma}^{2}}{p-N-1}(c^i-c^T) \Bigg].
\end{align}
\end{theorem}

\begin{theorem}[]\label{thm:gen} \textnormal{[Generalization Error]}
If the model is in the overparameterized regime (where $p \geq N+2$), the expected generalization error after $T$ tasks will be as follows:
\begin{align}
    &\mathbb{E}[G_T] = \frac{c^T}{T} \sum_{i=1}^{T}{||\theta_0-\theta_{i}^{*}||}^2 + \frac{1}{T}\sum_{i=1}^{T} \left( \frac{Nc^{T-i}}{p}\sum_{k=1}^{T}{||\theta_{k}^{*}-\theta_{i}^{*}||}^{2} \right) + \frac{p{\sigma}^{2}}{p-N-1}(1-c^T).
\end{align}
\end{theorem}

\begin{figure}[!t]
     \centering
     \begin{subfigure}[h]{0.32\textwidth}
         \centering
         \includegraphics[height=3.5cm]{fig/expectations/new_ortho_1_expectations.png}
         \caption{Independent Tasks ($\sigma = 1$)}
         \label{fig:exp_1_ortho_ap}
     \end{subfigure}
     \hfill
     \begin{subfigure}[h]{0.32\textwidth}
         \centering
         \includegraphics[height=3.5cm]{fig/expectations/new_same_1_expectations.png}
         \caption{Identical Tasks ($\sigma = 1$)}
         \label{fig:exp_1_same_ap}
     \end{subfigure}
     \hfill
     \begin{subfigure}[h]{0.32\textwidth}
         \centering
         \includegraphics[height=3.5cm]{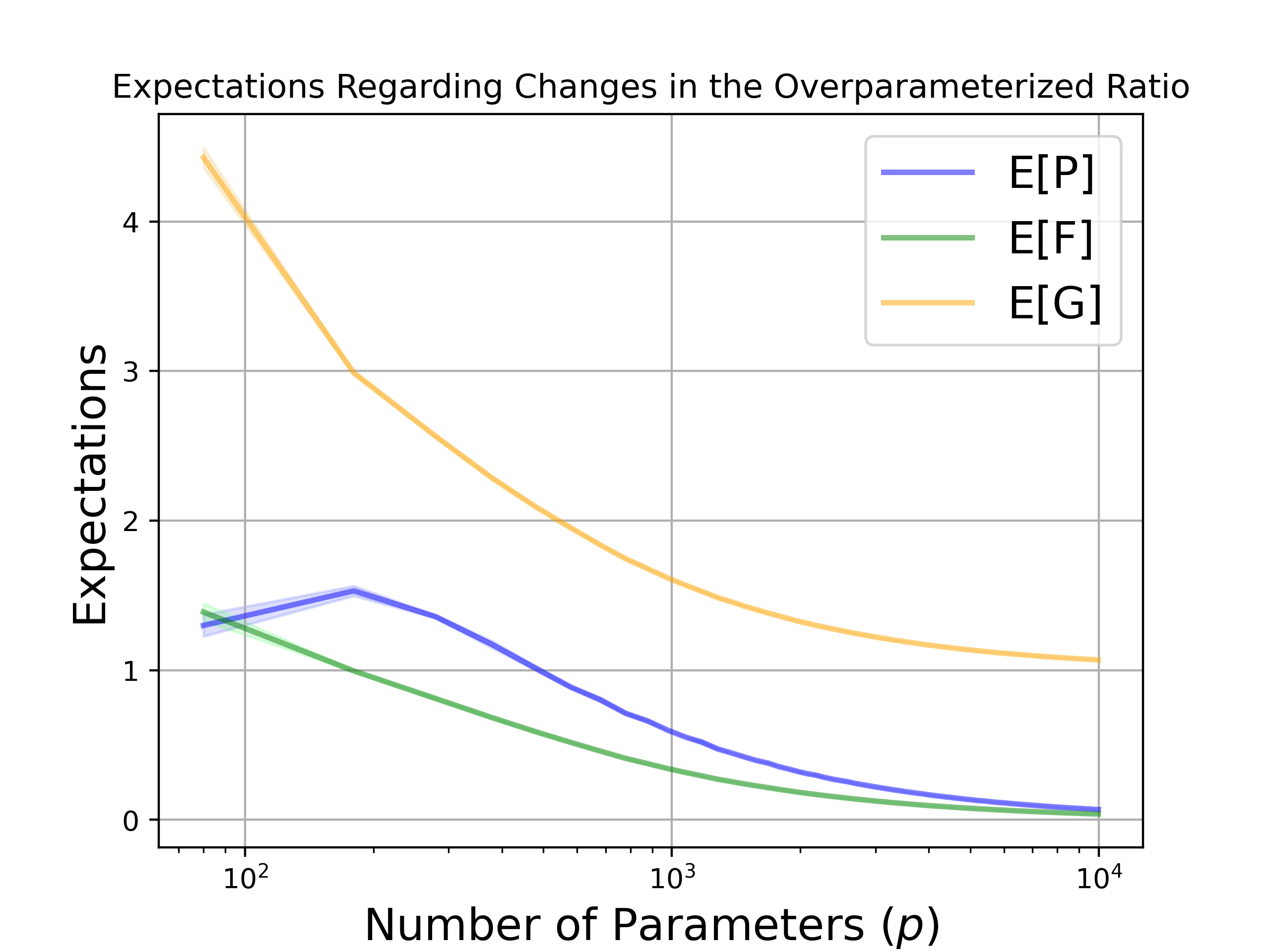}
         \caption{Random Tasks ($\sigma = 1$)}
         \label{fig:exp_1_random_ap}
     \end{subfigure}
     \begin{subfigure}[h]{0.32\textwidth}
         \centering
         \includegraphics[height=3.5cm]{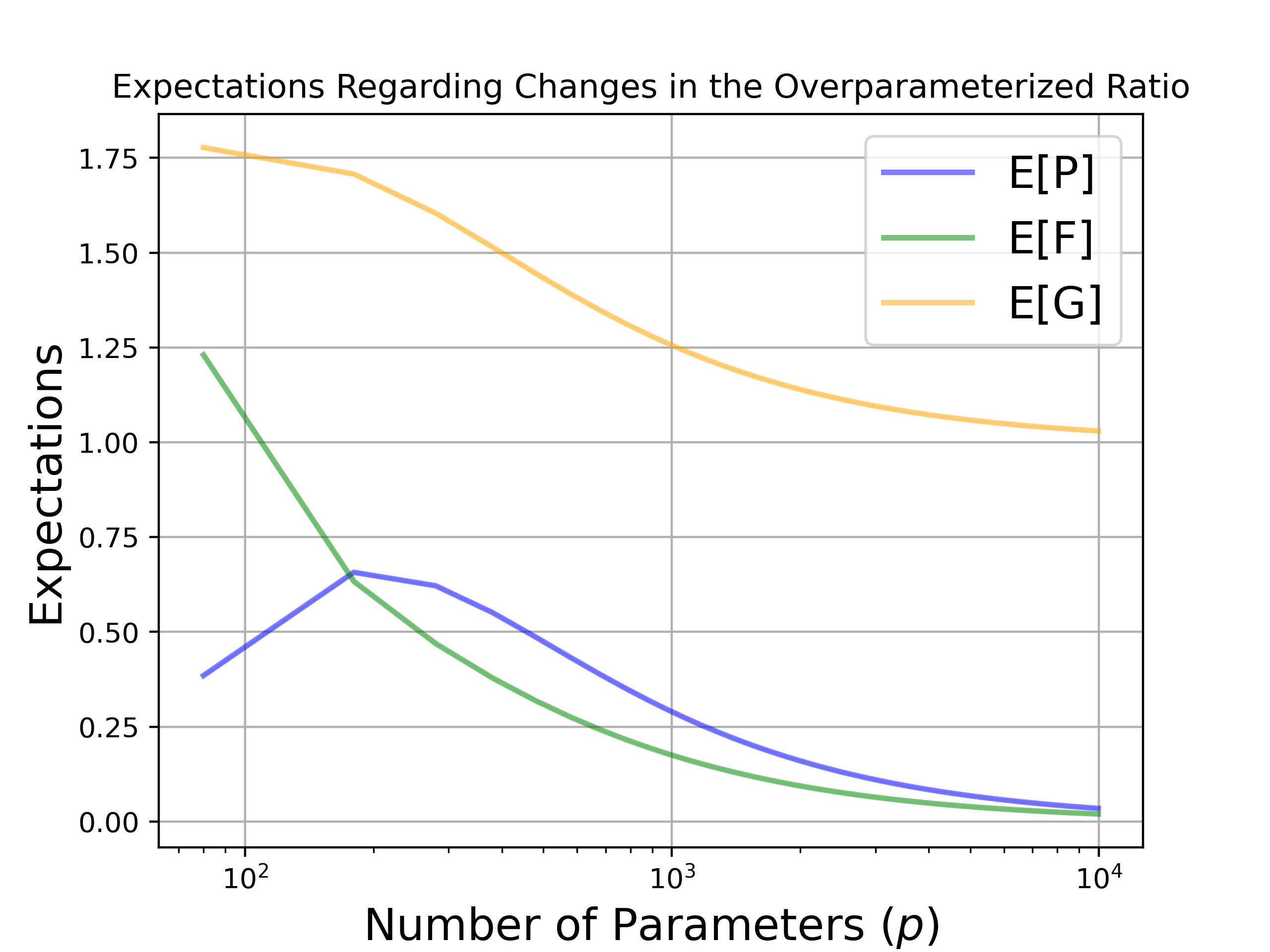}
         \caption{Independent Tasks ($\sigma = 0.1$)}
         \label{fig:exp_01_ortho_ap}
     \end{subfigure}
     \hfill
     \begin{subfigure}[h]{0.32\textwidth}
         \centering
         \includegraphics[height=3.5cm]{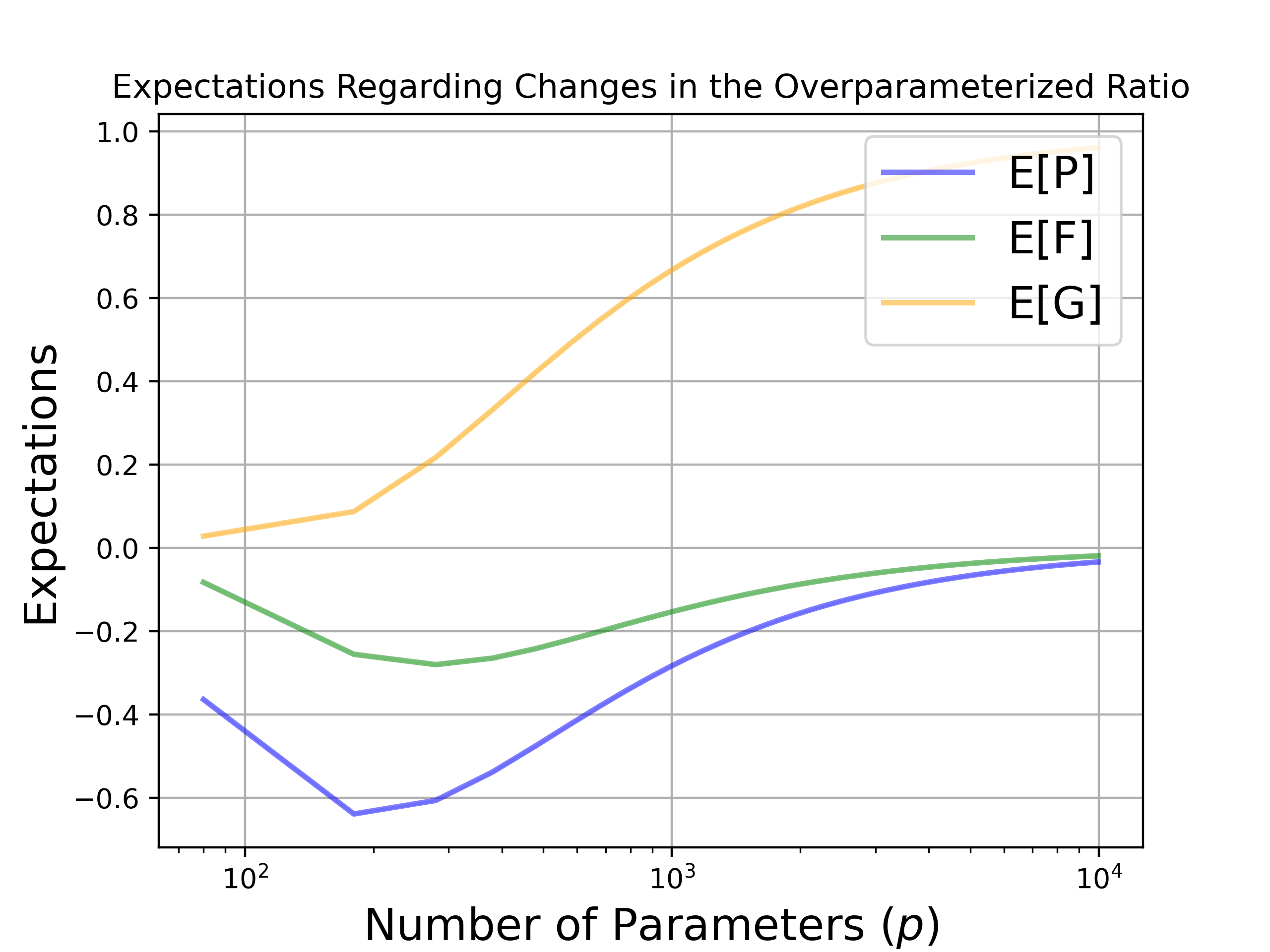}
         \caption{Identical Tasks ($\sigma = 0.1$)}
         \label{fig:exp_01_same_ap}
     \end{subfigure}
     \hfill
     \begin{subfigure}[h]{0.32\textwidth}
         \centering
         \includegraphics[height=3.5cm]{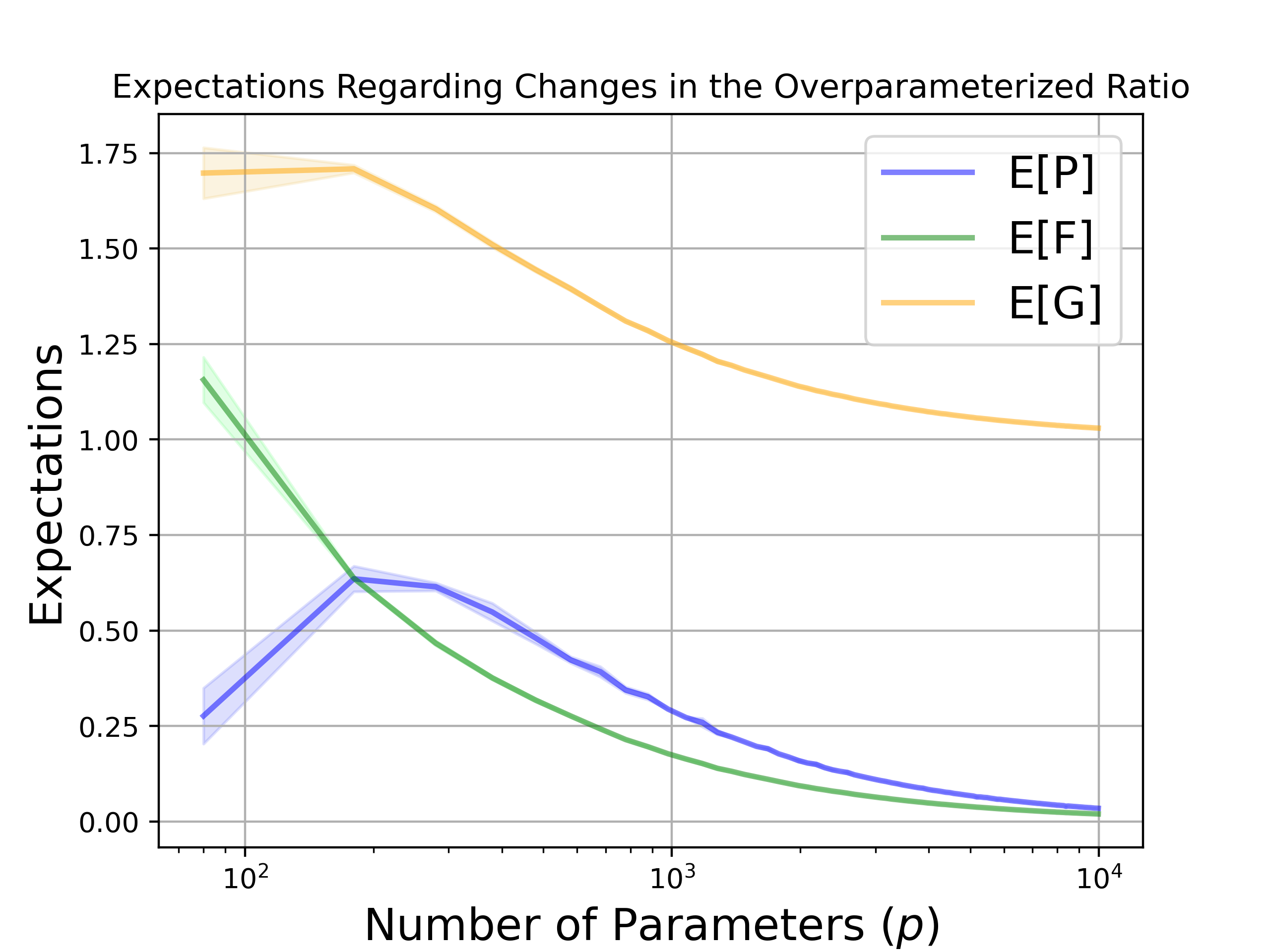}
         \caption{Random Tasks ($\sigma = 0.1$)}
         \label{fig:exp_01_random_ap}
     \end{subfigure}
     \begin{subfigure}[h]{0.32\textwidth}
         \centering
         \includegraphics[height=3.5cm]{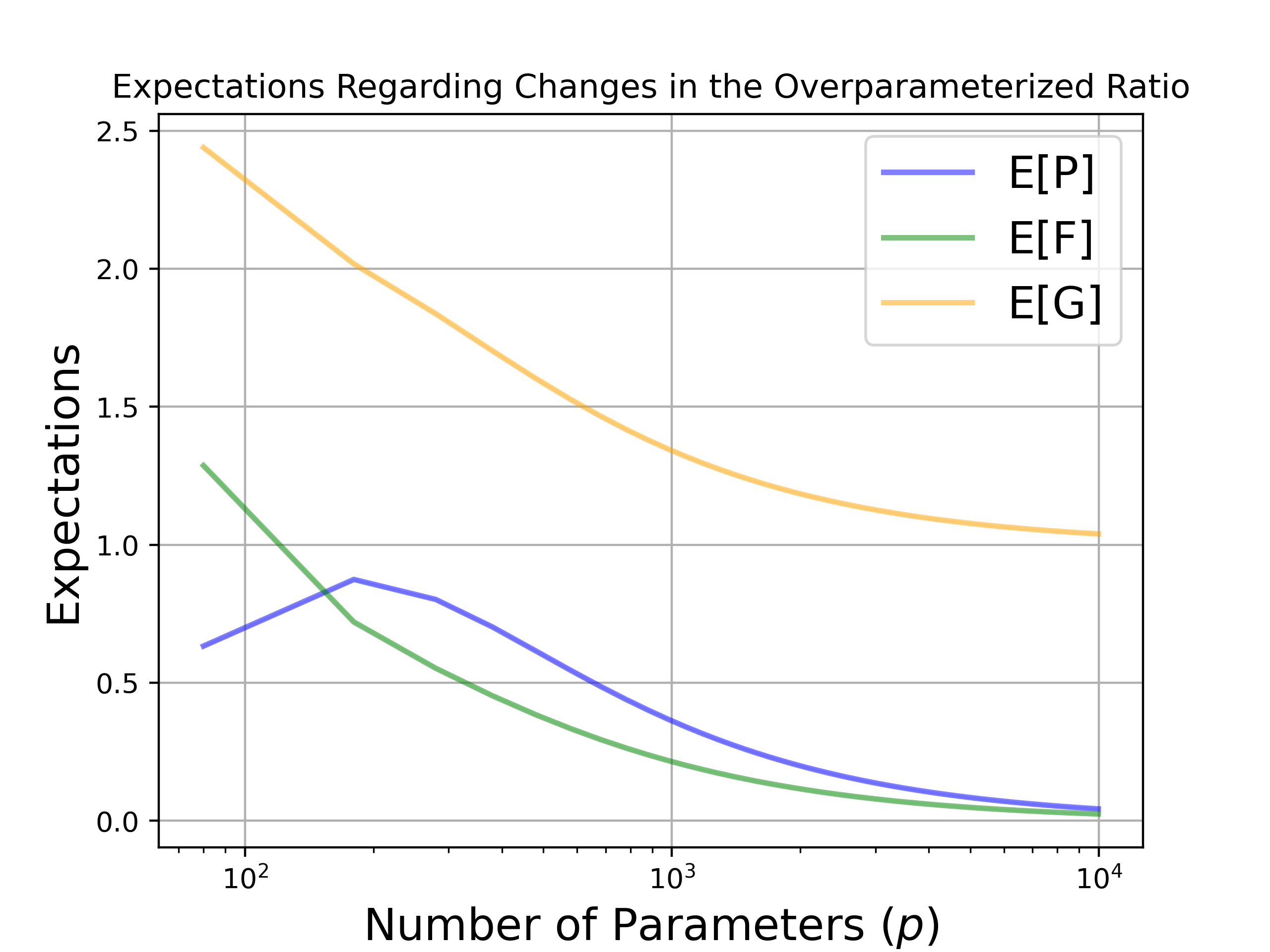}
         \caption{Independent Tasks ($\sigma = 0.5$)}
         \label{fig:exp_05_ortho_ap}
     \end{subfigure}
     \hfill
     \begin{subfigure}[h]{0.32\textwidth}
         \centering
         \includegraphics[height=3.5cm]{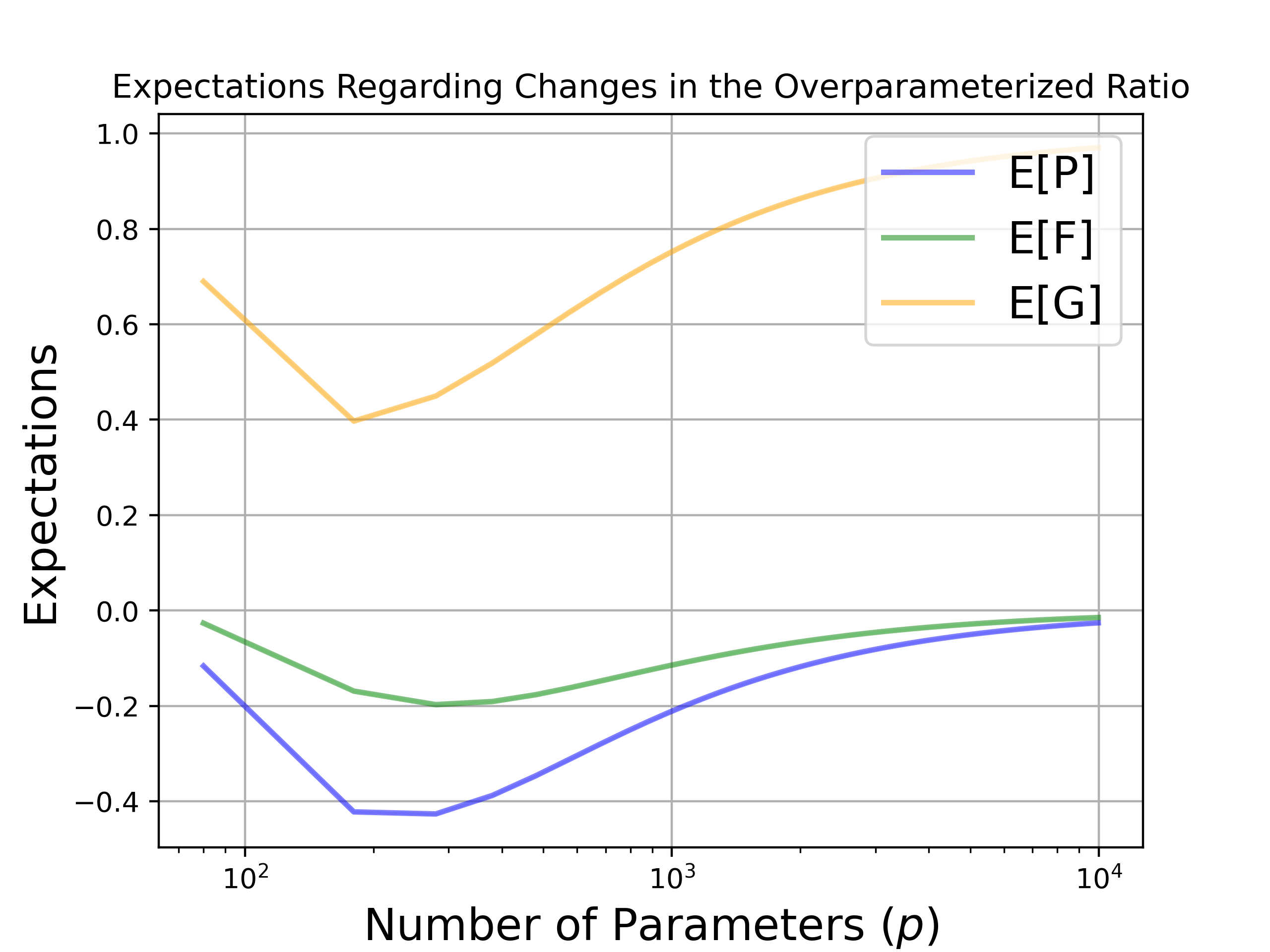}
         \caption{Identical Tasks ($\sigma = 0.5$)}
         \label{fig:exp_05_same_ap}
     \end{subfigure}
     \hfill
     \begin{subfigure}[h]{0.32\textwidth}
         \centering
         \includegraphics[height=3.5cm]{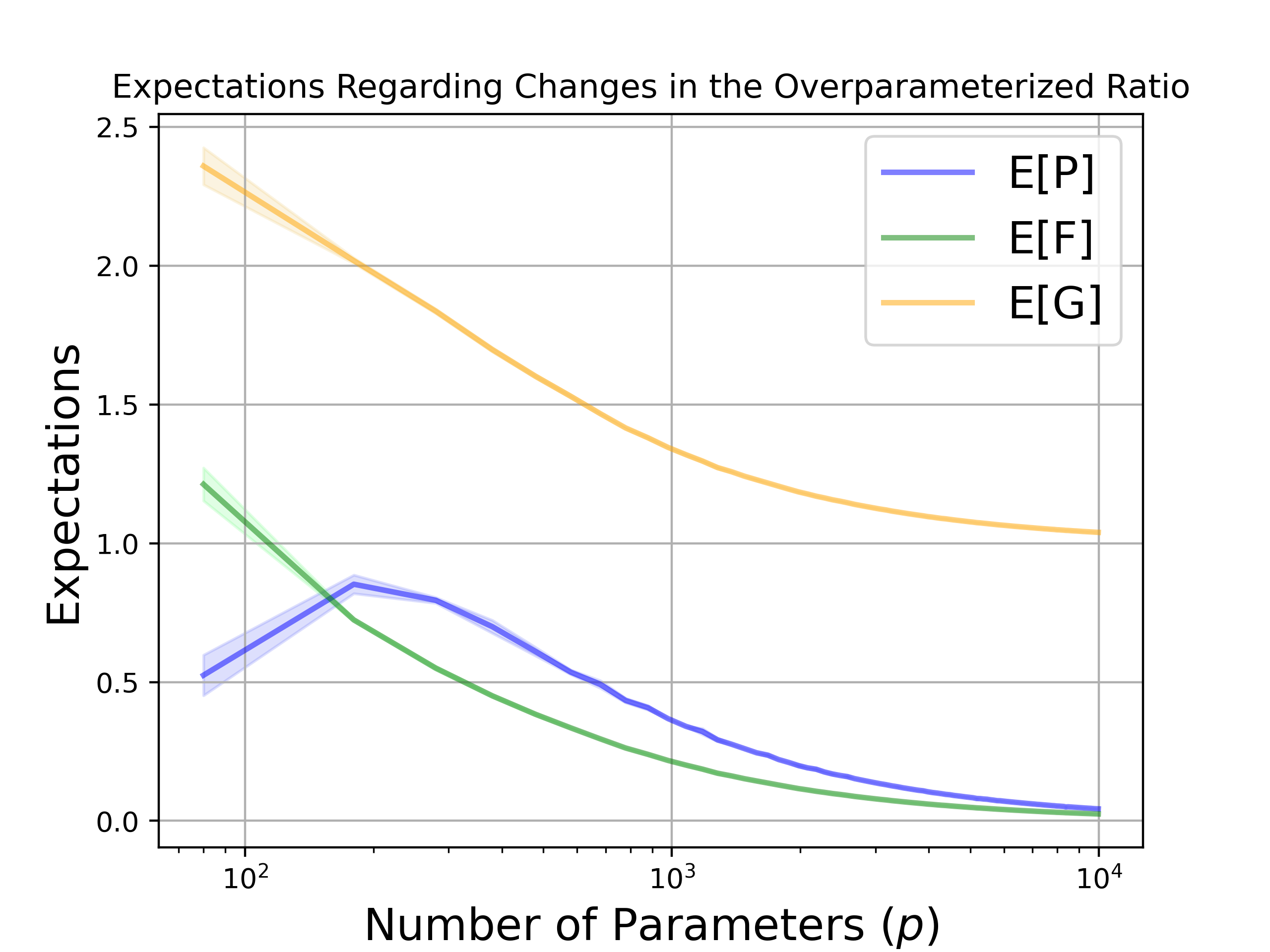}
         \caption{Random Tasks ($\sigma = 0.5$)}
         \label{fig:exp_05_random_ap}
     \end{subfigure}
     \caption{Expected Loss of Plasticity ($\mathbb{E}[P]$, \textit{blue}), Forgetting ($\mathbb{E}[F]$, \textit{green}), Generalization Error ($\mathbb{E}[G]$, \textit{yellow}) with respect to the Overparameterization Ratio}
     \label{fig:all_n_n}
\end{figure}

Additional experimental results on the expected loss of plasticity, forgetting, and generalization error in various types of continual learning settings are shown in Figure~\ref{fig:all_n_n}. In addition to continual learning settings with \textit{identical} and \textit{independent} tasks, we also compare the results from continual learning experiments with \textit{random} tasks. Each type characterized the correlations among tasks in continual regression, as also described in Section~\ref{sec:4}. In the \textit{random} tasks scenario, the results generally follow those of the \textit{independent} tasks scenario, although the expected values exhibit higher variance when the overparameterization ratio is relatively low. Furthermore, we varied the noise levels to $0.1$ and $0.5$, in addition to the noise level of $1$.

In general, continual learning is known to have a \textit{plasticity-stability dilemma}~\citep{mermillod2013stability, chaudhry2018riemannian}, which refers to the challenge of maintaining a balance between acquiring new knowledge (\textit{plasticity}) and retaining previously learned information (\textit{stability}). However, as evidenced by our results in Figure~\ref{fig:all_n_n}, in the overparameterized regime, it is possible to identify models that exhibit negligible catastrophic forgetting and little or no loss of plasticity, which is ideal for continual learning.

\begin{figure}[!t]
     \centering
     \begin{subfigure}[h]{0.49\textwidth}
         \centering
         \includegraphics[height=3.5cm]{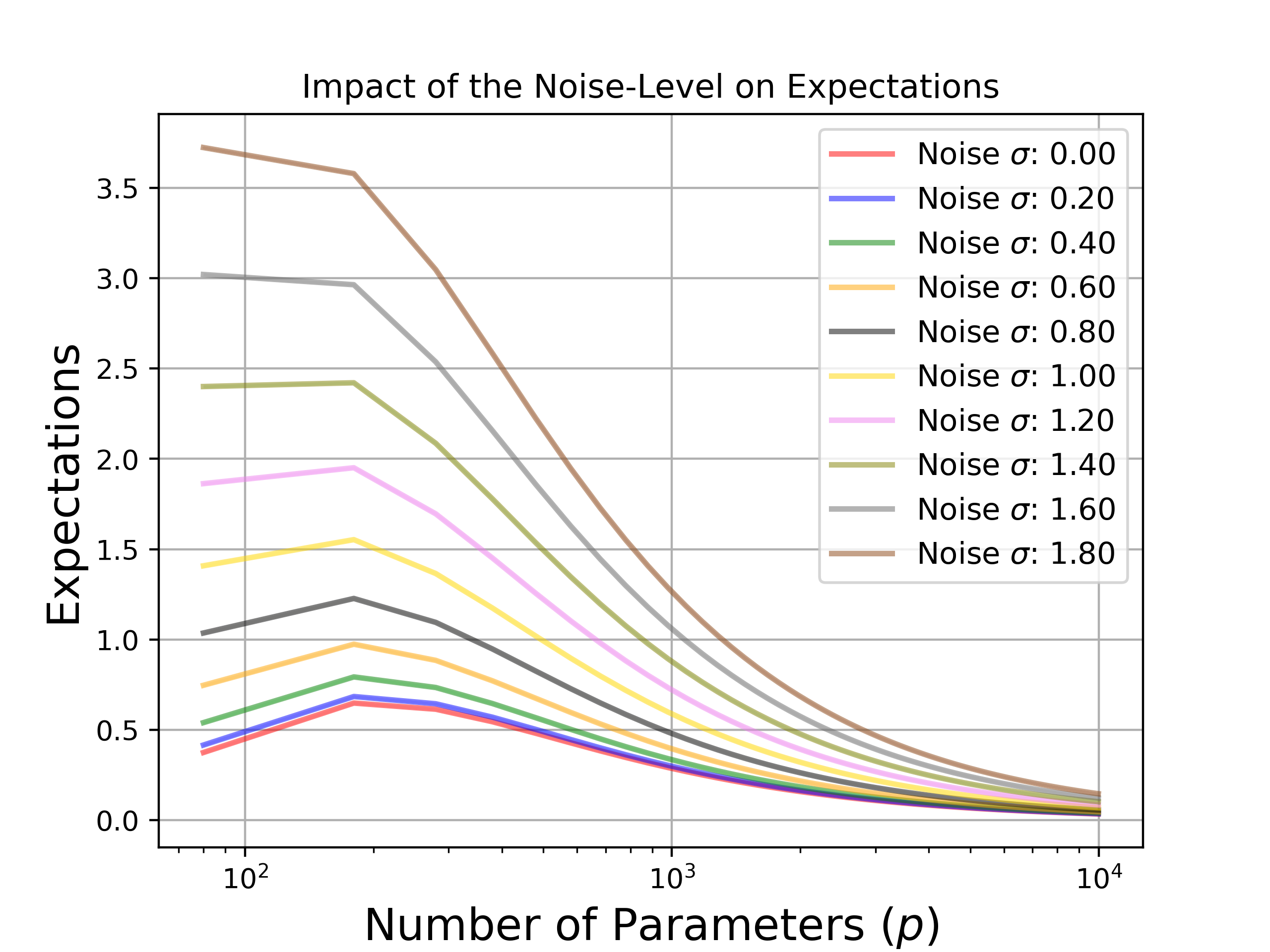}
         \caption{Independent Tasks}
         \label{fig:exp_T_1_ortho_ap}
     \end{subfigure}
     \hfill
     \begin{subfigure}[h]{0.49\textwidth}
         \centering
         \includegraphics[height=3.5cm]{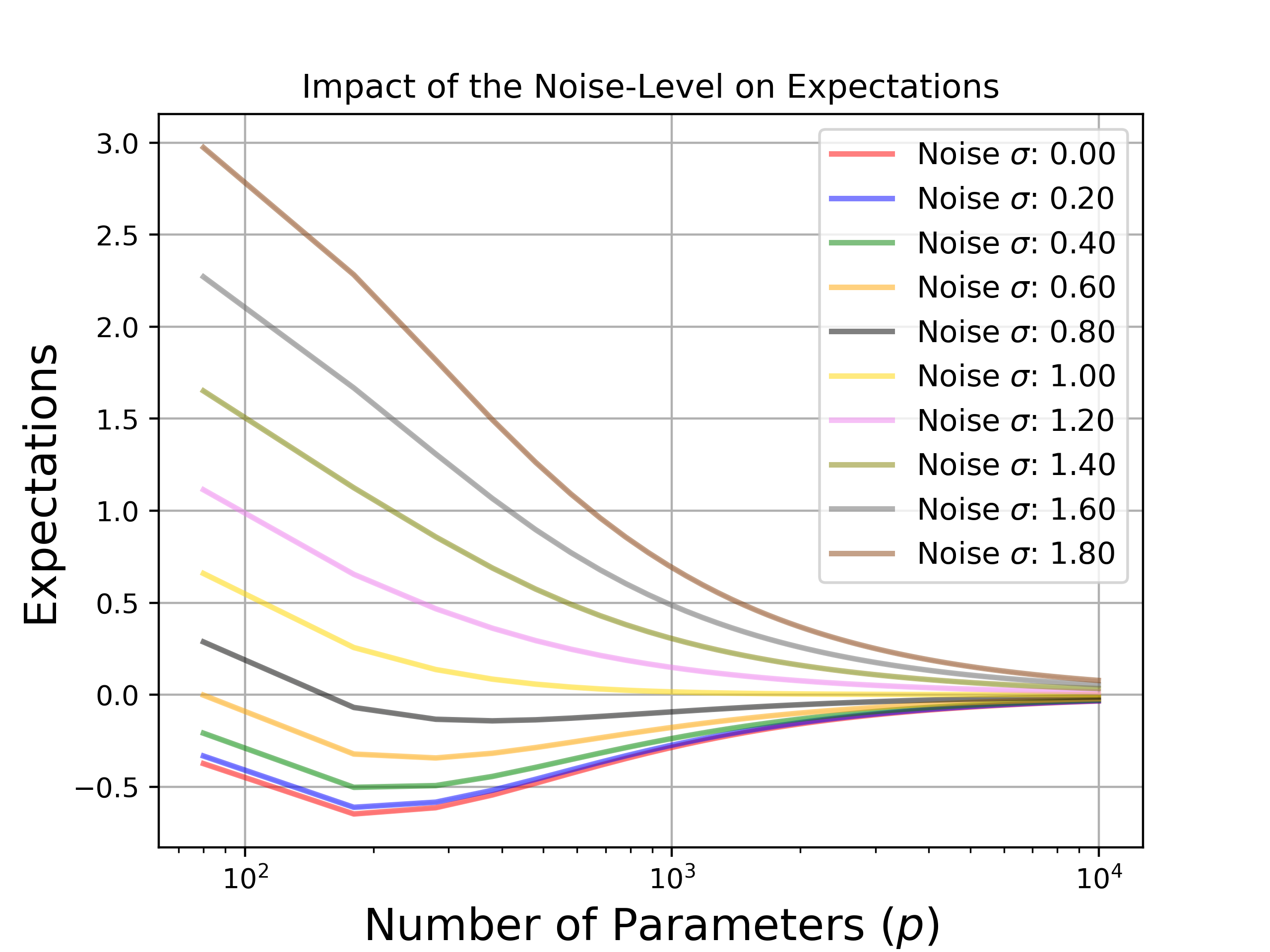}
         \caption{Identical Tasks}
         \label{fig:exp_T_1_same_ap}
     \end{subfigure}
     \caption{Loss of Plasticity in Different Noise Levels: each color denotes a different level of noise.}
     \label{fig:noise_all}
\end{figure}

Furthermore, to examine how the noise level ($\sigma$) in the data affects continual learning analysis, we varied the noise level from $0$ to $1.8$. As shown in Figure~\ref{fig:noise_all}, the overall expected value of the loss of plasticity decreases when the noise level in the data is low.

\clearpage

\subsection{Continual Supervised Learning}\label{ap:22}
In our continual supervised learning setting with a neural network model, we utilized the MNIST dataset to create binary classification tasks. For the training details, we utilized a two-layered MLP network as the base model. The additional hyperparameters for the continual supervised learning are summarized in Table~\ref{table:2}. 

Furthermore, we extend the continual supervised learning experiment to a more complex and challenging dataset. Specifically, we use the CIFAR-100 image dataset~\citep{krizhevsky2009learning} to evaluate the impact of overparameterization on the loss of plasticity in deep neural networks. Each data sample in this dataset is an RGB image with dimensions of $3\times32\times32$ pixels. We adopt the CIFAR-100 dataset to verify our approach in a more complex continual learning setting, as it is widely used in other continual learning studies to assess performance~\citep{dohare2024loss, xu2018reinforced}. In both continual supervised learning experiments (using the MNIST and CIFAR-100 datasets), we enhance the reliability of our results by utilizing 5 different random seeds for a total of five runs per experiment. 

We construct a similar setting to the experiment with the MNIST dataset by sampling $10$ classes from the CIFAR-100 dataset and creating a continual supervised learning sequence with binary classification tasks. For example, we sample $10$ classes from the dataset and construct a continual learning sequence such as [\{\textit{apple}, \textit{aquarium fish}\}, \{\textit{baby}, \textit{bear}\}, \{\textit{beaver}, \textit{bed}\}, \{\textit{bee}, \textit{beetle}\}, \{\textit{bicycle}, \textit{bottle}\}]. Each training task contains $N=1080$ training samples and $M=400$ testing samples. We use a two-layered MLP network with a varying number of hidden nodes. We use similar hyperparameter settings as in Table~\ref{table:2}. We choose to use the MLP network to maintain consistency with the previous continual supervised learning experiment setting and to observe clear differences in the parameters as the network becomes overparameterized. However, we believe that using deeper neural networks or other architectures (e.g., Convolutional Neural Networks) would yield similar trends of the loss of plasticity in the results, as long as the number of parameters increases significantly.

\begin{table}[!t]
  \caption{Hyperparameters in Continual Supervised Learning}
  \small
  \centering
  \begin{tabular}{c|c}
    \toprule
    Hyperparameters     & Value \\
    \midrule
    Epochs & 300     \\
    Learning Rate & 0.1     \\
    Batch Size     & 64    \\
    Computing Device (GPU)     &  NVIDIA A100 80GB PCIe   \\
    Computing Device (CPU)     &  AMD EPYC 7543 32-Core   \\
    Computing Device (RAM)     &  500GB   \\
    \bottomrule
  \end{tabular}
  \label{table:2}
\end{table}

\begin{table}[!b]
  \caption{Specific Task Orders within predefined Task Sequences ($T=3$)}
  \centering
  \begin{tabular}{c|c}
    \toprule
    Types     & Sequence   \\
    \midrule
    \textit{task sequence 1} & $ [\{0,1\}, \{0,1\},\{0,1\} ]$     \\
    \textit{task sequence 2} & $ [\{0,1\}, \{0,\textbf{2}\},\{0,1\} ]$   \\
    \textit{task sequence 3}     & $ [\{0,1\}, \{\textbf{2},\textbf{3}\},\{0,1\} ]$    \\
    \bottomrule
  \end{tabular}
  \label{table:3}
\end{table}

\begin{table}[!b]
  \caption{Specific Task Orders within predefined Task Sequences ($T=10$)}
  \centering
  \begin{tabular}{c|c}
    \toprule
    Types     & Sequence   \\
    \midrule
    \textit{task sequence 1} & $ [\{0,1\}, \{0,1\},\cdots,\{0,1\} ]$     \\
    \textit{task sequence 2} & $ [\{0,1\}, \{0,\textbf{2}\}, \{1,\textbf{3}\}, \{0,\textbf{2}\}, \{1,\textbf{3}\}, \cdots, \{0,1\} ]$   \\
    \textit{task sequence 3}     & $ [\{0,1\}, \{\textbf{2},\textbf{3}\}, \{\textbf{4},\textbf{5}\}, \{\textbf{2},\textbf{3}\}, \{\textbf{4},\textbf{5}\}, \cdots, \{0,1\} ]$    \\
    \bottomrule
  \end{tabular}
  \label{table:4}
\end{table}

Additionally, to investigate the relationship between the loss of plasticity and different sequence orders with varying task similarities, we defined three distinct types of continual supervised learning task sequences. Each type of task sequence, with various continual learning lengths, is based on the settings outlined in Table~\ref{table:3} and Table~\ref{table:4}. Following the same pattern as the examples in the table, longer sequences are generated by repeating the corresponding sequence. By differentiating the overlapping MNIST digits between each task, we define the similarity between tasks. Therefore, it is clear that \textit{task sequence 3}, which consists of independent binary classification of components, has lower task similarity compared to \textit{task sequence 1}.

\subsection{Continual Reinforcement Learning}\label{ap:23}
\begin{figure}[!t]
     \centering
     \begin{subfigure}[h]{0.32\textwidth}
         \centering
         \includegraphics[height=3.5cm]{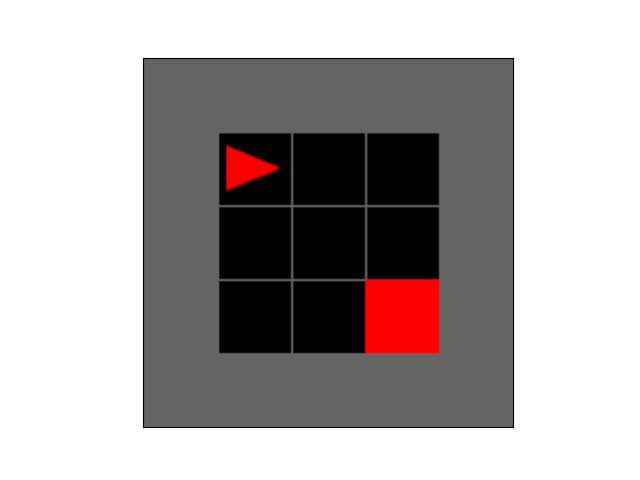}
         \caption{GridWorld: Task 1}
         \label{fig:crl_task1}
     \end{subfigure}
     \hfill
     \begin{subfigure}[h]{0.32\textwidth}
         \centering
         \includegraphics[height=3.5cm]{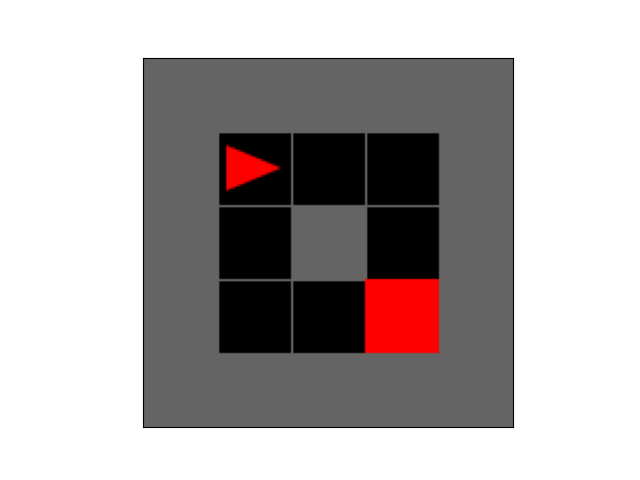}
         \caption{GridWorld: Task 2}
         \label{fig:crl_task2}
     \end{subfigure}
     \hfill
     \begin{subfigure}[h]{0.32\textwidth}
         \centering
         \includegraphics[height=3.5cm]{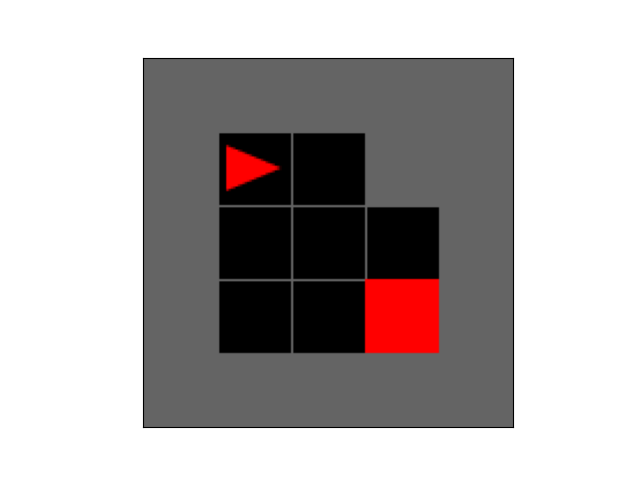}
         \caption{GridWorld: Task 3}
         \label{fig:crl_task3}
     \end{subfigure}
     \caption{GridWorld Environment with Different Maps: a red triangle represents the agent, a red rectangle represents the target point, the gray rectangles represent obstacles or walls, and the black area represents the passable area.}
     \label{fig:crl_envs}
\end{figure}

In this section, we utilized the GridWorld environment to create a continual reinforcement learning scenario. We built $3$ different environment maps as shown in Figure~\ref{fig:crl_envs}. In the GridWorld environment, the agent receives a state with a state space of $150$ at each time step and selects an action from a set of $8$ possible action spaces. In this continual learning setting, the agent must adapt continuously to different maps. For our experiments, we used a two-layered and a three-layered MLP network as the base model. Additionally, we utilized the Soft Actor-Critic (SAC) algorithm~\citep{haarnoja2018soft, christodoulou2019soft} to train the agent in this task scenario. We obtained the results using 5 different random seeds. Regarding the SAC architecture, the actor and critic networks are separate entities, each with its own encoder. They do not share encoder parameters. Therefore, both networks’ hidden layers and parameter counts are adjusted simultaneously according to the experimental setup, reflecting changes in model scaling. Thus, the actor and critic networks are trained independently with distinct encoders, and parameter scaling is applied concurrently to both networks. The hyperparameters for continual reinforcement learning are summarized in Table~\ref{table:5}.

\begin{table}[!t]
  \caption{Hyperparameters in Continual Reinforcement Learning}
  \small
  \centering
  \begin{tabular}{c|c}
    \toprule
    Hyperparameters     & Value   \\
    \midrule
    Episodes per task & 300     \\
    Learning Rate & 0.0003     \\
    Batch Size     & 256    \\
    Discount Factor ($\gamma$) &  0.90 \\
    Computing Device (GPU)     &  NVIDIA A100 80GB PCIe   \\
    Computing Device (CPU)     &  AMD EPYC 7543 32-Core   \\
    Computing Device (RAM)     &  500GB   \\
    \bottomrule
  \end{tabular}
  \label{table:5}
\end{table}

\begin{figure}[!t]
     \centering
     \begin{subfigure}[t]{0.99\textwidth}
         \centering
         \includegraphics[height=3.5cm]{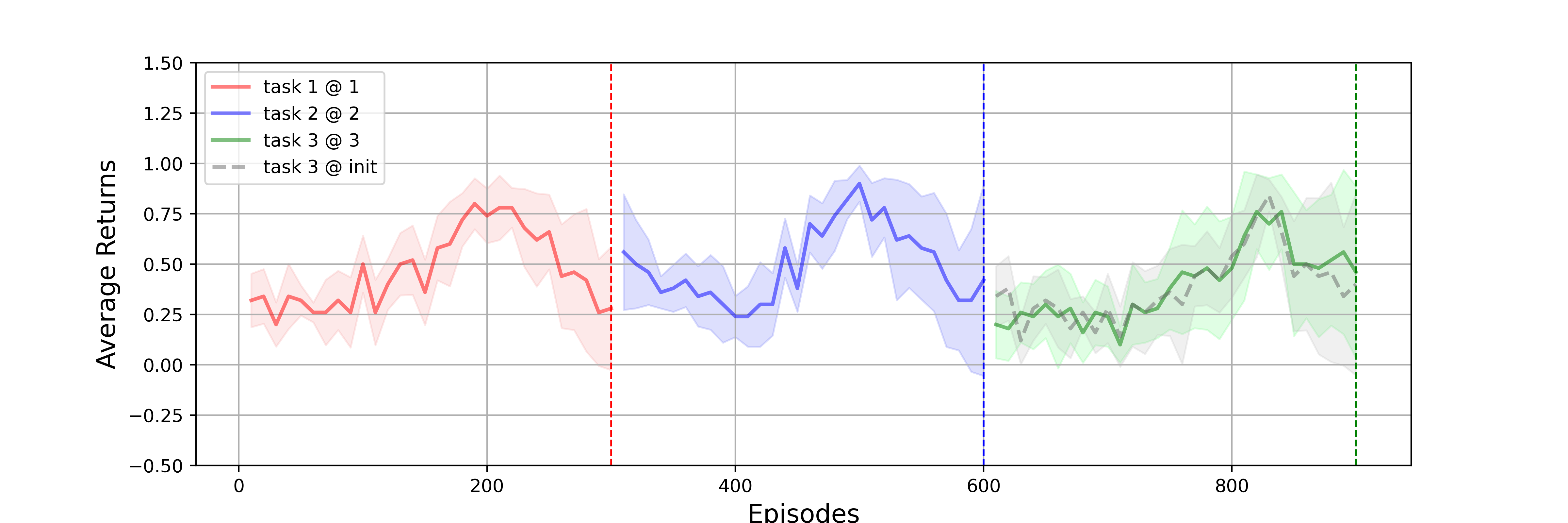}
         \caption{Two-layered MLP: 8 Hidden Nodes}
         \label{fig:crl_whole_2mlp_8}
     \end{subfigure}
     \begin{subfigure}[t]{0.9\textwidth}
         \centering
         \includegraphics[height=3.5cm]{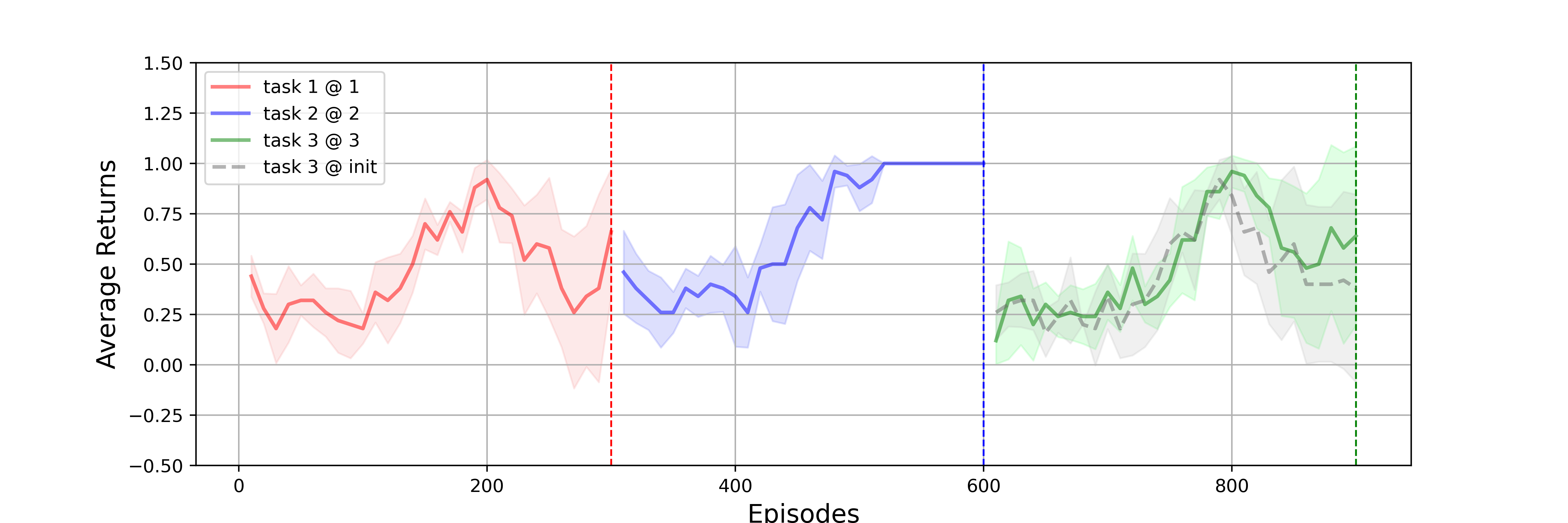}
         \caption{Two-layered MLP: 16 Hidden Nodes}
         \label{fig:crl_whole_2mlp_16}
     \end{subfigure}
     \begin{subfigure}[t]{0.9\textwidth}
         \centering
         \includegraphics[height=3.5cm]{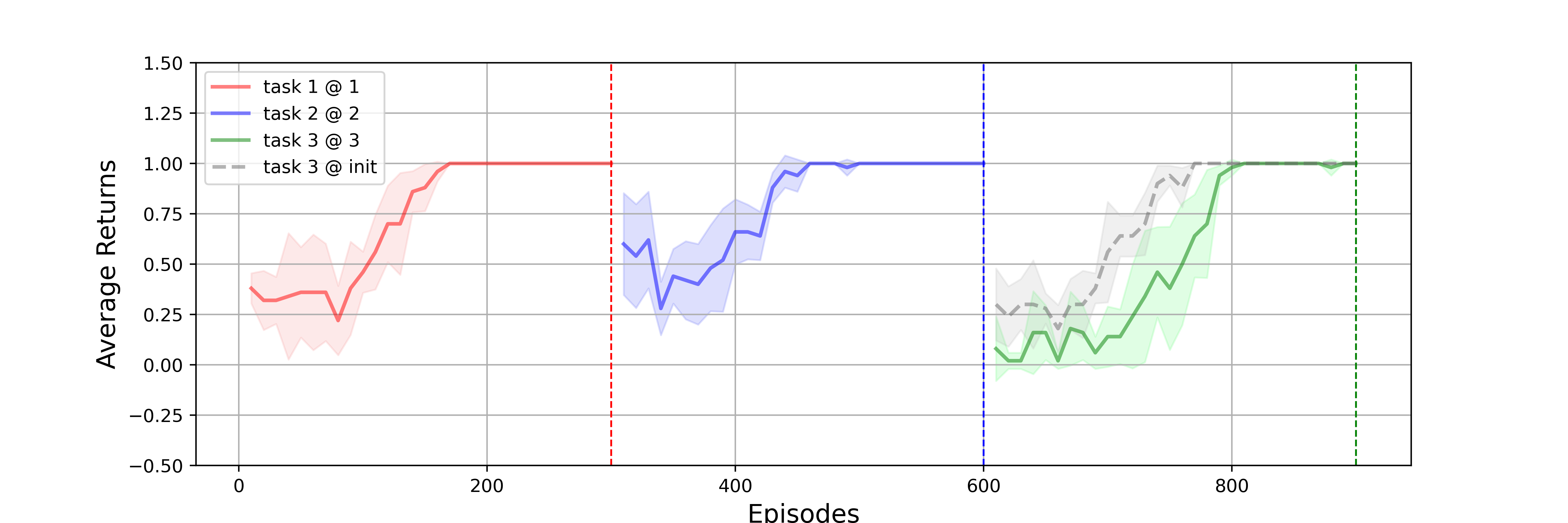}
         \caption{Two-layered MLP: 256 Hidden Nodes}
         \label{fig:crl_whole_2mlp_256}
     \end{subfigure}
     \caption{Continual Reinforcement Learning with the Two-layered MLP: Performance on each task in continual learning is represented using distinct colors (\textit{red}, \textit{blue}, \textit{green}), while the \textit{gray} line indicates the performance achieved with single-task learning for comparison. (\textit{cont.})} 
\end{figure}

Along with Figure \ref{fig:crl_whole_2mlp_64} and \ref{fig:crl_whole_2mlp_1024}, which illustrates continual reinforcement learning using a two-layered MLP, we also present additional experimental results that include different hidden node sizes (Figure~\ref{fig:crl_whole_2mlp_8}, \ref{fig:crl_whole_2mlp_16}, and \ref{fig:crl_whole_2mlp_256}). It is shown that the two-layered MLP with $8$ and $16$ hidden nodes was unable to learn the task in both single training and continual training scenarios. In our experiments, we found that some configurations with too few hidden nodes failed to learn even a single reinforcement learning task. As a result, it was unfair to measure the loss of plasticity at those levels of hidden nodes. Therefore, we only compared the value functions of those levels that were able to somewhat successfully learn the task. 

\begin{figure}[!t]
     \centering
     \begin{subfigure}[t]{0.9\textwidth}
         \centering
         \includegraphics[height=3.5cm]{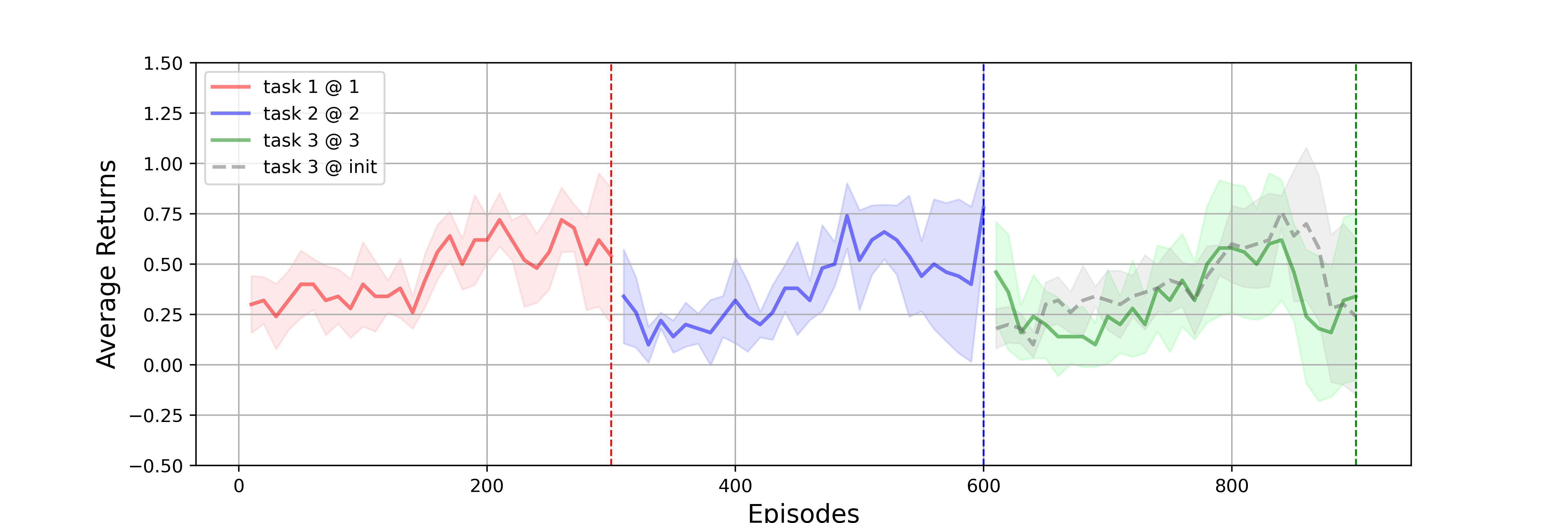}
         \caption{Three-layered MLP: 8 Hidden Nodes}
         \label{fig:crl_whole_3mlp_8}
     \end{subfigure}
     \begin{subfigure}[t]{0.9\textwidth}
         \centering
         \includegraphics[height=3.5cm]{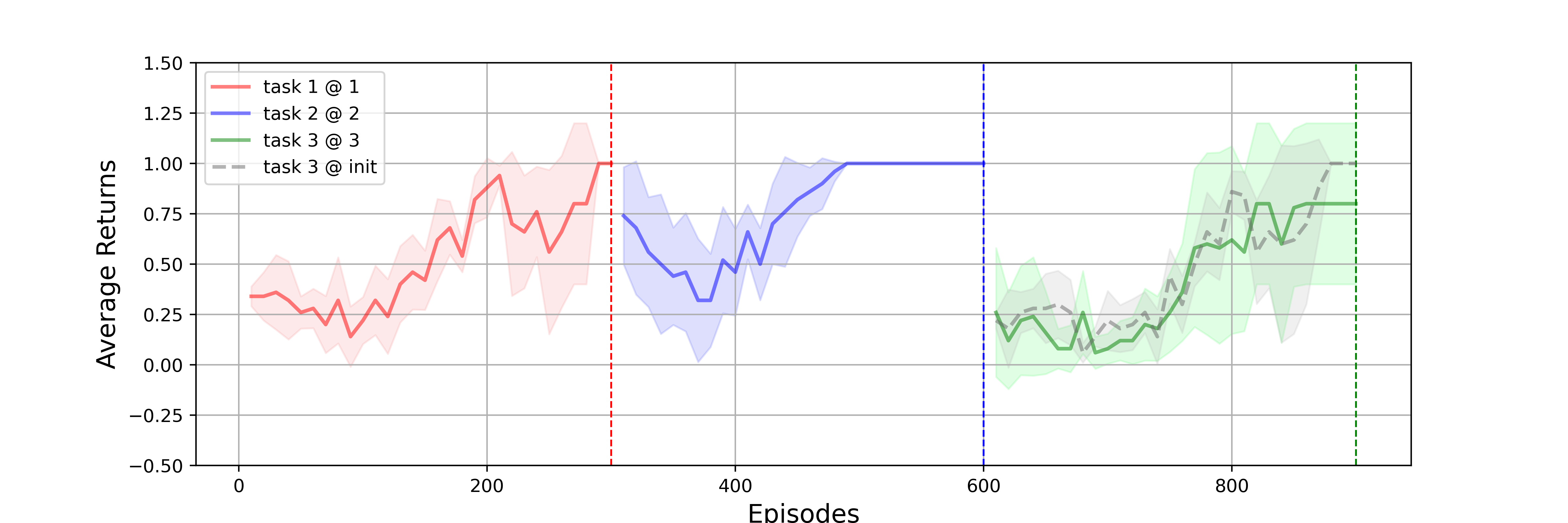}
         \caption{Three-layered MLP: 16 Hidden Nodes}
         \label{fig:crl_whole_3mlp_16}
     \end{subfigure}
     \begin{subfigure}[t]{0.9\textwidth}
         \centering
         \includegraphics[height=3.5cm]{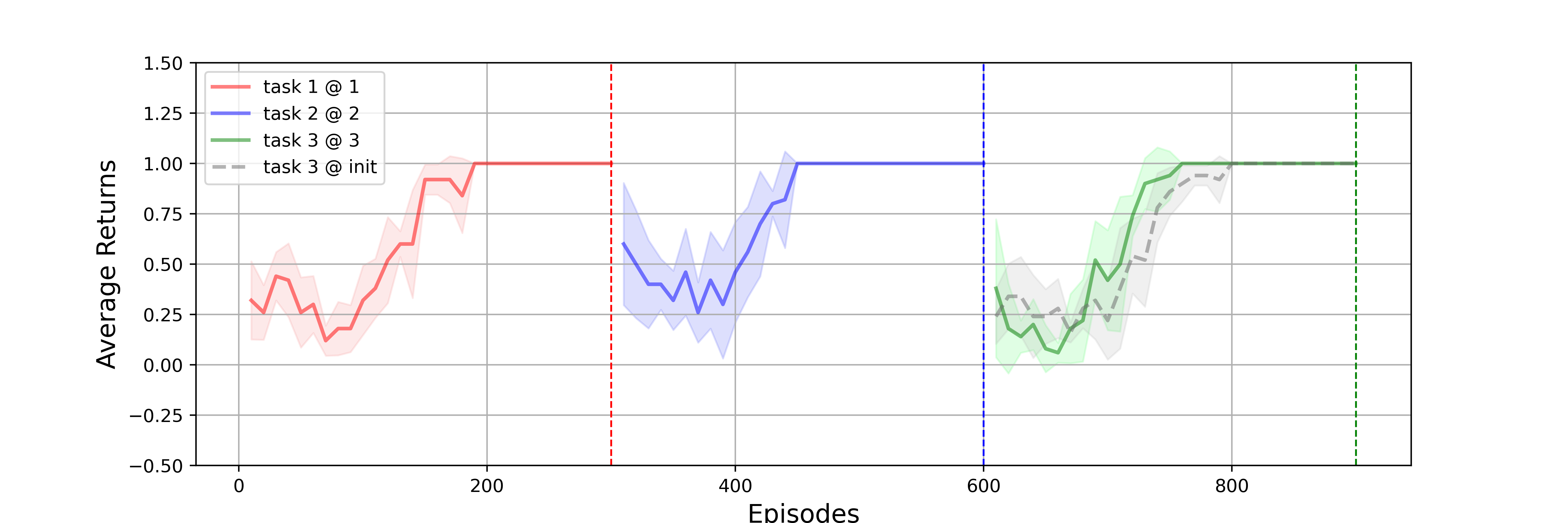}
         \caption{Three-layered MLP: 64 Hidden Nodes}
         \label{fig:crl_whole_3mlp_64}
     \end{subfigure}
     \begin{subfigure}[t]{0.9\textwidth}
         \centering
         \includegraphics[height=3.5cm]{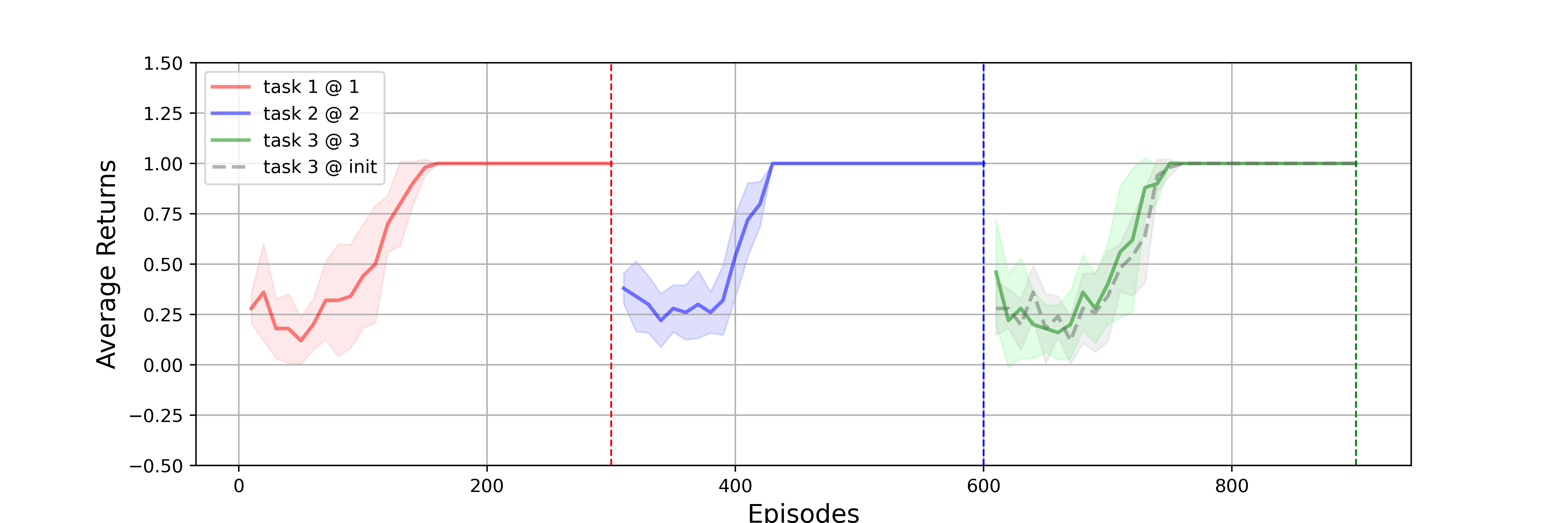}
         \caption{Three-layered MLP: 256 Hidden Nodes}
         \label{fig:crl_whole_3mlp_256}
     \end{subfigure}
     \begin{subfigure}[t]{0.9\textwidth}
         \centering
         \includegraphics[height=3.5cm]{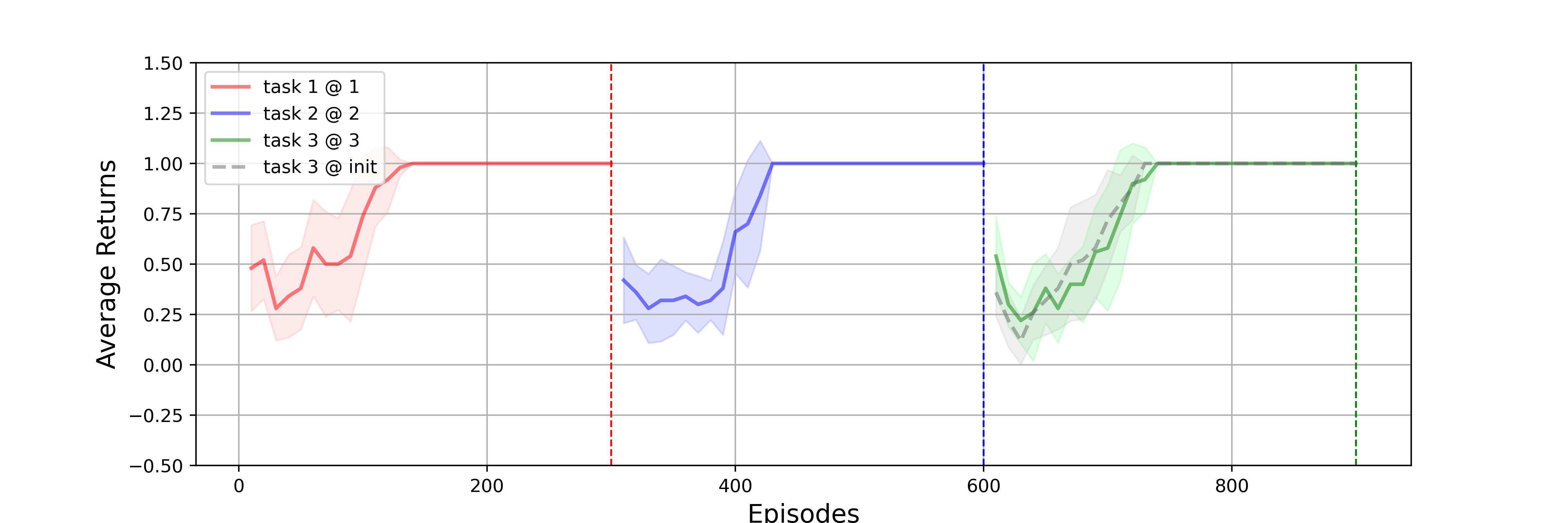}
         \caption{Three-layered MLP: 1024 Hidden Nodes}
         \label{fig:crl_whole_3mlp_1024}
     \end{subfigure}
     \caption{Continual Reinforcement Learning with the Three-layered MLP: Performance on each task in continual learning is represented using distinct colors (\textit{red}, \textit{blue}, \textit{green}), while the \textit{gray} line indicates the performance achieved with single-task learning for comparison.}
     \label{fig:crl_3mlp_all}
\end{figure}

Additionally, in Figure~\ref{fig:crl_3mlp_all}, we provide experimental results on continual reinforcement learning using a three-layered MLP with varying numbers of hidden nodes from $8$ to $1024$. Our findings indicate that the model maintains its ability to train on subsequent tasks as it becomes more overparameterized. In this experiments, the three-layered network with $8$ hidden nodes was unable to learn even a single task, showing that $8$ hidden nodes are insufficient for tackling this complex reinforcement learning problem. In contrast, networks with other configurations of hidden nodes were able to effectively learn more than one task.

\clearpage

\end{document}